\documentclass[10pt]{article}
\usepackage[preprint]{tmlr}
\usepackage{graphicx}
\usepackage{amsmath,amssymb,amsthm,bm}
\usepackage{tabularx,array,booktabs}
\usepackage{hyperref,url}
\hypersetup{hidelinks}
\usepackage{enumitem}
\usepackage{placeins}
\usepackage{xcolor}
\ifdefined\XeTeXversion
  \catcode"2013=\active
  \def–{--}
\fi

\newtheorem{theorem}{Theorem}[section]
\newtheorem{proposition}[theorem]{Proposition}
\newtheorem{corollary}[theorem]{Corollary}
\newtheorem{lemma}[theorem]{Lemma}
\newtheorem{assumption}[theorem]{Assumption}
\newtheorem{remark}[theorem]{Remark}
\newtheorem{definition}[theorem]{Definition}
\newcommand{\Phibold}{\Phi}
\newcommand{\Dtrain}{\mathcal D_{\mathrm{train}}}
\newcommand{\Dtune}{\mathcal D_{\mathrm{tune}}}
\newcommand{\Dcal}{\mathcal D_{\mathrm{cal}}}
\newcommand{\Dhold}{\mathcal D_{\mathrm{hold}}}
\newcommand{\Dtest}{\mathcal D_{\mathrm{test}}}

\newcommand{\topstack}[1]{\begin{tabular}[t]{@{}c@{}}#1\end{tabular}}
\title{Conformal Structure Optimisation\\ under a Matched Guarantee}
\author{\name Fanyi Wu\\
      \addr Department of Computer Science, University of Manchester, Manchester, UK\\
      UKRI AI Centre for Doctoral Training in Decision Making for Complex Systems
      \AND
      \name Zihan Yu \\
      \addr Department of Computer Science, University of Manchester, Manchester, UK
      \AND
      \name Samuel Kaski \\
      \addr Department of Computer Science, University of Manchester, Manchester, UK\\
      Department of Computer Science, Aalto University, Espoo, Finland\\
      ELLIS Institute, Finland
      \AND
      \name Michele Caprio \\
      \addr Department of Computer Science, University of Warwick, Coventry, UK}
\begin{document}
\maketitle
\begin{abstract}
Conformal prediction (CP) provides model-free prediction sets with finite-sample coverage guarantees, but these sets can be too large to be useful. For complex or multimodal predictive distributions, incorporating highest predictive density (HPD) regions can yield more flexible and considerably smaller prediction sets. To exploit this flexibility requires selecting and calibrating a construction from finite data. The statistical costs of these operations can offset or even reverse the efficiency gains afforded by richer prediction set geometries.
We investigate this trade-off under a fixed budget of data held out from training and a common probably approximately correct (PAC) coverage guarantee conditional on the training data. We compare coupled optimisation, which reuses observations for selection and calibration with Bonferroni protection, with decoupled optimisation, which uses independent tuning and calibration samples. We derive exact calibration break-even allocations for finite samples and an asymptotic limit in closed form. Our analysis of deployed set size to first order shows that, under the stated regularity conditions, the calibration break-even determines the deployment break-even when one candidate is clearly optimal, whereas dependence among competing candidates and selection noise can shift or eliminate the advantage of decoupling.
In a multimodal experiment with separated mixture components, adding HPD geometry to CP reduces the estimated oracle expected set size by 47.4\%, with most of this gain retained after selection and calibration. The geometric benefit is negligible in the unimodal setting. Within the HPD library, at allocations fixed before independent validation, decoupled optimisation yields mean set sizes between 0.28\% and 1.98\% smaller than coupled optimisation across four synthetic settings. A conditional resampling study on NYC Taxi data complements these experiments. Our findings demonstrate that improving prediction set geometry can be substantially more consequential than
changing the optimisation regime, and that calibration efficiency alone is insufficient to determine deployment efficiency.
\footnote{%
Large language model tools (Anthropic's Claude Opus and OpenAI's Codex, ChatGPT Astra) were used to assist with proofreading, reviewing the mathematical arguments,
improving the clarity and presentation of the manuscript, and auditing and packaging the supplementary code. The authors verified all content and take
full responsibility for the manuscript.}

\end{abstract}
\section{Introduction}
\label{sec:introduction}
Uncertainty quantification (UQ) is essential for assessing predictive uncertainty and supporting reliable decision-making \citep{gneiting2014probabilistic, hullermeier2021aleatoric} in high-stakes applications, such as clinical decision support \citep{begoli2019need, kompa2021second} and autonomous driving \citep{mcallister2017concrete}. A wide range of UQ methods has been developed, including Bayesian inference \citep{gelman2013bayesian, gal2016dropout}, deep ensembles \citep{lakshminarayanan2017simple}, and post-hoc calibration \citep{guo2017calibration, kuleshov2018accurate}. An important family among them is set-valued prediction, which outputs a prediction set of plausible outcomes \citep{vovk2005algorithmic, chzhen2021set}. 

\textit{Conformal prediction }(CP) is one of the widely used set-valued UQ techniques that constructs prediction sets with finite-sample, distribution-free coverage under exchangeability \citep{vovk2005algorithmic, shafer2008tutorial, barber2023conformal, caprio2025conformalized}. However, two conformal predictors with the same coverage guarantee
can differ substantially in the size and geometry of their prediction sets. In regression, for instance, residual-based non-conformity scores typically produce connected intervals, which may span low-density gaps
between separated modes of a predictive distribution. Density-based scores can instead produce disconnected highest predictive density (HPD) regions, potentially reducing prediction set size without weakening the coverage guarantee \citep{lei2013distribution,izbicki2022cd}.
A natural strategy is therefore to consider a library of candidate prediction set constructions, encompassing different non-conformity scores, predictive models and set geometries, rather than committing to a single construction in advance.

Enlarging such a library, however, creates a statistical trade-off.
Although the smallest expected set size attainable at a given coverage
level cannot increase, the expected size of the sets ultimately deployed
may increase because of the statistical costs of selection and
calibration. With a fixed held out data budget, one can either reuse the
same observations for selection and calibration, accounting for
data-dependent selection when establishing validity, or split the
observations into independent tuning and calibration samples, thereby
reducing the sample size available for each task.
\emph{Which strategy yields smaller prediction sets, and how much of
the potential efficiency gain from more flexible prediction-set
geometries survives these statistical costs?}
We address these questions under a common training conditional
probably approximately correct (PAC) coverage guarantee: conditional
on the training data, the deployed predictor must attain the target
coverage level with high probability over the held-out sample
(Section~\ref{sec:certification}).

\begin{figure}[h]
    \centering
    \includegraphics[width=0.8\linewidth]{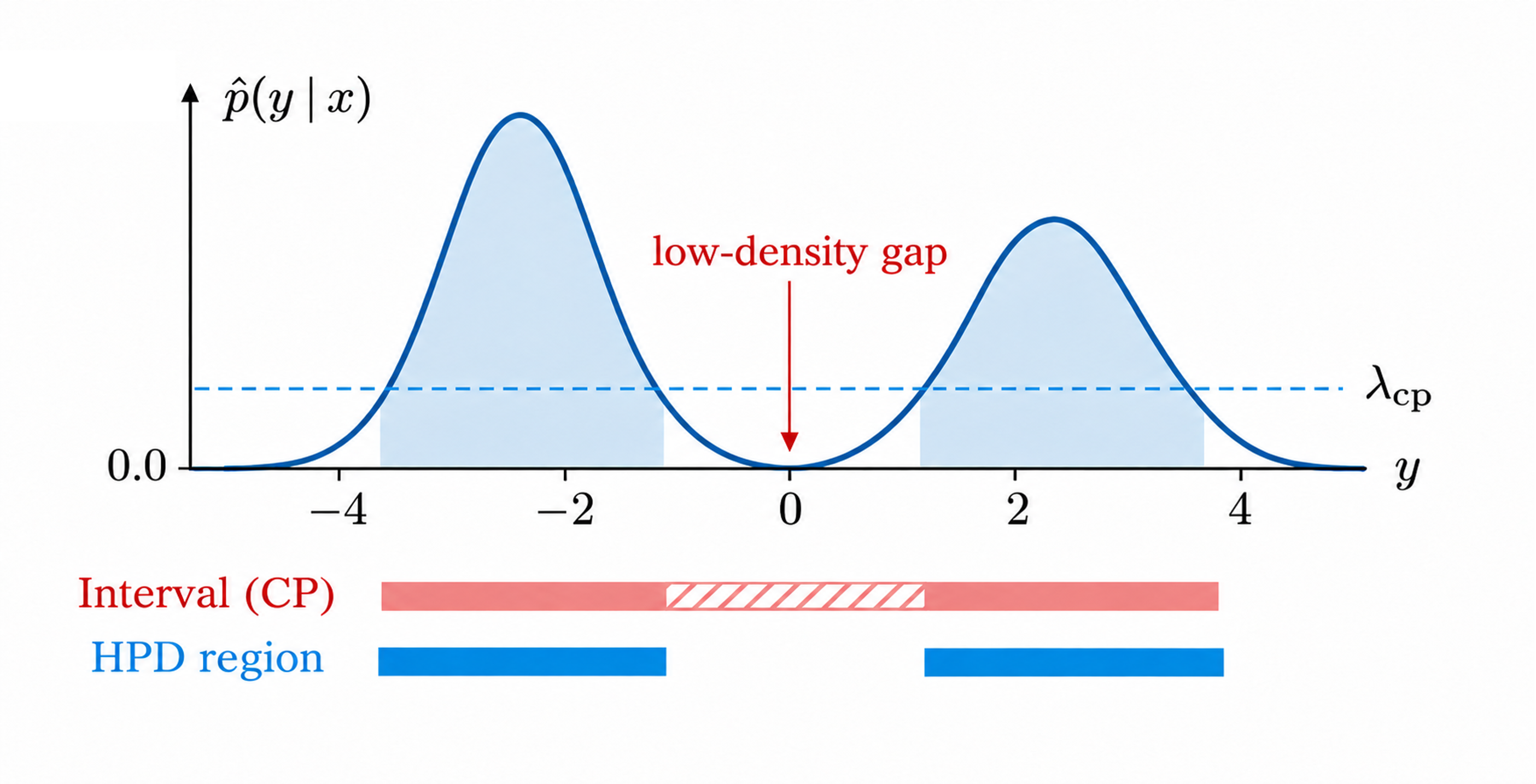}
    \caption{\textbf{Connected and disconnected prediction-set geometry.}
    At the displayed density cutoff, the blue bars represent a density superlevel set and the red bar its connected hull. The hull also contains the low-density gap, so it has greater length and greater predictive probability mass. The sets in this schematic have not been calibrated to the same coverage. The density-height label $\lambda_{\mathrm{cp}}$ in the drawing denotes $d=e^{-\tau}$ for the score threshold $\tau$ in \eqref{eq:hpd_score}--\eqref{eq:hpd_set}; it is not the score threshold in \eqref{eq:split-cp}. Proposition~\ref{prop:th-mixture} compares the two geometries at matched coverage.
    }
    \label{fig:HPD_demo}
\end{figure}

To fix notation, a non-conformity score $s(x,y)$ measures how unusual a
candidate outcome is relative to a fitted model. For example,
$s(x,y)=|y-\hat\mu(x)|$, where $\hat\mu$ is fitted on training data.
Split CP uses calibration observations $\{(X_i,Y_i)\}_{i=1}^{n}$ to
compute $s_i=s(X_i,Y_i)$ and selects a threshold
$\lambda_{\mathrm{cp}}$ using a finite-sample-corrected
$(1-\alpha)$ quantile, where $\alpha\in(0,1)$ is the target miscoverage
level. The resulting prediction set is
\begin{equation}
C(x_{n+1})
=
\left\{
y\in\mathcal Y:s(x_{n+1},y)\le\lambda_{\mathrm{cp}}
\right\}.
\label{eq:split-cp}
\end{equation}
The finite-sample marginal guarantee follows from exchangeability of
the calibration and test scores conditional on the training data
\citep{barber2023conformal}. When there are no ties, the test score has
a uniform rank among the $n+1$ scores. With ties, uniform ranks can be
obtained by independent random tie-breaking; the original
weak-inequality prediction set in \eqref{eq:split-cp} retains the
coverage lower bound conservatively. Thus,
\begin{equation*}
\mathbb P(Y_{n+1}\in C(X_{n+1}))
=
\mathbb P(s_{n+1}\le\lambda_{\mathrm{cp}})
\ge 1-\alpha.
\end{equation*}
For example, $\alpha=0.1$ ensures that $C(X_{n+1})$ contains the test
outcome with probability at least 90\%, averaging over calibration and
test data.
Efficiency concerns the size of a prediction set subject to its coverage
guarantee. Absolute-residual scores typically yield connected intervals,
while density-based scores can yield disconnected regions. Predictive
densities may come from fitted mixture models, neural density models,
or Bayesian posterior predictives; the geometric construction does not
require a Bayesian fit. Figure~\ref{fig:HPD_demo} illustrates the
low-density gaps that a disconnected set can exclude. A matched-coverage
comparison is given in Proposition~\ref{prop:th-mixture}.

Our framework separates the smallest expected size available within a
candidate library from the size obtained after data-dependent selection
and calibration. The synthetic experiments use fitted Gaussian mixture
models, and the observed-data illustration uses mixture-density
networks. Bayesian posterior predictives are another admissible source
of candidate densities, but are not fitted in these experiments.
\subsection{Density-based and Bayesian conformal prediction}
\label{sec:BCP}
Bayesian methods quantify predictive uncertainty through the posterior predictive distribution. Under the assumed Bayesian model, a predictive set with posterior predictive probability $1-\alpha$ has that probability of containing a future observation conditional on the observed data. This implies prior-averaged coverage, but does not in general guarantee finite-sample frequentist coverage for every fixed parameter value \citep{bernardo2009bayesian, melluish2001comparing}. Under model misspecification, Bayesian predictive sets may under- or over-cover \citep{fong2021conformalbayesiancomputation, deliu2025interplay}. In contrast, CP provides finite-sample marginal coverage under exchangeability, without requiring the predictive model to be correctly specified \citep{vovk2005algorithmic, shafer2008tutorial}. These complementary strengths motivate the integration of Bayesian methods with CP, aiming to combine the distribution-free coverage validity of CP with the potential predictive efficiency of Bayesian models \citep{deliu2025interplay}.

\textbf{For CP}, incorporating posterior predictive density into the non-conformity score can therefore produce smaller and more informative prediction sets. \citet{hoff2023bayes} makes this precise: for models with a complete sufficient statistic, using the leave-one-out posterior predictive density in CP yields Bayes-optimal prediction regions under the given conditions. These prediction regions minimise the prior-averaged expected set size while maintaining coverage for every parameter value.  

\textbf{For Bayesian prediction}, CP restores the coverage that misspecification can break. This is the starting point of conformal Bayesian computation \citep{fong2021conformalbayesiancomputation}, which uses posterior predictive densities as non-conformity scores within full CP and obtains the resulting sets from reweighted posterior samples, without refitting the model.
Subsequent studies have explored this connection in different directions. \citet{bhagwat2025cbma} combine conformity scores from multiple Bayesian models to improve prediction efficiency under model uncertainty. \citet{bariletto2025conformalized} extend conformal ideas to Bayesian inference in parameter space. Meanwhile, \citet{snell2025conformal} interprets split CP through Bayesian quadrature (BQ) and uses the full posterior distribution over the expected loss for PAC-style threshold selection.

Existing density-based conformal methods have established the benefits of disconnected prediction sets and their relation to HPD geometry \citep{lei2013distribution, izbicki2022cd}. Our focus is how these geometric benefits interact with finite-library structure selection under a matched coverage guarantee. We compare the within-library oracle gain from including HPD candidates with the gain retained after selection and calibration, while keeping the held-out data budget and the training-conditional PAC target fixed. This comparison connects prediction-set geometry to the statistical costs of data-driven structure selection.

\subsection{Conformal optimisation}
\label{sec: Conformal Optimisation}
As discussed in Section \ref{sec:introduction}, incorporating HPD regions into CP introduces additional choices in prediction-set construction. These include the predictive model, the non-conformity score, and the geometry of the resulting set. Different choices can lead to prediction sets with different sizes and geometries. For example, central intervals and HPD regions exhibit different prediction-set properties depending on the underlying data distribution \citep{lei2013distribution, izbicki2020flexible, izbicki2022cd, sampson2026highest}. No single construction is necessarily the most efficient across all settings. 
In this paper, we define a combination of these design choices as a \emph{structure}, and a finite collection of candidate structures as a \emph{library} (Section~\ref{sec:framework}).

Selecting the most efficient structure (i.e., constructing prediction sets that are as small as possible while satisfying coverage guarantees) introduces a conformal optimisation problem. Recent studies have investigated conformal optimisation and selection. \citet{yang2025selection} propose efficiency-first and validity-first approaches, while \citet{liang2024conformal} develop valid model selection without additional data splitting. \citet{bai2022efficient} optimise prediction sets over general function classes and introduce independent recalibration to recover finite-sample coverage. Other approaches use stability or multiple-testing techniques to control selection risk \citep{hegazy2025valid, angelopoulos2025learn, laufergoldshtein2023efficiently, timans2025maxrank}. Density-based methods such as HPD-split \citep{izbicki2022cd} instead focus on constructing HPD-like regions and calibrating their thresholds, rather than selecting among alternative prediction-set structures. 

To summarise and categorise the above methods, current conformal optimisation approaches can be broadly divided into two regimes (Table~\ref{tab:selection-lit}). In the \emph{coupled} regime, structure selection and calibration use the same held-out dataset. The selection step optimises the structure that produces the smallest estimated conformal prediction set, while the calibration step determines the final threshold for coverage guarantee at the same time. The issue is reusing the same dataset for both steps can compromise coverage validity. Existing methods address this issue through multiplicity corrections \citep{yang2025selection, timans2025maxrank}, or by designing selection procedures that preserve validity through symmetry \citep{liang2024conformal} or algorithmic stability \citep{hegazy2025valid}. 
In the \emph{decoupled} regime, separate samples are used for structure selection and final calibration \citep{wu2026decoupled}. This avoids selection-induced multiplicity corrections but reduces the sample size available for selection and calibration step. 

The two regimes trade simultaneous calibration protection against the loss of observations to tuning and calibration. We distinguish a \emph{calibration break-even}, which compares calibration conservativeness, from a \emph{deployment break-even}, which compares the expected size of the selected and calibrated sets. These need not coincide, because selection depends on candidate quality, dependence and sampling noise. 

Our questions are how the two regimes compare under a common PAC guarantee and fixed held-out budget, and how much of the oracle benefit of adding HPD geometries survives deployment.

\subsection{Contributions}
Our main contributions are:
\begin{itemize}

  \item \textbf{A fair basis for comparing conformal optimisation strategies.}
    Under the same training-conditional probably approximately correct (PAC) coverage target, we derive finite-sample size bounds and exact and asymptotic calibration break-even allocations for coupled and decoupled optimisation (Sections~\ref{sec:framework} and~\ref{sec:theory}).

  \item \textbf{We identify when HPD regions are worth the added complexity.}
    Incorporating HPD candidates reduces the within-library oracle expected prediction-set size by 47.4\% in the separated synthetic setting, with most of the gain retained after selection and calibration. These gains diminish when modes overlap and are negligible in the unimodal example. We also show that expanding the candidate library can improve oracle efficiency while worsening deployed prediction-set size (Sections~\ref{sec:theory} and~\ref{sec:experiments}).

  \item \textbf{We characterise the trade-off between coupled and decoupled optimisation.}
    We derive first-order limits for deployed prediction-set size that account for calibration, candidate gaps, dependence, and selection noise. We distinguish the effects of multiplicity correction, certifying unselected candidates, and data reuse, and show why a calibration advantage need not translate into a deployment advantage, particularly when candidates are nearly tied (Section~\ref{sec:theory}).

  \item \textbf{Empirical findings and practical recommendations.}
    At allocations locked before validation, VFCP-HP achieves mean prediction-set sizes 0.28--1.98\% smaller than Bonferroni-calibrated EFCP-HP across the four synthetic settings. Together with the conditional NYC Taxi resampling study, our results provide practical guidance on candidate library construction, optimisation regime choice, and data allocation (Section~\ref{sec:experiments}).

\end{itemize}

\begin{table}[htbp]
\centering
\caption{Existing approaches to conformal prediction-set optimisation and selection. The methods differ in their selection strategies, statistical guarantees, and efficiency analyses.}
\label{tab:selection-lit}
\small
\renewcommand{\arraystretch}{1.25}
\begin{tabularx}{\textwidth}{@{}
  >{\raggedright\arraybackslash}p{0.17\textwidth}
  >{\raggedright\arraybackslash}X
  >{\raggedright\arraybackslash}p{0.12\textwidth}
  >{\raggedright\arraybackslash}p{0.19\textwidth}
  >{\raggedright\arraybackslash}p{0.19\textwidth}@{}}
\toprule
Method & Core idea & Strategy & Guarantee & Efficiency analysis \\
\midrule

EFCP / VFCP
\newline \citep{yang2025selection}
  & Select efficient prediction sets using shared data (EFCP) or an additional split (VFCP)
  & Both
  & Approximate marginal (EFCP); finite-sample marginal (VFCP)
  & Width bounds under different coverage guarantees \\

ModSel-CP
\newline \citep{liang2024conformal}
  & Restore validity after model selection through test-point symmetry
  & Coupled
  & Finite-sample marginal
  & Asymptotic efficiency guarantees \\

CP-Gen / CP-Gen-Recal
\newline \citep{bai2022efficient}
  & Optimise prediction-set parameters, with optional independent recalibration
  & Both
  & Approximate (CP-Gen); finite-sample marginal (Recal)
  & Efficiency bounds and empirical results \\

LTT / Pareto Testing
\newline \citep{angelopoulos2025learn, laufergoldshtein2023efficiently}
  & Certify candidate configurations through multiple testing and risk control
  & Testing-based
  & High-probability risk control
  & Different optimisation objectives; no matched-regime comparison \\

Stable selection
\newline \citep{hegazy2025valid}
  & Account for selection through algorithmic stability
  & Coupled
  & Stability-based coverage
  & Empirical efficiency; no matched-regime comparison \\

Max-Rank
\newline \citep{timans2025maxrank}
  & Exploit dependence among tests to reduce multiplicity penalties
  & Coupled
  & FWER control
  & Multiplicity efficiency; not deployed set size \\

HPD-split
\newline \citep{izbicki2022cd}
  & Construct density-based regions with conformal threshold calibration
  & No structure selection
  & Marginal coverage
  & Density-based efficiency; no geometry selection \\

\bottomrule
\end{tabularx}
\end{table}
\section{Structures and Optimisation Regimes}
\label{sec:framework}

This section details our unified framework for conformal prediction-set construction,
\textit{structure} selection, and statistical certification. For CP, an arbitrary predictive model is first fitted on a training dataset. The remaining held-out data are used to select a \textit{structure} and to calibrate its final
threshold. A \emph{structure} is the
set of algorithm design choices that are optimised before the final conformal threshold $\lambda_{cp}$ is calibrated. These choices include the predictive model, its hyperparameters, the non-conformity score, and the geometry of the prediction set. We collect the possible choices of structures in a finite \textit{library} and select the best ones. We also let the \textit{library} include structures that produce HPD regions. Here, a \emph{selection rule} chooses among the structures in the library, and a \emph{calibration rule} sets the final conformal threshold $\lambda_{cp}$.

\begin{figure}[h]
    \centering
    \includegraphics[width=\linewidth]{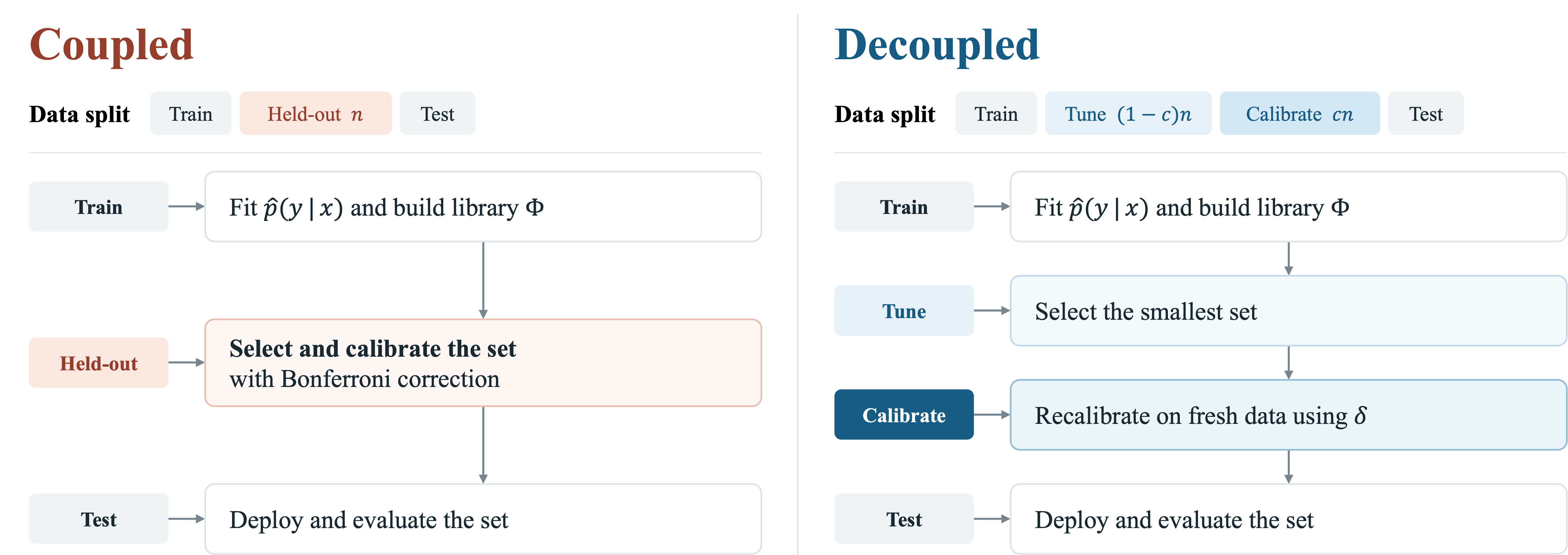}
    \caption{\textbf{Coupled versus decoupled selection and certification.}
    Both regimes first fit a predictive model and construct a finite library
    $\Phi$ of candidate prediction-set structures on the training data, then
    deploy the selected set on test data. \textbf{Coupled (left):} all $n$
    held-out observations are reused for structure selection and threshold
    calibration. To obtain the same $(\alpha,\delta)$ training-conditional
    guarantee, the matched coupled regime applies a Bonferroni correction and
    calibrates each of the $M=|\Phi|$ candidates at level $\delta/M$.
    \textbf{Decoupled (right):} the same held-out budget is split into
    $(1-c)n$ tuning observations for structure selection and $cn$
    independent calibration observations. Because
    the selected structure is fixed before final calibration, the matched
    decoupled regime certifies it directly at level $\delta$.}
    \label{fig:coupled-decoupled-workflow}
\end{figure}

After training the predictive model, we then work on the held-out dataset. In the \emph{coupled} regime, the same held-out data are used for both selection and calibration. In the \emph{decoupled}
regime, the held-out data are divided into a tuning sample for structure selection and an independent calibration sample for the final conformal threshold. The proposed unified framework lets us compare the two regimes under the same PAC statistical guarantee.
Figure~\ref{fig:coupled-decoupled-workflow} summarises their data allocation
and selection-calibration workflows.

Section~\ref{sec:setup} introduces the notation, and
Section~\ref{sec:hpd-structures} introduces density-based HPD structures.
Section~\ref{sec:finite-library-opt} defines the selection problem and the
set sizes used for comparison. Section~\ref{sec:certification} defines the coverage guarantee and the coupled and decoupled regimes that satisfy it.
Section~\ref{sec:comparison-levels} compares the calibration levels of the two regimes and defines the break-even allocations. Section~\ref{sec:theory} then compares the deployed prediction-set sizes of the two regimes and decomposes the cost of the coupled regime.

\subsection{Problem setup and core notation}
\label{sec:setup}

Let $(X,Y)\in\mathcal X\times\mathcal Y$ follow an unknown distribution $P$.
Split CP uses a training sample $\Dtrain$, a calibration sample $\Dcal$ and
test data $\Dtest$. Our framework instead uses $\Dtrain$, held-out dataset
$\Dhold$ and $\Dtest$. The decoupled regime further divides the held-out
sample as $\Dhold=\Dtune\cup\Dcal$, with $\Dtune$ used for structure
selection and $\Dcal$ for final calibration.

From here on, $n=|\Dhold|$ denotes the size of the full held-out sample,
which is the same for both regimes. (In split CP, $n$ usually
denotes the calibration sample size.) The decoupled regime assigns
\begin{equation*}
n_{\mathrm T}=|\Dtune|=(1-c)n
\qquad\text{and}\qquad
m=|\Dcal|=cn
\label{eq:allocation}
\end{equation*}
observations to structure selection and final calibration, respectively,
where $c\in(0,1)$ is the \emph{allocation fraction}. The coupled regime uses
all $n$ observations for both steps.

In the fixed-allocation comparisons below, $c$ and the split rule
are specified before the held-out observations are inspected.
The partition is independent of those observations, conditional on
$\Dtrain$. An allocation chosen using a separate independent pilot
can also be treated as fixed when conditioning on that pilot; final
calibration then requires the same conditional sampling assumptions
stated below.

Unless stated otherwise, the observations are i.i.d. The marginal conformal
guarantee below needs only exchangeability of the calibration and test
observations, conditional on the information fixed before final calibration.
The training-conditional guarantee of Section~\ref{sec:certification} needs
these observations to be i.i.d.\ conditional on that information.

We write $\phi\in\Phi$ for a structure and
$\Phi=\{\phi_1,\ldots,\phi_M\}$ for the library. Throughout the main theory, each candidate in the library $\Phi$ is fitted on $\Dtrain$
only.

For each $\phi$, we define the non-conformity score to be
\begin{equation*}
A_\phi:\mathcal X\times\mathcal Y\longrightarrow\mathbb R.
\label{eq:score_def} 
\end{equation*} 
The non-conformity scores are then ranked and cut by the conformal threshold $\tau$ to produce the prediction set
\begin{equation}
C_{\phi,\tau}(x)
=\{y\in\mathcal Y:A_\phi(x,y)\le\tau\},
\qquad \tau\in\mathbb R.
\label{eq:predset}
\end{equation}
This is the equation for split CP \eqref{eq:split-cp}, with $A_\phi$ in
place of $s(x,y)$ and $\tau$ in place of $\lambda_{\mathrm{cp}}$. Each fixed
structure gives a nested family:
\begin{equation}
\tau_1\le\tau_2
\quad\Longrightarrow\quad
C_{\phi,\tau_1}(x)\subseteq C_{\phi,\tau_2}(x).
\label{eq:nesting}
\end{equation}
If a prediction set is nested in another, then the size of the nested prediction set $C_{\phi,\tau_1}$ will be no larger than the other prediction set $C_{\phi,\tau_2}$.

We evaluate the optimisation regimes by a) whether its sets
contain the outcome (validity), and b) how large their prediction sets are (efficiency).
Let $(X,Y)$ be a new pair from the data distribution. We have
\begin{align}
R(\phi,\tau)
&=P\{Y\notin C_{\phi,\tau}(X)\}=P\{A_\phi(X,Y)>\tau\},
\label{eq:risk}\\
V(\phi,\tau)
&=\mathbb E\!\left[\mu\!\left(C_{\phi,\tau}(X)\right)\right].
\label{eq:size}
\end{align}
$R$ is the miscoverage risk, and $V$ is the expected prediction-set size. Here $\mu$ is Lebesgue measure for continuous outputs and counting measure for discrete outputs. When $C_{\phi,\tau}(x)$ consists of several disjoint intervals, $\mu$ adds up
their lengths and does not count the gaps between them.

By \eqref{eq:predset}, the prediction set excludes $Y$ when the non-conformity score of the new observation pair $(X,Y)$ exceeds the threshold. Writing
$F_\phi(\tau)=P\{A_\phi(X,Y)\le \tau\}$ for the distribution function of that non-conformity score $A_\phi(X,Y)$, we have
\begin{equation*}
R(\phi,\tau)=P\{A_\phi(X,Y)>\tau\}=1-F_\phi(\tau).
\label{eq:risk-cdf}
\end{equation*}
By \eqref{eq:nesting}, raising $\tau$ enlarges prediction set, so it
lowers $R$ and raises $V$. Our optimisation framework and calibration for conformal threshold $\tau$ choose where on this trade-off to stand.

\subsection{Candidate structures and density-based HPD sets}
\label{sec:hpd-structures}

Our proposed framework is a general conformal structure-optimisation framework for any non-conformity score (e.g., absolute residual, quantile-regression, class-probability scores, Bayesian posterior predictives etc.) In particular, the framework includes Bayesian predictive densities as
candidate structures, so that a library can contain disconnected HPD regions.

A density-based structure uses a predictive density
$\hat p_\phi(y\mid x)$, such as a Bayesian posterior predictive density or a
fitted mixture model. The
\emph{density-based non-conformity score} is
\begin{equation}
A_\phi^{\mathrm{dens}}(x,y)=-\log\hat p_\phi(y\mid x),
\label{eq:hpd_score}
\end{equation}
which gives the density-based prediction set 
\begin{equation}
C_{\phi,\tau}^{\mathrm{dens}}(x)
=\{y:\hat p_\phi(y\mid x)\ge e^{-\tau}\}.
\label{eq:hpd_set}
\end{equation}
The set keeps every outcome whose predictive density is at least $e^{-\tau}$. When $\hat p_\phi(\cdot\mid x)$ has well-separated modes, the set can
therefore consist of several disjoint intervals and leave out the low-density gaps between them.

To account for differences in predictive density scales across inputs,
we also consider a \emph{mass-normalised non-conformity score}, which is closely related to
HPD-split \citep{izbicki2022cd} and
measures the total predictive probability of outcomes with density
greater than or equal to that of $y$:
\begin{equation}
A_\phi^{\mathrm{mass}}(x,y)
=\int
\mathbf 1\!\left\{\hat p_\phi(y'\mid x)\ge\hat p_\phi(y\mid x)\right\}
\hat p_\phi(y'\mid x)\,d\mu(y').
\label{eq:score-mass}
\end{equation}
The density-level score applies the same density cutoff across inputs.
For the mass-normalised score, suppose that, for each fixed $x$, the random
variable $\hat p_\phi(Y'\mid x)$ has an atom-free distribution when
$Y'\sim\hat p_\phi(\cdot\mid x)$. With exact integration,
thresholding $A_\phi^{\mathrm{mass}}$ at $\tau\in(0,1)$ then gives a region
of predictive probability mass $\tau$ at each input. This condition concerns
the fitted predictive density and does not require correct specification.
With density-level ties or numerical approximation, the predictive mass
need not equal $\tau$; coverage validity instead follows by calibrating the
implemented score, as described in Appendix~\ref{app:numerical-scores}.
We include both scores as candidate structures in our optimisation framework.

Posterior predictive densities and HPD masses are approximated by Monte
Carlo or numerical integration. We treat such approximations as part of the
non-conformity scores. Appendix~\ref{app:numerical-scores} states how to handle the auxiliary
randomness so that the coverage guarantee remains valid.

\subsection{Selection over a finite structural library}
\label{sec:finite-library-opt}

Our optimisation objective is to find the structure $\phi$ and conformal
threshold $\tau$ that minimise the expected prediction-set size
while keeping the miscoverage risk below or equal to a target
level $\alpha\in(0,1)$:
\begin{equation}
\inf_{\phi\in\Phi,\,\tau\in\mathbb R}
V(\phi,\tau)
\quad\text{subject to}\quad
R(\phi,\tau)\le\alpha.
\label{eq:design}
\end{equation}
According to \eqref{eq:nesting}, the smallest prediction set satisfying the
coverage requirement is obtained at the smallest feasible threshold:
\begin{equation}
\tau_\phi^\star=\inf\{\tau:R(\phi,\tau)\le\alpha\}.
\label{eq:pop-threshold}
\end{equation}
When this threshold is attained, the optimisation problem
\eqref{eq:design} reduces to selecting the structure with the
smallest expected prediction-set size:
\begin{equation}
V^\star(\Phi)=\min_{\phi\in\Phi}V(\phi,\tau_\phi^\star).
\label{eq:oracle-size}
\end{equation}
We define this expected prediction-set size $V^\star(\Phi)$ as the \emph{oracle size} of a library.
By adding HPD-based candidates to a library, we expand the available prediction-set geometries and therefore enlarge the library. For an enlarged library
$\Phi'\supseteq\Phi$, we define the \emph{oracle gain} as
$V^\star(\Phi)-V^\star(\Phi')\geq 0$.

\paragraph{Value of disconnected regions.}
\label{sec:theory-value}
To understand how much efficiency can be gained by including HPD
regions in the library, we consider a simple Gaussian mixture:
\[
Y\sim\tfrac12\mathcal N(-a,1)+\tfrac12\mathcal N(a,1),
\qquad a\geq 0,
\]
where $2a$ controls the separation between the two mixture
components. For a target miscoverage level $\alpha\in(0,1/2)$,
let $V_{\mathrm{HPD}}(a)$ denote the
size of the HPD region with coverage $1-\alpha$, and $V_{\mathrm{conn}}(a)$ is the size of the shortest connected interval with the same coverage guarantee. The oracle gain of including HPD regions is therefore $V_{\mathrm{conn}}(a)-V_{\mathrm{HPD}}(a)$.

\begin{proposition}[Value of disconnected regions]
\label{prop:th-mixture}
For the Gaussian mixture above:
\begin{enumerate}
  \item[(i)] If $a\leq 1$, the density is log-concave and
  $V_{\mathrm{HPD}}(a)=V_{\mathrm{conn}}(a)$.
  \item[(ii)] For every $a\geq 0$,
  \begin{equation*}
    V_{\mathrm{HPD}}(a)\leq 4z_{1-\alpha/2},
    \qquad
    V_{\mathrm{conn}}(a)\geq 2a+2z_{1-2\alpha},
    \label{eq:th-mixture-bounds}
  \end{equation*}
  and hence
  $V_{\mathrm{conn}}(a)-V_{\mathrm{HPD}}(a)
  \geq 2a-c_\alpha$, where
  $c_\alpha=4z_{1-\alpha/2}-2z_{1-2\alpha}$.
\end{enumerate}
\end{proposition}

Proposition~\ref{prop:th-mixture} shows that HPD regions offer
no efficiency gain when the mixture is unimodal ($a\leq 1$).
As the modes become increasingly separated, the efficiency advantage of HPD regions becomes significant. For $\alpha=0.1$, the oracle gain, computed numerically, increases from $0.15$ to $1.98$ and $7.98$ as $a$ increases from $2$ to $3$ and $6$, respectively.

These results establish the potential efficiency gain of HPD
geometry under the underlying predictive density. Section~\ref{sec:experiments} investigates how much of this gain can be realised when structures are selected and calibrated using finite data under different underlying distributions.

\paragraph{Deployed size.}
The optimisation framework returns a tuned pair $(\widehat\phi,\widehat\tau)$ that depends on the data. Its \emph{deployed size} is
\begin{equation}
\overline V
=\mathbb E\bigl[V(\widehat\phi,\widehat\tau)
\,\big|\,\Dtrain\bigr],
\label{eq:deployed-size}
\end{equation}
where the expectation is over the held-out data used to construct
$(\widehat\phi,\widehat\tau)$. We write $\overline V_{\mathrm C}$ and
$\overline V_{\mathrm D}(c)$ for the coupled and decoupled regimes of
Section~\ref{sec:certification}. Different libraries have different oracle
sizes. Comparisons across libraries therefore use the excess deployed size
$\overline V-V^\star(\Phi)$.

\paragraph{Estimated size.}
Both regimes rank candidates by their estimated set size. For a sample
$\mathcal S$, define
\begin{equation*}
\widehat V_{\mathcal S}(\phi,\tau)
=\frac{1}{|\mathcal S|}
\sum_{(X_i,Y_i)\in\mathcal S}
\mu\bigl(C_{\phi,\tau}(X_i)\bigr).
\label{eq:empirical-size}
\end{equation*}

\subsection{A matched calibration guarantee}
\label{sec:certification}

The coupled and decoupled regimes have been framed by the efficiency-first
conformal prediction (EFCP) and validity-first conformal prediction (VFCP)
constructions of \citet{yang2025selection}. In their native forms, the two
regimes give different kinds of guarantee: native coupled calibration keeps
only an approximate marginal coverage bound, whereas native decoupled
calibration keeps the exact split-conformal marginal guarantee. A difference
in set size between the native regimes would therefore mix two coverage guarantees. To compare
the regimes on equal terms, we define \emph{matched} versions, marked with
the suffix HP (high probability), that satisfy the same
\emph{training-conditional guarantee}. Under this guarantee, with
probability at least $1-\delta$ over the held-out data used to construct the
set, the deployed set has miscoverage risk at most $\alpha$:
\begin{equation}
\Pr_{\Dhold}\!\left\{
R(\widehat\phi,\widehat\tau)\le\alpha
\,\middle|\,\Dtrain
\right\}\ge 1-\delta,
\qquad \alpha,\delta\in(0,1).
\label{eq:common-target}
\end{equation}
Guarantees of this form are also called PAC (probably approximately correct)
guarantees \citep{vovk2012conditional,park2020pac}. The decoupled regime
satisfies a stronger version, which conditions on both the training and the
tuning data as shown in Table~\ref{tab:rules}.

For $N$ calibration points, let $k_\alpha(N)=\lceil(N+1)(1-\alpha)\rceil$ be
the usual marginal split-conformal index. For $\delta'\in(0,1)$, define
\begin{equation}
k_{\alpha,\delta'}(N)
=\min\left\{
k\in\{1,\ldots,N\}:
I_{1-\alpha}(k,N+1-k)\le\delta'
\right\},
\label{eq:conf-index}
\end{equation}
where $I_q(a,b)$ is the regularised incomplete Beta function. If the set in
\eqref{eq:conf-index} is empty, we set $k_{\alpha,\delta'}(N)=N+1$.
Throughout, the $(N+1)$st order statistic is taken to be $+\infty$, and
$C_{\phi,+\infty}(x)=\mathcal Y$.

Fix a structure, and let $Z_{(1)}^\phi\le\cdots\le Z_{(N)}^\phi$ be the
ordered scores of $N$ calibration points. Suppose these points are i.i.d.\
conditional on the information fixed before calibration. Then
$F_\phi(Z_{(k)}^\phi)$ stochastically dominates a $\mathrm{Beta}(k,N+1-k)$
variable, so
\begin{equation}
\Pr\bigl\{R(\phi,Z_{(k)}^\phi)>\alpha\bigr\}
=\Pr\bigl\{F_\phi(Z_{(k)}^\phi)<1-\alpha\bigr\}
\le I_{1-\alpha}(k,N+1-k).
\label{eq:beta-law}
\end{equation}
When $F_\phi$ is continuous, \eqref{eq:beta-law} holds with equality. Here and below, probabilities condition on
the information fixed before the relevant calibration step.
Equation~\eqref{eq:beta-law} is the exact order-statistic calibration on
which the matched regimes are built \citep{vovk2012conditional,park2020pac}.

\begin{table}[t]
\centering
\small
\caption{The four optimisation regimes. Native regimes use the marginal index
$k_\alpha$; matched (HP) regimes use the index $k_{\alpha,\delta'}$ of
\eqref{eq:conf-index} and satisfy the common target
\eqref{eq:common-target}.}
\label{tab:rules}
\begin{tabular}{@{}lllll@{}}
\toprule
Rule & Selects on & Calibrates on & Index & Guarantee \\
\midrule
EFCP (native coupled)    & $\Dhold$ & $\Dhold$ & $k_\alpha(n)$ & approximate marginal \\
EFCP-HP (matched coupled)& $\Dhold$ & $\Dhold$ & $k_{\alpha,\delta/M}(n)$ & $(\alpha,\delta)$, Prop.~\ref{prop:coupled-hp} \\
VFCP (native decoupled)  & $\Dtune$ & $\Dcal$  & $k_\alpha(m)$ & exact marginal, \eqref{eq:decoupled_coverage} \\
VFCP-HP (matched decoupled) & $\Dtune$ & $\Dcal$ & $k_{\alpha,\delta}(m)$ & $(\alpha,\delta)$, \eqref{eq:vfcp-hp} \\
\bottomrule
\end{tabular}
\end{table}

\subsubsection{Coupled selection and calibration}
\label{sec:coupled}

The coupled regime uses the whole held-out sample $\Dhold$, of size $n$,
both to select a structure and to calibrate it. For each $\phi$, we compute
its scores on this sample and their order statistics
$Z_{(1)}^\phi\le\cdots\le Z_{(n)}^\phi$. Given a common index $k$, let
$\widehat\tau_\phi=Z_{(k)}^\phi$ and select
\begin{equation}
\widehat\phi_{\mathrm C}
\in\arg\min_{\phi\in\Phi}
\widehat V_{\Dhold}
(\phi,\widehat\tau_\phi),
\qquad
\widehat\tau_{\mathrm C}
=\widehat\tau_{\widehat\phi_{\mathrm C}}.
\label{eq:coupled-select}
\end{equation}
As a result, the coupled regime will be affected by random data noise that tends to select a candidate whose
held-out scores happen to be low empirically.

\paragraph{Native coupled regime (EFCP).}
Taking $k=k_\alpha(n)$ gives the EFCP rule of \citet{yang2025selection}.
Because of the selection effect just described, its coverage is not
guaranteed to reach $1-\alpha$; \citet{yang2025selection} show that the
shortfall is of order $\sqrt{\log M/n}$.

\paragraph{Matched coupled regime (EFCP-HP).}
Taking $k=k_{\alpha,\delta/M}(n)$ instead protects each candidate at level
$\delta/M$. By the union bound (the Bonferroni correction), this protects the
selected candidate at level $\delta$. The following standard result
\citep{vovk2012conditional,park2020pac} states this formally.
\begin{proposition}[Validity of the matched coupled regime]
\label{prop:coupled-hp}
Suppose that the held-out observations are i.i.d.\ conditional on
$\Dtrain$. Then \eqref{eq:coupled-select} with
$k=k_{\alpha,\delta/M}(n)$ satisfies
\begin{equation*}
\Pr_{\Dhold}
\left\{
R(\widehat\phi_{\mathrm C},\widehat\tau_{\mathrm C})\le\alpha
\,\middle|\,\Dtrain
\right\}\ge1-\delta.
\label{eq:coupled_guarantee}
\end{equation*}
\end{proposition}
\begin{proof}
By \eqref{eq:beta-law}, or trivially for the $+\infty$ threshold, each fixed
candidate violates the target with probability at most $\delta/M$. The event
that the selected candidate violates the target is contained in the union of
these $M$ events, and the union has probability at most $\delta$.
\end{proof}
When a finite threshold is feasible, the matched coupled regime agrees
with the $L^{+}$ threshold rule of \citet{snell2025conformal} for $M=1$
and with its Bonferroni-adjusted version for $M>1$. Below the required
sample budget, our rule uses the full-set fallback
(Remark~\ref{rem:lplus} in Appendix~\ref{app:lplus}).

\subsubsection{Decoupled selection and recalibration}
\label{sec:decoupled}

The decoupled regime selects a structure on $\Dtune$ and keeps the
independent sample $\Dcal$ for final calibration, as in the VFCP
construction of \citet{yang2025selection}. For each $\phi$, let
$\widetilde\tau_\phi$ be a temporary threshold computed on the tuning sample
with an index rule fixed in advance (by default $k_\alpha(n_{\mathrm T})$).
The rule then selects
\begin{equation}
\widehat\phi_{\mathrm T}
\in\arg\min_{\phi\in\Phi}
\widehat V_{\Dtune}
(\phi,\widetilde\tau_\phi),
\label{eq:decoupled-select}
\end{equation}
After selection, the temporary threshold is discarded. On $\Dcal$, we compute the scores of the selected structure,
$Z_i=A_{\widehat\phi_{\mathrm T}}(X_i,Y_i)$, and their order statistics
$Z_{(1)}\le\cdots\le Z_{(m)}$. 

\paragraph{Native decoupled regime (VFCP).}
Taking $\widehat\tau_{\mathrm D}=Z_{(k_\alpha(m))}$ gives the usual
split-conformal marginal guarantee, conditional on the training and tuning
data:
\begin{equation}
\Pr_{\Dcal,(X_{\mathrm{new}},Y_{\mathrm{new}})}
\left\{
Y_{\mathrm{new}}\in
C_{\widehat\phi_{\mathrm T},\widehat\tau_{\mathrm D}}
(X_{\mathrm{new}})
\,\middle|\,
\Dtrain,\Dtune
\right\}\ge1-\alpha.
\label{eq:decoupled_coverage}
\end{equation}

\paragraph{Matched decoupled regime (VFCP-HP).}
Taking $\widehat\tau_{\mathrm D}^{\mathrm{HP}}=Z_{(k_{\alpha,\delta}(m))}$
instead gives, by \eqref{eq:beta-law},
\begin{equation}
\Pr_{\Dcal}
\left\{
R(\widehat\phi_{\mathrm T},
\widehat\tau_{\mathrm D}^{\mathrm{HP}})\le\alpha
\,\middle|\,
\Dtrain,\Dtune
\right\}\ge1-\delta.
\label{eq:vfcp-hp}
\end{equation}

\subsection{Calibration levels and break-even allocations}
\label{sec:comparison-levels}

The two matched optimisation regimes pay differently for a library of $M$ candidates. The coupled regime uses a Bonferroni correction to protect each of the $M$ structures in the library, so it calibrates at level $\delta/M$. The decoupled regime calibrates at level $\delta$, because the selected structure is separated from $\Dcal$, but it calibrates on fewer data points. For $N$ calibration points and
$\delta'\in(0,1)$, write $\rho(N,\delta')$ for the order-statistic level of
the matched conformal threshold. The calibration levels of the two regimes are then
\begin{equation}
\rho(N,\delta')=\frac{k_{\alpha,\delta'}(N)}{N+1},
\qquad
\rho_{\mathrm C}=\rho(n,\delta/M),
\qquad
\rho_{\mathrm D}=\rho(m,\delta).
\label{eq:nominal-levels}
\end{equation}

\paragraph{Break-even allocations.}
For a fixed held-out budget $n$, we compare allocations between
structure selection and calibration to determine when the decoupled
regime has smaller expected deployed sets under the same coverage
guarantee.

We first define the \emph{calibration break-even} as the allocation
threshold beyond which decoupled calibration becomes less
conservative than coupled calibration
($\rho_{\mathrm D}<\rho_{\mathrm C}$).

To compare the final prediction-set sizes, we define the set
of favourable allocations as
\begin{equation}
\mathcal C_{\mathrm D}
=\bigl\{c\in(0,1):\overline V_{\mathrm D}(c)
<\overline V_{\mathrm C}\bigr\}.
\label{eq:winning-set}
\end{equation}
Increasing $c$ provides more data for calibration but leaves
less data for structure selection. The final prediction-set
size therefore depends on the balance between these two steps.
When $\mathcal C_{\mathrm D}=(c_0,1)$, we define $c_0$ as the
\emph{deployment break-even}. Sections~\ref{sec:theory} and~\ref{sec:experiments}
investigate these allocations theoretically and empirically,
respectively.
\FloatBarrier
\section{Theoretical Analysis}
\label{sec:theory}

Under the matched coverage guarantee, the relative efficiency of coupled 
and decoupled optimisation depends on how the held-out data are allocated 
between structure selection and calibration. We derive the calibration 
break-even allocation, characterise the first-order behaviour of deployed 
set sizes, and examine how candidate quality, dependence, and selection 
noise determine the relative performance of the two regimes. We further 
decompose the calibration cost of coupling to identify its underlying 
sources.

The analysis applies to finite libraries, including those constructed 
from misspecified predictive models (Appendix~\ref{sec:theory-scope}). 
Finite-sample size bounds and proofs are given in 
Appendices~\ref{sec:theory-size} and~\ref{app:theory-proofs}.

Throughout, $\alpha\in(0,1)$ is fixed, $\delta\in(0,1/2)$, 
$M=|\Phibold|\ge2$, $n=|\Dhold|$, and $m=|\Dcal|=cn$. 
We write $z_u$ for the standard normal $u$-quantile and
$\sigma_\alpha=\sqrt{\alpha(1-\alpha)}$.

\subsection{Calibration break-even}
\label{sec:theory-indices}
\label{sec:theory-breakeven}

We measure the calibration cost by the excess calibration level
\begin{equation*}
  \Delta(m,\delta')=\rho(m,\delta')-(1-\alpha),
  \label{eq:th-rho-delta}
\end{equation*}
where $\rho$ is defined in \eqref{eq:nominal-levels}.
For a fixed structure with continuous scores, 
$\Delta(m,\delta')$ measures the expected coverage above the target 
$1-\alpha$ by \eqref{eq:beta-law}, with coverage one for the 
full-set fallback. The coupled and decoupled regimes incur 
calibration costs of $\Delta_{\mathrm C}=\Delta(n,\delta/M)$ and
$\Delta_{\mathrm D}=\Delta(m,\delta)$, respectively.

\paragraph{Large-sample allocation.}
By Lemma~\ref{lem:th-binom-clt},
$\sqrt n\,\Delta_{\mathrm C}\to z_{1-\delta/M}\sigma_\alpha$ and
$\sqrt m\,\Delta_{\mathrm D}\to z_{1-\delta}\sigma_\alpha$.
With $m/n\to c$, the two calibration costs agree to first order at
\begin{equation}
  c^\ast=\left(\frac{z_{1-\delta}}{z_{1-\delta/M}}\right)^2.
  \label{eq:th-cstar}
\end{equation}
For sufficiently large $n$, decoupled calibration is less 
conservative at fixed $c>c^\ast$, while coupled calibration 
is less conservative at fixed $c<c^\ast$.
As $M$ increases, the Bonferroni correction becomes more costly,
lowering the allocation fraction required for decoupling.
For $\delta=0.1$, $c^\ast$ decreases from $0.607$ to $0.389$
and $0.303$ as $M$ increases from $2$ to $5$ and $10$.

\paragraph{Finite-sample allocation.}
At finite sample sizes, the discreteness of the calibration indices 
can produce multiple crossings. We define the exact break-even 
as the start of a persistent calibration advantage for the 
decoupled regime.

\begin{definition}[Break-even calibration size]
\label{def:th-breakeven}
For a held-out budget $n\ge2$ and $M\ge2$, let $m^\ast(n)$ be the smallest
$m\in\{1,\dots,n\}$ such that
\begin{equation}
  \rho(m',\delta)<\rho(n,\delta/M)
  \quad\text{for every } m'\in\{m,\dots,n-1\}.
  \label{eq:th-breakeven-def}
\end{equation}
\end{definition}

The value $m^\ast(n)=n$ corresponds to the absence of a persistent
calibration advantage at an interior allocation.
The exact break-even fraction $m^\ast(n)/n$ converges to $c^\ast$
(Theorem~\ref{thm:th-breakeven}). At $M=10$ and $n=1000$, 
decoupled calibration requires approximately $37\%$ of the 
held-out data to achieve a persistent advantage, compared with 
the asymptotic break-even of $30\%$ 
(Table~\ref{tab:th-breakeven}).

\begin{table}[t]
\centering
\small
\caption{Exact break-even allocation fraction $m^\ast(n)/n$
(Definition~\ref{def:th-breakeven}) for $\alpha=\delta=0.1$, computed from
\eqref{eq:conf-index} by enumeration. The last column is the limit $c^\ast$
of Theorem~\ref{thm:th-breakeven}, defined in \eqref{eq:th-cstar}. The
non-monotonicity in $n$ reflects the discreteness of the indices
(Appendix~\ref{app:breakeven-discreteness}).}
\label{tab:th-breakeven}
\begin{tabular}{@{}lcccccc@{}}
\toprule
 & $n=200$ & $n=500$ & $n=1000$ & $n=5000$ & $n=20000$ & $c^\ast$ \\
\midrule
$M=2$  & 0.700 & 0.670 & 0.707 & 0.626 & 0.615 & 0.607 \\
$M=10$ & 0.390 & 0.374 & 0.368 & 0.324 & 0.317 & 0.303 \\
$M=50$ & 0.260 & 0.256 & 0.245 & 0.218 & 0.210 & 0.198 \\
\bottomrule
\end{tabular}
\end{table}

\subsection{Deployment break-even}
\label{sec:theory-local}

Increasing the allocation fraction reduces the first-order calibration 
cost while leaving fewer observations for structure selection. 
We analyse how these two effects jointly determine the expected 
deployed sizes of the coupled and decoupled regimes.

\paragraph{Size-risk frontier.}
For $\phi\in\Phibold$ and $u\in(0,1)$, let
$\tau_\phi(u)=\inf\{\tau:F_\phi(\tau)\ge1-u\}$ and define the
\emph{size-risk frontier}
\begin{equation}
  v_\phi(u)=V\big(\phi,\tau_\phi(u)\big),
  \label{eq:th-frontier}
\end{equation}
which gives the minimum expected set size of structure $\phi$
at miscoverage level $u$. By nestedness, $v_\phi$ is non-increasing.
At the target risk $\alpha$, we have 
$v_\phi(\alpha)=V(\phi,\tau^\star_\phi)$, with $\tau^\star_\phi$
from \eqref{eq:pop-threshold}. The library oracle size is therefore
\begin{equation}
  V^\star=V^\star(\Phibold)=\min_{\phi\in\Phibold}v_\phi(\alpha).
  \label{eq:th-oracle-value}
\end{equation}

We consider a sequence of problems in which differences in candidate
oracle sizes can be of the same order as sampling fluctuations,
$n^{-1/2}$. Let $V_n^\star$ denote the oracle size at sample size $n$.
For each candidate, $h_\phi$ captures how far its oracle size is 
from the library optimum on the root-$n$ scale, and $\lambda_\phi$ 
describes how sensitive its set size is to changes in coverage.
The random terms $G_\phi$ and $W_\phi$ capture the sampling 
fluctuations in calibration and expected set-size estimation, 
respectively.

Let $m/n\to c\in(0,1)$, and let $(G,W)$ be the centred joint
Gaussian limit of these fluctuations.
Appendix~\ref{app:local-assumptions} provides the formal definitions 
and regularity assumptions, including \eqref{eq:th-local-frontier} 
and \eqref{eq:th-local-cov}.

Write $\Phibold_0=\{\phi:h_\phi<\infty\}$ for the candidates 
that compete on the root-$n$ scale, and set
$z_{\mathrm C}=z_{1-\delta/M}$ and $z_{\mathrm D}=z_{1-\delta}$.
Let $(G^{\mathrm C},W^{\mathrm C})$ and 
$(G^{\mathrm T},W^{\mathrm T})$ follow the limit law of $(G,W)$,
corresponding to $\Dhold$ and $\Dtune$, respectively.
Let $G^{\mathrm D}$ be an independent copy of the $G$ block,
representing the final calibration fluctuations on $\Dcal$.
The limiting selection rules are
\begin{align}
  J_{\mathrm C}
  &=\arg\min_{\phi\in\Phibold_0}
  \left\{h_\phi+\lambda_\phi(z_{\mathrm C}\sigma_\alpha+G^{\mathrm C}_\phi)
  +W^{\mathrm C}_\phi\right\},
  \label{eq:th-local-jc}\\
  J_{\mathrm T}
  &=\arg\min_{\phi\in\Phibold_0}
  \left\{h_\phi+
  \frac{\lambda_\phi G^{\mathrm T}_\phi+W^{\mathrm T}_\phi}{\sqrt{1-c}}
  \right\}.
  \label{eq:th-local-jt}
\end{align}

The following theorem describes the leading effects of selection and
calibration on deployed set size. Assumption~\ref{ass:th-local} uses a
fixed finite candidate index set, continuous score distributions, and
local linear expansions of the size--risk frontiers. It also requires
a joint Gaussian limit for empirical coverage and set-size fluctuations,
stochastic equicontinuity of size estimation on the risk scale, and
almost-sure uniqueness of the limiting selectors. The expectation
conclusions additionally require the uniform integrability stated in
the theorem. These are local asymptotic conditions; the finite-sample
coverage guarantees do not require them.

\begin{theorem}[First-order deployed-size limits]
\label{thm:th-local}
Under Assumption~\ref{ass:th-local}, the matched coupled and decoupled
regimes satisfy
\begin{align}
  \sqrt n\Big\{V(\widehat\phi_{\mathrm C},\widehat\tau_{\mathrm C})-V_n^\star\Big\}
  &\Rightarrow
  Q_{\mathrm C}
  :=h_{J_{\mathrm C}}+
  \lambda_{J_{\mathrm C}}
  (z_{\mathrm C}\sigma_\alpha+G^{\mathrm C}_{J_{\mathrm C}}),
  \label{eq:th-local-qc}\\
  \sqrt n\Big\{V(\widehat\phi_{\mathrm T},\widehat\tau^{\mathrm{HP}}_{\mathrm D})-V_n^\star\Big\}
  &\Rightarrow
  Q_{\mathrm D}
  :=h_{J_{\mathrm T}}+
  \frac{\lambda_{J_{\mathrm T}}}{\sqrt c}
  (z_{\mathrm D}\sigma_\alpha+G^{\mathrm D}_{J_{\mathrm T}}).
  \label{eq:th-local-qd}
\end{align}
If both scaled deployed-size sequences are uniformly integrable,
their expectations converge to $\mathbb E Q_{\mathrm C}$ and
$\mathbb E Q_{\mathrm D}$, respectively. In particular,
\begin{equation}
  \mathbb E Q_{\mathrm D}
  =\mathbb E h_{J_{\mathrm T}}
  +\frac{z_{\mathrm D}\sigma_\alpha}{\sqrt c}
  \mathbb E\lambda_{J_{\mathrm T}}.
  \label{eq:th-local-ed}
\end{equation}
\end{theorem}

Both regimes incur two sources of excess set size: the oracle size
gap of the selected candidate and the change in its set size due to
calibration. 
In the decoupled regime, independent final calibration means that
calibration fluctuations average to zero. Equation~\eqref{eq:th-local-ed}
expresses the expected excess set size as the sum of the cost of
selecting a suboptimal candidate and the cost of calibrating it.
Increasing $c$ reduces the calibration cost through $1/\sqrt c$,
but leaves fewer observations for structure selection, amplifying
the selection noise through $1/\sqrt{1-c}$ in \eqref{eq:th-local-jt}.

In the coupled regime, selection and calibration use the same data.
Favourable calibration fluctuations can make certain candidates
appear smaller and increase their chances of being selected.
This can reduce the expected deployed set size, particularly when
candidates have similar oracle sizes. The extent of this advantage
depends on the dependence among candidates and the interaction
between calibration and size-estimation noise.

We define the first-order favourable allocations for decoupled
optimisation as
\begin{equation}
  \mathcal C^{(1)}_{\mathrm D}
  =\bigl\{c\in(0,1):\mathbb E Q_{\mathrm D}(c)<\mathbb E Q_{\mathrm C}\bigr\}.
  \label{eq:winning-set-first}
\end{equation}
Under the expectation conditions of Theorem~\ref{thm:th-local},
each fixed allocation in $\mathcal C^{(1)}_{\mathrm D}$ belongs to
$\mathcal C_{\mathrm D}$ in \eqref{eq:winning-set} for sufficiently
large $n$. Similarly, coupled optimisation produces smaller
expected sets when $\mathbb E Q_{\mathrm C}<\mathbb E Q_{\mathrm D}(c)$
for sufficiently large $n$.

\paragraph{When one candidate is clearly best.}
Suppose one candidate has a substantially smaller oracle size than
the others, so that its advantage dominates sampling fluctuations
($h_\phi=0$ for this candidate and $h_\phi=+\infty$ for all others).
Both regimes then select the same candidate asymptotically, and their
relative efficiency is determined by calibration. Under the expectation
conditions of Theorem~\ref{thm:th-local}, decoupled optimisation produces
smaller first-order expected sets exactly when $c>c^\ast$, giving
$\mathcal C^{(1)}_{\mathrm D}=(c^\ast,1)$
(Corollary~\ref{cor:th-separated}).

\paragraph{When candidates compete.}
When several candidates have similar oracle sizes, sampling fluctuations
play a greater role in structure selection. Under the same expectation
conditions, with vanishing first-order coupled size-estimation noise
($W^{\mathrm C}=0$), decoupling can improve first-order deployment
efficiency only when $c>c^\ast$
(Corollary~\ref{cor:th-necessary}).
The allocation fraction required for smaller deployed sets can, however,
be substantially higher.

To examine the role of candidate dependence, we consider locally tied
candidates with equal frontier slopes and $W=0$.
Proposition~\ref{prop:th-effective} expresses the deployment break-even
$c^\ast_{\mathrm{dep}}$ as a function of the common pairwise correlation
$r$ between candidate coverage indicators.
Strongly correlated candidates tend to violate the coverage target
together, making the Bonferroni correction more conservative.
As correlation decreases, the coupled regime has more opportunities
to select candidates whose calibration fluctuations produce smaller sets.

Table~\ref{tab:th-effective} illustrates the effect of candidate
correlation on the deployment break-even. For $M=10$ and
$\alpha=\delta=0.1$, the deployment break-even of the decoupled
regime is $48.5\%$ at $r=0.9$, compared with the calibration
break-even of $30.3\%$. At $r=0.5$, the coupled regime produces
smaller first-order expected sets for every $c\in(0,1)$.

Further theoretical results, finite-sample bounds and numerical
evaluation of the first-order limits are given in
Appendices~\ref{app:deployment-results}, \ref{sec:theory-size}
and \ref{app:plugin}, respectively.

\begin{table}[t]
\centering
\small
\caption{Gaussian-limit illustration for tied, equal-slope candidates with
$\alpha=\delta=0.1$ and $W=0$. The values are computed from
Proposition~\ref{prop:th-effective} by one-dimensional Gaussian quadrature.
``none'' means that decoupling does not have smaller first-order expected
deployed size for any $c<1$.}
\label{tab:th-effective}
\begin{tabular}{@{}ccccc@{}}
\toprule
$M$ & $r$ & $\delta_{\mathrm{eff}}$ & calibration $c^\ast$ & deployment $c_{\mathrm{dep}}^\ast$ \\
\midrule
10 & 0    & 0.096 & 0.303 & none \\
10 & 0.5  & 0.067 & 0.303 & none \\
10 & 0.9  & 0.029 & 0.303 & 0.485 \\
10 & 0.99 & 0.015 & 0.303 & 0.348 \\
10 & 1    & 0.010 & 0.303 & 0.303 \\
50 & 0.5  & 0.050 & 0.198 & 0.990 \\
50 & 0.9  & 0.012 & 0.198 & 0.350 \\
50 & 0.99 & 0.004 & 0.198 & 0.233 \\
50 & 1    & 0.002 & 0.198 & 0.198 \\
\bottomrule
\end{tabular}
\end{table}

\subsection{Sources of the coupling cost}
\label{sec:comparison-benchmarks}

The Bonferroni correction increases the calibration index in the coupled
regime from $k_{\alpha,\delta}(n)$ to $k_{\alpha,\delta/M}(n)$.
To identify the sources of this increase, we introduce two population
benchmarks. The first accounts for dependence among candidates when
certifying the entire library, while the second certifies only the
candidate selected for deployment.

Write $\widehat\phi_{\mathrm C}(k)$ for the selector
\eqref{eq:coupled-select} at common index $k$, and set
$Z_{(n+1)}^\phi=+\infty$. Conditional on training, we define
\begin{align}
k_{\mathrm{SIM}}
&=\min\Bigl\{k:\Pr\bigl\{\exists\phi\in\Phi:
R(\phi,Z_{(k)}^\phi)>\alpha\bigr\}\le\delta\Bigr\},
\label{eq:oracle-sim}\\
k_{\mathrm{SA}}
&=\min\Bigl\{k:\Pr\bigl\{
R\bigl(\widehat\phi_{\mathrm C}(k),
Z_{(k)}^{\widehat\phi_{\mathrm C}(k)}\bigr)>\alpha
\bigr\}\le\delta\Bigr\},
\label{eq:oracle-sa}
\end{align}
where the minima range over $\{1,\ldots,n+1\}$ and the probabilities
are evaluated under the population distribution.
The \emph{oracle simultaneous} index $k_{\mathrm{SIM}}$ certifies
all candidates jointly, while the \emph{oracle selection-aware}
index $k_{\mathrm{SA}}$ certifies only the selected candidate.
We refer to the corresponding variants of the coupled regime as
EFCP-SIM and EFCP-SA, respectively.

As $k$ increases, the simultaneous violation probability is
non-increasing. For EFCP-SA, changing $k$ can also change which
candidate is selected, leading to a potentially non-monotonic
violation probability.

Bonferroni provides an upper bound on the simultaneous index, and
simultaneous certification also guarantees coverage of the selected
candidate. Hence
\begin{equation}
k_{\mathrm{SA}}\le k_{\mathrm{SIM}}
\le k_{\alpha,\delta/M}(n).
\label{eq:oracle-ladder-order}
\end{equation}
We estimate both oracle indices by simulation from the known
data-generating process in Section~\ref{sec:experiments}.

\paragraph{Decomposing the cost of coupling regime.}
Using the single-candidate calibration index $k_{\alpha,\delta}(n)$
as a reference, we decompose the additional calibration cost into
three components:
\begin{equation}
\begin{aligned}
k_{\alpha,\delta/M}(n)-k_{\alpha,\delta}(n)
&=\underbrace{k_{\alpha,\delta/M}(n)-k_{\mathrm{SIM}}}_{\text{union-bound slack}}
+\underbrace{k_{\mathrm{SIM}}-k_{\mathrm{SA}}}_{\text{protecting unselected candidates}}\\
&\quad+\underbrace{k_{\mathrm{SA}}-k_{\alpha,\delta}(n)}_{\text{residual reuse}}.
\end{aligned}
\label{eq:cost-decomposition}
\end{equation}

\begin{itemize}
  \item \emph{Union-bound slack}: the additional calibration cost
  incurred by using the Bonferroni correction instead of accounting
  for overlap between candidate violation events.

  \item \emph{Protecting unselected candidates}: the additional cost
  of certifying the entire library beyond the certification required
  for the selected candidate.

  \item \emph{Residual reuse}: the change in the calibration index arising from using the same data for structure selection and calibration, relative to calibrating a candidate fixed in advance.
\end{itemize}

The first two components are non-negative by
\eqref{eq:oracle-ladder-order}, while residual reuse can have either
sign. The size-risk frontiers determine how these index differences
translate into differences in deployed set size.

For locally tied candidates with equal frontier slopes and $W=0$,
coupled selection favours the candidate with the smallest limiting
calibration fluctuation. In this setting, simultaneous and
selection-aware certification have the same first-order calibration
cost, giving $k_{\mathrm{SIM}}-k_{\mathrm{SA}}=o(\sqrt n)$.
The first-order union-bound slack increases weakly with candidate
correlation $r$ (Proposition~\ref{prop:th-effective}).
\section{Experiments}
\label{sec:experiments}

Our experiments address two questions: when does incorporating HPD scores improve prediction-set efficiency, and how much of this gain can be realised through coupled and decoupled optimisation?
We first compare libraries with different prediction-set geometries and then examine the efficiency of competing optimisation regimes within the same library and amount of held-out data.

\subsection{Experimental setup}
\label{sec:exp-setup}

We consider four underlying data generating settings: a well-separated multimodal 
mixture, an overlapping mixture with unequal component weights 
(overlapping distributions), a unimodal mixture, and a misspecified setting with 
quadratic component means and Student-$t_4$ noise.

Using the same fitted predictive distribution, we construct a 
connected library ($M=3$) containing residual, standardised-residual and equal-tailed non-conformity scores, and an HPD library ($M=5$) that additionally 
includes density-level and mass-normalised scores (Section \ref{sec:hpd-structures}). This allows us 
to examine the efficiency gains from introducing alternative 
prediction-set geometries and score normalisations.

We compare EFCP-HP (matched coupled regime) and VFCP-HP (matched decoupled regime) as discussed in Table \ref{tab:rules} under the common training-conditional 
PAC guarantee \eqref{eq:common-target}, with $\alpha=\delta=0.1$.
We first examine a range of allocation fractions $\mathcal C$ as discussed in Section \ref{sec:comparison-levels} using 300 paired seeds and held-out budgets of $n\in\{200,1000\}$. We then evaluate the methods on 700 independent validation seeds. Within each paired comparison, all methods share the same fitted predictor and held-out observations.

Appendix~\ref{app:exp-matched} provides the detailed experimental configurations, evaluation metrics and uncertainty estimation procedures. The additional dependence-aware methods are described in Appendix~\ref{app:exp-baselines}.

\subsection{When is HPD prediction-set geometry worthwhile?}
\label{sec:exp-value}
\label{sec:exp-deployed}

At $n=1000$, we measure the gains from adding HPD scores to the
connected library in terms of deployed size under regime $P$ and
oracle size:
\begin{equation*}
G_P=\overline V_P(\Phi_{\mathrm{connected}})
    -\overline V_P(\Phi_{\mathrm{HPD}}),\qquad
G^\star=V^\star(\Phi_{\mathrm{connected}})-V^\star(\Phi_{\mathrm{HPD}}).
\label{eq:exp-deployed-gain}
\end{equation*}
Positive gains indicate smaller prediction sets.

\begin{figure}[t]
\centering
\includegraphics[width=\linewidth]{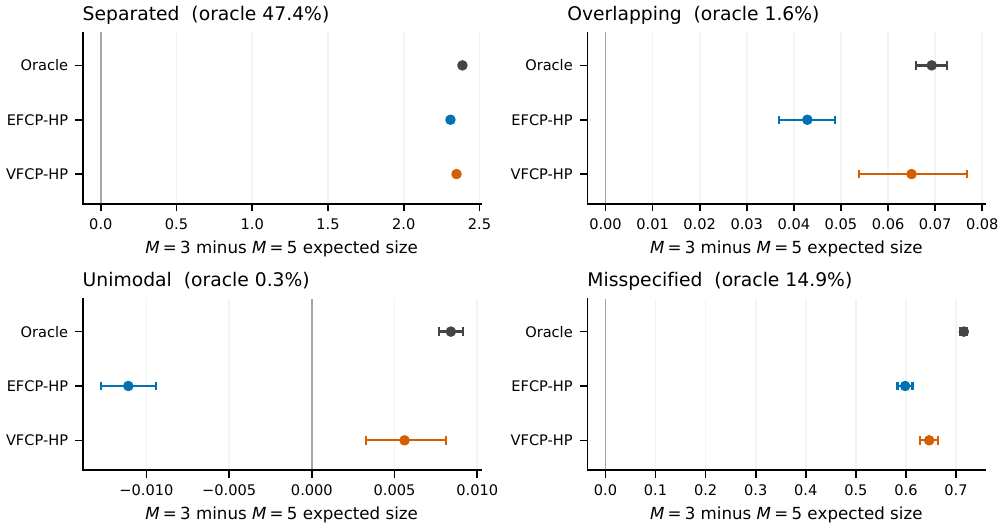}
\caption{Oracle and deployed gains from enlarging the connected library ($M=3$) with HPD scores ($M=5$): 300 paired seeds, $n=1000$, $\alpha=\delta=0.1$, VFCP-HP at $c=0.75$. Points are $M=3$ minus $M=5$ expected size; bars are 95\% paired seed-bootstrap intervals. Percentages are oracle reductions relative to the connected-library oracle. Horizontal scales differ across panels.}
\label{fig:exp-geometry}
\end{figure}

Under the initial grid evaluation, adding HPD non-conformity scores reduces oracle size by 47.4\% in the separated setting, 14.9\% under misspecification,
1.6\% in the overlapping setting and 0.3\% in the unimodal setting
(Figure~\ref{fig:exp-geometry}). The large gain for separated modes and
the small unimodal gain agree with Proposition~\ref{prop:th-mixture}.

At $c=0.75$, the decoupled regime (VFCP-HP) retains approximately 98\%,
94\% and 90\% of the oracle gain in the separated, overlapping and
misspecified settings, compared with 97\%, 62\% and 84\% for the
coupled regime (EFCP-HP). In the separated setting, adding HPD scores
reduces deployed size by 2.31--2.35, nearly fifty times the difference
of 0.048 between the two regimes within the HPD library
(Appendix~\ref{app:exp-library}).

\paragraph{Library complexity.}
Adding four tempered (scale-inflated) candidates to the HPD library ($M=5$ to $M=9$)
reduces the oracle size by at most 0.022, yet increases the mean deployed
size of EFCP-HP in all four settings and VFCP-HP in three
(Table~\ref{tab:app-exp-tempered}). In the overlapping setting, mean size
increases by 0.0213 (paired SE 0.0013) in the coupled regime and by
0.0036 (SE 0.0031) in the decoupled regime. Library expansion raises the Bonferroni index in the coupled regime
and affects the decoupled regime through structure selection
(Theorem~\ref{thm:th-local}).

\paragraph{Numerical sensitivity.}
To resolve the small HPD gain in the unimodal setting, we refine score
construction, selection, calibration and length evaluation on 32 fitted
models. The oracle gain falls from 0.00866 to 0.00034. At the finest
resolution, adding HPD scores increases mean set size in the coupled
regime (gain $-0.01597$, $[-0.02029,-0.01199]$). The decoupled regime
shows a small gain of 0.00390, with a paired interval spanning zero
($[-0.00044,0.00900]$; Appendix~\ref{app:exp-numerical}).

\subsection{What determines the cost of coupling?}
\label{sec:exp-decomp}

\paragraph{Comparison under the matched guarantee.}
Across 700 independent validation seeds in the HPD library ($n=1000$),
the decoupled regime (VFCP-HP) reduces mean set size relative to the
coupled regime (EFCP-HP) by 1.98\%, 0.28\%, 1.41\% and 1.11\% in the separated,
overlapping, unimodal and misspecified settings, respectively. All four
paired 95\% intervals exclude zero (Table~\ref{tab:exp-decomp}).

\paragraph{Validity and conservativeness.}
\label{sec:exp-validity}
At the common target $\delta=0.1$, empirical PAC violation probabilities
are 0.010--0.033 for EFCP-HP and 0.080--0.103 for VFCP-HP
(Table~\ref{tab:exp-e3}). The coupled regime is substantially more
conservative. The highest violation estimate for VFCP-HP occurs in the
overlapping setting (0.103, 95\% interval $[0.081,0.128]$).

Replacing the Bonferroni index with $k_{\mathrm{SIM}}$ gives smaller mean
sets in all four settings. In the overlapping and unimodal settings,
EFCP-SIM also improves on VFCP-HP, by 0.0152 and 0.0035, respectively.
The separated and misspecified settings still favour VFCP-HP.

\begin{table}[t]
\centering
\footnotesize
\setlength{\tabcolsep}{4pt}
\caption{Locked-allocation comparison in the HPD library ($M=5$), $n=1000$, $\alpha=\delta=0.1$, on 700 validation seeds (300--999); allocations $c$ were chosen on seeds 0--299. Panel (a) reports mean set sizes and paired differences, with 95\% intervals from 5000 bootstrap resamples. Percentage reductions use EFCP-HP as the reference. Panel (b) reports PAC violation frequencies and 95\% Clopper--Pearson intervals; each risk estimate uses 100\,000 reference observations. EFCP-SIM uses the population-informed index.}
\label{tab:exp-decomp}
\label{tab:exp-decomp-ci}
\label{tab:exp-e3}
\par\smallskip
\textit{(a) Expected set size and paired size contrasts}\par\smallskip
\begin{tabular}{@{}lcccc@{}}
\toprule
Setting & $c$ & EFCP-HP & EFCP-SIM & VFCP-HP \\
\midrule
Separated & 0.90 & 2.8127 & 2.7952 & 2.7570 \\
Overlapping & 0.75 & 4.6014 & 4.5734 & 4.5886 \\
Unimodal & 0.90 & 2.9652 & 2.9200 & 2.9235 \\
Misspecified & 0.85 & 4.3238 & 4.2939 & 4.2757 \\
\bottomrule
\end{tabular}
\par\smallskip
\begin{tabular}{@{}lccc@{}}
\toprule
Setting & VFCP-HP $-$ EFCP-HP & Reduction & VFCP-HP $-$ EFCP-SIM \\
\midrule
Separated & $-0.0557\;[-0.0583,-0.0533]$ & 1.98\% & $-0.0382\;[-0.0406,-0.0359]$ \\
Overlapping & $-0.0128\;[-0.0197,-0.0057]$ & 0.28\% & $0.0152\;[0.0084,0.0223]$ \\
Unimodal & $-0.0417\;[-0.0447,-0.0387]$ & 1.41\% & $0.0035\;[0.0007,0.0062]$ \\
Misspecified & $-0.0481\;[-0.0550,-0.0406]$ & 1.11\% & $-0.0183\;[-0.0250,-0.0112]$ \\
\bottomrule
\end{tabular}
\par\medskip
\textit{(b) Empirical PAC violation probability}\par\smallskip
\begin{tabular}{@{}lccc@{}}
\toprule
Setting & EFCP-HP & EFCP-SIM & VFCP-HP \\
\midrule
Separated & $0.010\;[0.004,0.020]$ & $0.033\;[0.021,0.049]$ & $0.094\;[0.074,0.118]$ \\
Overlapping & $0.033\;[0.021,0.049]$ & $0.057\;[0.041,0.077]$ & $0.103\;[0.081,0.128]$ \\
Unimodal & $0.030\;[0.019,0.045]$ & $0.071\;[0.053,0.093]$ & $0.083\;[0.064,0.106]$ \\
Misspecified & $0.011\;[0.005,0.022]$ & $0.031\;[0.020,0.047]$ & $0.080\;[0.061,0.103]$ \\
\bottomrule
\end{tabular}
\end{table}

\paragraph{Dependence-aware coupled baselines.}
On the first 100 validation seeds of each setting, the corrected Max-Rank (CMR-HP)
and training-fixed joint-rank (JMR-HP) baselines produce larger mean sets than EFCP-HP in all four settings, by
1.61--2.68 and 0.027--0.578, respectively. In the separated setting,
their mean sizes are 4.86 and 3.33, compared with 2.81 for EFCP-HP and
2.76 for VFCP-HP. Their corresponding mean miscoverage rates are 0.003
and 0.040, compared with 0.081 and 0.087 for EFCP-HP and VFCP-HP.
Both methods certify the intersection of all candidate sets, which
helps explain their low miscoverage
(Appendix~\ref{app:exp-baselines}).

\paragraph{Sources of the coupling cost.}
We use five candidates with equal frontier slopes and zero
size-estimation noise, varying their oracle size gaps and dependence
to isolate the mechanisms in \eqref{eq:cost-decomposition}. Let
$k_{\mathrm B}=k_{\alpha,\delta/M}(n)$ and $k_1=k_{\alpha,\delta}(n)$.

\begin{figure}[h]
\centering
\includegraphics[width=\linewidth]{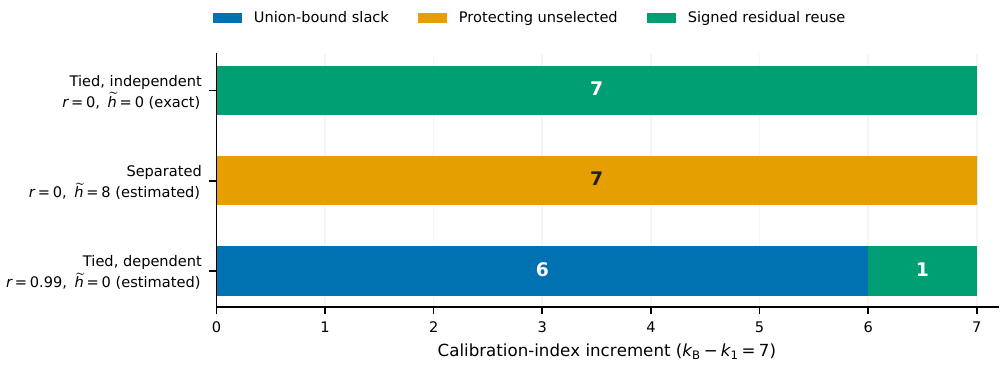}
\caption{Coupling-index decomposition in the controlled dependence experiment ($M=5$, $n=1000$, $\alpha=\delta=0.1$, equal slopes, no size-estimation noise). Each bar divides the increase $k_{\mathrm B}-k_1=7$ into union-bound slack, protection of unselected candidates and signed residual reuse. The independent, tied case is computed by exact binomial inversion; the other two cases use 20\,000 calibration replicates. Appendix~\ref{app:exp-mechanism} defines the correlation $r$ and gap $\widetilde h$.}
\label{fig:exp-coupling-cost}
\end{figure}

For tied, independent candidates (Figure~\ref{fig:exp-coupling-cost}),
exact binomial inversion gives
$k_{\mathrm{SIM}}=k_{\mathrm{SA}}=k_{\mathrm B}=920$ and $k_1=913$,
so all seven additional positions come from residual reuse.
When one candidate is well separated from the others in oracle size,
the estimated indices are $k_{\mathrm{SIM}}=920$ and
$k_{\mathrm{SA}}=913$: the increase comes from protecting unselected
candidates. For strongly correlated tied candidates, both estimated
oracle indices are 914, and union-bound slack accounts for six of the
seven positions. This dependence effect agrees with
Proposition~\ref{prop:th-effective}.
Appendix~\ref{app:exp-conditional-sa} reports the conditional-SA pilot
on fitted models.

\subsection{Data allocation and theoretical predictions}
\label{sec:exp-allocation}

\begin{figure}[h]
\centering
\includegraphics[width=\linewidth]{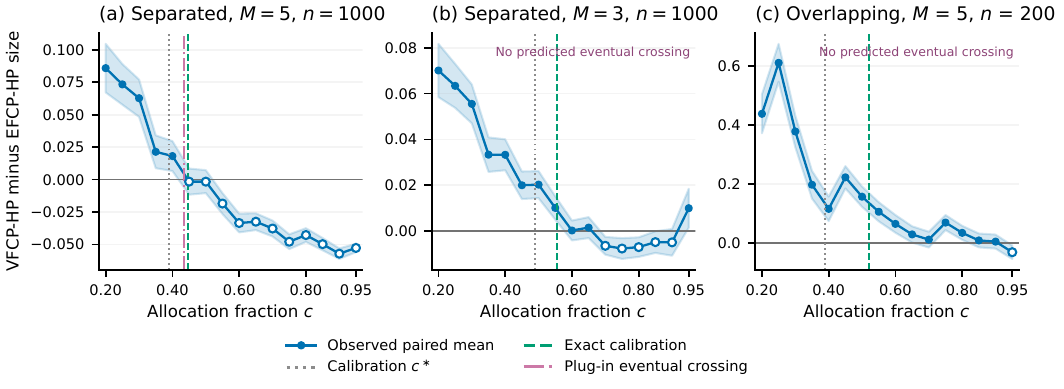}
\caption{VFCP-HP minus EFCP-HP expected size across allocation fractions ($\alpha=\delta=0.1$, 300 paired seeds per panel). Open markers indicate allocations with a negative mean difference; shaded regions give pointwise 95\% paired Student-$t$ intervals. Vertical lines show the asymptotic and exact calibration break-evens, $c^\ast$ and $m^\ast(n)/n$, and the predicted eventual crossing where one exists. Panels (a)--(c) show close agreement near the crossing, an intermediate range favouring VFCP-HP followed by a reversal, and a crossing missed by the prediction at the smaller budget, respectively.}
\label{fig:exp-allocation}
\end{figure}

For each setting, library, and held-out budget, we estimate the
favourable allocations of the decoupled regime on the grid $\mathcal G$
using the empirical counterpart of \eqref{eq:winning-set}:
\begin{equation}
\widehat{\mathcal C}_{\mathrm D,\mathcal G}
=\{c\in\mathcal G:\widehat{\overline V}_{\mathrm D}(c)
                         <\widehat{\overline V}_{\mathrm C}\}.
\label{eq:exp-winning-grid}
\end{equation}
With the connected library in the separated setting ($M=3$, $n=1000$),
the decoupled regime produces smaller mean sets at $c=0.70,\ldots,0.90$,
and the coupled regime produces smaller sets at $c=0.95$
(Figure~\ref{fig:exp-allocation}). The paired size contrast changes from
$-0.00766$ $[-0.01220,-0.00312]$ at $c=0.75$ to $+0.00996$
$[0.00145,0.01846]$ at $c=0.95$. At the latter allocation, only 50
observations remain for structure selection, illustrating the selection
and calibration trade-off in Theorem~\ref{thm:th-local}.

\paragraph{Calibration and deployment break-even.}
We compare the observed allocation curves with the asymptotic
calibration break-even $c^\ast$ in \eqref{eq:th-cstar}, the exact break-even
$m^\ast(n)/n$ and the plug-in prediction from \eqref{eq:winning-set-first}.
The eventual crossing is the interpolated start of the final run of
allocations favouring the decoupled regime through $c=0.95$
(Appendix~\ref{app:exp-breakeven}).

For the HPD library in the separated setting ($n=1000$), the observed
crossing of about 0.45 is close to both the plug-in prediction (0.44)
and the exact calibration break-even (0.446). With the HPD library in the overlapping setting ($n=200$), only the final
grid point, $c=0.95$, favours the decoupled regime; the plug-in calculation
misses this crossing.

\paragraph{Accuracy of the first-order predictions.}
At $n=1000$, the plug-in calculation agrees with the experiments on
whether an eventual crossing exists in all 16 setting--library
combinations. At $n=200$, agreement falls to 12 of 16. For combinations with finite observed and predicted crossings, the
prediction falls within the conditional 90\% bootstrap interval in
8 of 8 cases at $n=1000$ and 2 of 8 at $n=200$. Across all 32
combinations, the predicted excess size of the coupled regime correlates
with the observed excess (0.992) and is 0.056 smaller on average.
The full allocation curves and sample-size analysis are in
Appendices~\ref{app:exp-breakeven}--\ref{app:exp-e5}, with robustness
and screening results in Appendix~\ref{sec:exp-robustness}.

\subsection{Observed-data regression: NYC Taxi tipping}
\label{sec:exp-taxi}

We model tips as a percentage of the fare for NYC Yellow Taxi trips in
January 2024. The response has peaks at rounded percentages and a point
mass at zero. For each of three fitted mixture-density networks, we draw
300 paired held-out samples of size $n=1000$ from a fixed empirical
population of 20\,000 trips (Appendix~\ref{app:exp-taxi}).

\begin{figure}[h]
\centering
\includegraphics[width=0.6\linewidth]{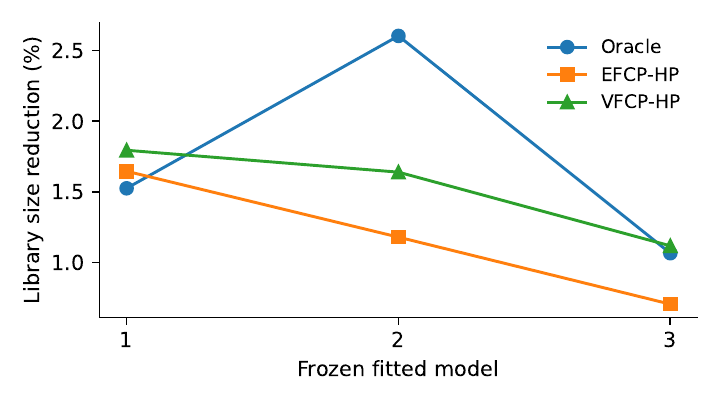}
\caption{Oracle and deployed size reductions from adding HPD scores to the connected library for three frozen NYC Taxi models (300 paired held-out draws per model, $c=0.75$, $\alpha=\delta=0.1$). Each reduction is relative to that model's connected-library size.}
\label{fig:exp-taxi}
\end{figure}

Depending on the fitted model, density-level oracle sets contain
multiple disjoint intervals for 26.6\%--39.6\% of reference covariates.
Including HPD scores reduces oracle size by 1.07\%--2.60\%
(Figure~\ref{fig:exp-taxi}).

Within the HPD library, the difference between the two regimes is
smaller. At $c=0.75$, the mean set size for the decoupled regime
(VFCP-HP) is 0.22\% below that for the coupled regime (EFCP-HP), with
a paired difference of $-0.0701$ $[-0.1327,-0.0029]$. Their empirical
PAC violation probabilities are 0.092 and 0.024, respectively. EFCP-HP
has a mean size of 32.45 percentage points; JMR-HP and CMR-HP give
35.80 and 49.28 percentage points, respectively.

The small difference between VFCP-HP and EFCP-HP is sensitive to how
set length is evaluated. With 2400 grid points throughout the procedure,
the paired difference is $-0.0699$ $[-0.1321,-0.0032]$. Refining the
length calculation alone gives an interval with upper endpoint 0.0009.

\subsection{Scope and limitations}
\label{sec:exp-scope}

The experiments cover one-dimensional regression. The synthetic study
averages over training fits, with the theory applied conditionally on each
fitted model. The Taxi study is conditional on three fitted predictors and
their empirical populations; performance on later trips and across new
training fits remains to be studied. We use $\alpha=\delta=0.1$ in the
main comparisons and vary both levels in Appendix~\ref{app:exp-alpha-delta}.

The reported intervals describe variation across seeds (pointwise for
the allocation curves), excluding numerical and finite-reference error.
We use population references to calculate oracle sizes, SIM and SA
indices and the inputs to the plug-in approximation. A practical allocation rule would require estimates of the plug-in inputs from data.
\FloatBarrier
\section{Conclusion}
\label{sec:conclusion}
This paper examines when HPD regions improve conformal prediction efficiency and how the choice between the coupled and decoupled regimes affects prediction-set size. We develop a framework for comparing these two regimes under a common training-conditional
PAC guarantee.

The calibration break-even decreases as the structural library grows.
When one structure is clearly optimal, it also determines the
first-order deployment break-even point. When structures have similar
oracle sizes, their dependence and the accuracy of structure selection
can shift this threshold or eliminate the advantage of the decoupled
regime. Our analysis also separates the cost of data reuse from the
costs of Bonferroni correction and certifying unselected structures.

Adding HPD scores reduced the oracle set size by 47.4\% in the
separated mixture, with negligible improvement in the unimodal
setting. With the HPD library fixed, the decoupled regime (VFCP-HP)
produced sets 0.28--1.98\% smaller than the coupled regime (EFCP-HP)
at the selected allocations across the four synthetic settings.
For well-separated predictive modes, the choice of prediction-set
geometry is therefore more consequential than the choice of
optimisation regime.

\paragraph{Future work.}
For the coupled regime, an open question is how to construct a data-driven selection-aware calibration index that preserves the PAC guarantee. For the decoupled regime, our break-even analysis motivates allocation rules whose inputs can be estimated from data while maintaining the required independence for final calibration. Computational methods for multivariate prediction sets and empirical studies using Bayesian posterior predictive densities would broaden the applications investigated here.


\subsubsection*{Acknowledgments}
This work was supported by the Engineering and Physical Sciences Research Council (EPSRC) under
grant [EP/Y030826/1]. The author thanks the supervisory team, Prof Samuel Kaski and Dr Michele
Caprio.

\bibliographystyle{tmlr}
\bibliography{references_tmlr}

@inproceedings{schlembach2026correctedmaxrank,
  title={Corrected Max-Rank for Finite-Sample Conformal Prediction},
  author={Schlembach, Filip and Smirnov, Evgueni and Winands, Mark H. M.},
  booktitle={Proceedings of the Fifteenth Symposium on Conformal and Probabilistic Prediction with Applications},
  series={Proceedings of Machine Learning Research},
  volume={329},
  pages={199--221},
  year={2026},
  url={https://proceedings.mlr.press/v329/schlembach26a.html}
}

@misc{nyctlc2024triprecords,
  author={{New York City Taxi and Limousine Commission}},
  title={{TLC} Trip Record Data: {J}anuary 2024 Yellow Taxi Records},
  year={2024},
  url={https://www.nyc.gov/site/tlc/about/tlc-trip-record-data.page},
  note={Accessed 23 November 2026; source and prepared-data hashes recorded with the experiment}
}

@article{hoeffding1963probability,
  author  = {Hoeffding, Wassily},
  title   = {Probability Inequalities for Sums of Bounded Random Variables},
  journal = {Journal of the American Statistical Association},
  volume  = {58},
  number  = {301},
  pages   = {13--30},
  year    = {1963}
}

@book{vandervaart1998asymptotic,
  author    = {van der Vaart, A. W.},
  title     = {Asymptotic Statistics},
  publisher = {Cambridge University Press},
  address   = {Cambridge},
  year      = {1998}
}

@misc{wu2026decoupled,
  title         = {Decoupled Conformal Optimisation:
                   Efficient Prediction Sets via Independent
                   Tuning and Calibration},
  author        = {Wu, Fanyi and Niu, Lihua and
                   Kaski, Samuel and Caprio, Michele},
  year          = {2026},
  eprint        = {2605.18354},
  archivePrefix = {arXiv},
  primaryClass  = {cs.LG},
  doi           = {10.48550/arXiv.2605.18354},
  url           = {https://arxiv.org/abs/2605.18354}
}

@article{lei2013distribution,
  title   = {Distribution-Free Prediction Sets},
  author  = {Lei, Jing and Robins, James and Wasserman, Larry},
  journal = {Journal of the American Statistical Association},
  volume  = {108},
  number  = {501},
  pages   = {278--287},
  year    = {2013},
  doi     = {10.1080/01621459.2012.751873}
}

@inproceedings{izbicki2020flexible,
  title     = {Flexible Distribution-Free Conditional Predictive Bands Using Density Estimators},
  author    = {Izbicki, Rafael and Shimizu, Gilson and Stern, Rafael},
  booktitle = {Proceedings of the Twenty Third International Conference on Artificial Intelligence and Statistics},
  series    = {Proceedings of Machine Learning Research},
  volume    = {108},
  pages     = {3068--3077},
  year      = {2020},
  publisher = {PMLR},
  url       = {https://proceedings.mlr.press/v108/izbicki20a.html}
}

@article{izbicki2022cd,
  title   = {{CD}-split and {HPD}-split: Efficient Conformal Regions in High Dimensions},
  author  = {Izbicki, Rafael and Shimizu, Gilson and Stern, Rafael B.},
  journal = {Journal of Machine Learning Research},
  volume  = {23},
  number  = {87},
  pages   = {1--32},
  year    = {2022},
  url     = {https://www.jmlr.org/papers/v23/20-797.html}
}

@article{sampson2026highest,
  title   = {Highest Probability Density Conformal Regions},
  author  = {Sampson, Max and Chan, Kung-Sik},
  journal = {Journal of Computational and Graphical Statistics},
  volume  = {35},
  number  = {1},
  pages   = {241--250},
  year    = {2026},
  doi     = {10.1080/10618600.2025.2520584}
}

@article{gneiting2014probabilistic,
  title   = {Probabilistic Forecasting},
  author  = {Gneiting, Tilmann and Katzfuss, Matthias},
  journal = {Annual Review of Statistics and Its Application},
  volume  = {1},
  number  = {1},
  pages   = {125--151},
  year    = {2014},
  doi     = {10.1146/annurev-statistics-062713-085831}
}

@article{hullermeier2021aleatoric,
  title   = {Aleatoric and Epistemic Uncertainty in Machine Learning: An Introduction to Concepts and Methods},
  author  = {H{\"u}llermeier, Eyke and Waegeman, Willem},
  journal = {Machine Learning},
  volume  = {110},
  number  = {3},
  pages   = {457--506},
  year    = {2021},
  doi     = {10.1007/s10994-021-05946-3}
}

@article{begoli2019need,
  title   = {The Need for Uncertainty Quantification in Machine-Assisted Medical Decision Making},
  author  = {Begoli, Edmon and Bhattacharya, Tanmoy and Kusnezov, Dimitri},
  journal = {Nature Machine Intelligence},
  volume  = {1},
  number  = {1},
  pages   = {20--23},
  year    = {2019},
  doi     = {10.1038/s42256-018-0004-1}
}

@article{kompa2021second,
  title   = {Second Opinion Needed: Communicating Uncertainty in Medical Machine Learning},
  author  = {Kompa, Benjamin and Snoek, Jasper and Beam, Andrew L.},
  journal = {npj Digital Medicine},
  volume  = {4},
  number  = {1},
  pages   = {4},
  year    = {2021},
  doi     = {10.1038/s41746-020-00367-3}
}

@inproceedings{mcallister2017concrete,
  title     = {Concrete Problems for Autonomous Vehicle Safety: Advantages of {B}ayesian Deep Learning},
  author    = {McAllister, Rowan and Gal, Yarin and Kendall, Alex and van der Wilk, Mark and Shah, Amar and Cipolla, Roberto and Weller, Adrian},
  booktitle = {Proceedings of the Twenty-Sixth International Joint Conference on Artificial Intelligence ({IJCAI-17})},
  pages     = {4745--4753},
  year      = {2017},
  doi       = {10.24963/ijcai.2017/661}
}

@book{gelman2013bayesian,
  title     = {Bayesian Data Analysis},
  author    = {Gelman, Andrew and Carlin, John B. and Stern, Hal S. and Dunson, David B. and Vehtari, Aki and Rubin, Donald B.},
  edition   = {Third},
  publisher = {Chapman and Hall/CRC},
  address   = {Boca Raton, FL},
  year      = {2013}
}

@inproceedings{gal2016dropout,
  title     = {Dropout as a {B}ayesian Approximation: Representing Model Uncertainty in Deep Learning},
  author    = {Gal, Yarin and Ghahramani, Zoubin},
  booktitle = {Proceedings of the 33rd International Conference on Machine Learning},
  series    = {Proceedings of Machine Learning Research},
  volume    = {48},
  pages     = {1050--1059},
  year      = {2016}
}

@inproceedings{lakshminarayanan2017simple,
  title     = {Simple and Scalable Predictive Uncertainty Estimation using Deep Ensembles},
  author    = {Lakshminarayanan, Balaji and Pritzel, Alexander and Blundell, Charles},
  booktitle = {Advances in Neural Information Processing Systems},
  volume    = {30},
  pages     = {6402--6413},
  year      = {2017}
}

@inproceedings{guo2017calibration,
  title     = {On Calibration of Modern Neural Networks},
  author    = {Guo, Chuan and Pleiss, Geoff and Sun, Yu and Weinberger, Kilian Q.},
  booktitle = {Proceedings of the 34th International Conference on Machine Learning},
  series    = {Proceedings of Machine Learning Research},
  volume    = {70},
  pages     = {1321--1330},
  year      = {2017}
}

@inproceedings{kuleshov2018accurate,
  title     = {Accurate Uncertainties for Deep Learning Using Calibrated Regression},
  author    = {Kuleshov, Volodymyr and Fenner, Nathan and Ermon, Stefano},
  booktitle = {Proceedings of the 35th International Conference on Machine Learning},
  series    = {Proceedings of Machine Learning Research},
  volume    = {80},
  pages     = {2796--2804},
  year      = {2018}
}

@article{chzhen2021set,
  title   = {Set-Valued Classification -- Overview via a Unified Framework},
  author  = {Chzhen, Evgenii and Denis, Christophe and Hebiri, Mohamed and Lorieul, Titouan},
  journal = {arXiv preprint arXiv:2102.12318},
  year    = {2021}
}

@inproceedings{melluish2001comparing,
  title     = {Comparing the {B}ayes and Typicalness Frameworks},
  author    = {Melluish, Thomas and Saunders, Craig and Nouretdinov, Ilia and Vovk, Vladimir},
  booktitle = {Machine Learning: ECML 2001},
  series    = {Lecture Notes in Computer Science},
  volume    = {2167},
  pages     = {360--371},
  publisher = {Springer},
  year      = {2001},
  doi       = {10.1007/3-540-44795-4_31}
}

@article{shafer2008tutorial,
  title   = {A Tutorial on Conformal Prediction},
  author  = {Shafer, Glenn and Vovk, Vladimir},
  journal = {Journal of Machine Learning Research},
  volume  = {9},
  pages   = {371--421},
  year    = {2008}
}

@article{hoff2023bayes,
  title   = {{B}ayes-Optimal Prediction with Frequentist Coverage Control},
  author  = {Hoff, Peter},
  journal = {Bernoulli},
  volume  = {29},
  number  = {2},
  pages   = {901--928},
  year    = {2023},
  doi     = {10.3150/22-BEJ1484}
}

@article{deliu2025interplay,
  title   = {The Interplay Between {B}ayesian Inference and Conformal Prediction},
  author  = {Deliu, Nina and Liseo, Brunero},
  journal = {Philosophical Transactions of the Royal Society A: Mathematical, Physical and Engineering Sciences},
  volume  = {384},
  number  = {2327},
  year    = {2026},
  doi     = {10.1098/rsta.2025.0073}
}

@inproceedings{bhagwat2025cbma,
  title     = {{CBMA}: Improving Conformal Prediction through {B}ayesian Model Averaging},
  author    = {Bhagwat, Pankaj and Kong, Linglong and Jiang, Bei},
  booktitle = {International Conference on Learning Representations},
  year      = {2025}
}

@article{bariletto2025conformalized,
  title   = {Conformalized {B}ayesian Inference, with Applications to Random Partition Models},
  author  = {Bariletto, Nicola and Ho, Nhat and Rinaldo, Alessandro},
  journal = {arXiv preprint arXiv:2511.05746},
  year    = {2025}
}

@article{yang2025selection,
  title   = {Selection and Aggregation of Conformal Prediction Sets},
  author  = {Yang, Yachong and Kuchibhotla, Arun Kumar},
  journal = {Journal of the American Statistical Association},
  volume  = {120},
  number  = {549},
  pages   = {435--447},
  year    = {2025},
  doi     = {10.1080/01621459.2024.2344700}
}

@article{liang2024conformal,
  title   = {Conformal Prediction After Data-Dependent Model Selection},
  author  = {Liang, Ruiting and Zhu, Wanrong and Barber, Rina Foygel},
  journal = {Journal of the American Statistical Association},
  year    = {2026},
  doi     = {10.1080/01621459.2026.2663588}
}

@inproceedings{bai2022efficient,
  title     = {Efficient and Differentiable Conformal Prediction with General Function Classes},
  author    = {Bai, Yu and Mei, Song and Wang, Huan and Zhou, Yingbo and Xiong, Caiming},
  booktitle = {International Conference on Learning Representations},
  year      = {2022}
}

@article{angelopoulos2025learn,
  title   = {Learn Then Test: Calibrating Predictive Algorithms to Achieve Risk Control},
  author  = {Angelopoulos, Anastasios N. and Bates, Stephen and Cand{\`e}s, Emmanuel J. and Jordan, Michael I. and Lei, Lihua},
  journal = {The Annals of Applied Statistics},
  volume  = {19},
  number  = {2},
  pages   = {1641--1662},
  year    = {2025},
  doi     = {10.1214/24-AOAS1998}
}

@inproceedings{laufergoldshtein2023efficiently,
  title     = {Efficiently Controlling Multiple Risks with {P}areto Testing},
  author    = {Laufer-Goldshtein, Bracha and Fisch, Adam and Barzilay, Regina and Jaakkola, Tommi},
  booktitle = {International Conference on Learning Representations},
  year      = {2023}
}

@inproceedings{hegazy2025valid,
  title     = {Valid Selection among Conformal Sets},
  author    = {Hegazy, Mahmoud and Aolaritei, Liviu and Jordan, Michael I. and Dieuleveut, Aymeric},
  booktitle = {Advances in Neural Information Processing Systems},
  volume    = {38},
  year      = {2025}
}

@inproceedings{timans2025maxrank,
  title     = {Max-Rank: Efficient Multiple Testing for Conformal Prediction},
  author    = {Timans, Alexander and Straehle, Christoph-Nikolas and Sakmann, Kaspar and Naesseth, Christian A. and Nalisnick, Eric},
  booktitle = {Proceedings of the 28th International Conference on Artificial Intelligence and Statistics},
  series    = {Proceedings of Machine Learning Research},
  volume    = {258},
  pages     = {3898--3906},
  year      = {2025}
}

@inproceedings{snell2025conformal,
  title     = {Conformal Prediction as {B}ayesian Quadrature},
  author    = {Snell, Jake C. and Griffiths, Thomas L.},
  booktitle = {Proceedings of the 42nd International Conference on Machine Learning},
  series    = {Proceedings of Machine Learning Research},
  volume    = {267},
  pages     = {56068--56084},
  year      = {2025}
}

@book{vovk2005algorithmic,
  title={Algorithmic Learning in a Random World},
  author={Vovk, Vladimir and Gammerman, Alex and Shafer, Glenn},
  year={2005},
  publisher={Springer}
}

@inproceedings{
fong2021conformalbayesiancomputation,
title={Conformal {B}ayesian Computation},
author={Edwin Fong and Christopher C. Holmes},
booktitle={Advances in Neural Information Processing Systems},
editor={A. Beygelzimer and Y. Dauphin and P. Liang and J. Wortman Vaughan},
volume={34},
year={2021},
url={https://proceedings.neurips.cc/paper/2021/hash/97785e0500ad16c18574c64189ccf4b4-Abstract.html}
}

@book{bernardo2009bayesian,
  title={Bayesian theory},
  author={Bernardo, Jose M and Smith, Adrian FM},
  volume={405},
  year={2009},
  publisher={John Wiley \& Sons}
}

@article{
caprio2025conformalized,
title={Conformalized Credal Regions for Classification with Ambiguous Ground Truth},
author={Michele Caprio and David Stutz and Shuo Li and Arnaud Doucet},
journal={Transactions on Machine Learning Research},
issn={2835-8856},
year={2025},
url={https://openreview.net/forum?id=L7sQ8CW2FY},
note={}
}

@article{barber2023conformal,
  title={Conformal prediction beyond exchangeability},
  author={Barber, Rina Foygel and Cand{\`e}s, Emmanuel J and Ramdas, Aaditya and Tibshirani, Ryan J},
  journal={The Annals of Statistics},
  volume={51},
  number={2},
  pages={816--845},
  year={2023},
  publisher={Institute of Mathematical Statistics}
}

@inproceedings{vovk2012conditional,
  title     = {Conditional Validity of Inductive Conformal Predictors},
  author    = {Vovk, Vladimir},
  booktitle = {Proceedings of the Asian Conference on Machine Learning},
  series    = {Proceedings of Machine Learning Research},
  volume    = {25},
  pages     = {475--490},
  year      = {2012}
}

@inproceedings{park2020pac,
  title     = {{PAC} Confidence Sets for Deep Neural Networks via Calibrated Prediction},
  author    = {Park, Sangdon and Bastani, Osbert and Matni, Nikolai and Lee, Insup},
  booktitle = {International Conference on Learning Representations},
  year      = {2020}
}
\appendix
\section{Supplementary Material for Sections~\ref{sec:framework} and~\ref{sec:theory}}
\label{app:framework-theory}

This appendix collects technical material referred to in
Sections~\ref{sec:framework} and~\ref{sec:theory}:
numerical score evaluation and ties (Appendix~\ref{app:numerical-scores}),
the relation to $L^{+}$ (Appendix~\ref{app:lplus}), the ranking index of the
decoupled regime (Appendix~\ref{app:ranking-index}), calibration indices and
minimum budgets (Appendix~\ref{app:calibration-indices}), additional calibration results (Appendix~\ref{app:calibration-results}), the discreteness of
the exact break-even (Appendix~\ref{app:breakeven-discreteness}),
finite-sample deployed-size bounds (Appendix~\ref{sec:theory-size}), the
formal local asymptotic assumptions (Appendix~\ref{app:local-assumptions}),
additional deployment results (Appendix~\ref{app:deployment-results}), plug-in evaluation of the first-order limits (Appendix~\ref{app:plugin}), and
the role of misspecification (Appendix~\ref{sec:theory-scope}). Proofs are in
Appendix~\ref{app:theory-proofs}.

\subsection{Numerical score evaluation, ties and continuity}
\label{app:numerical-scores}

Posterior predictive densities and HPD masses
(Section~\ref{sec:hpd-structures}) may be approximated by Monte Carlo or
numerical integration. We treat such approximations as part of the score.
Calibration needs exchangeability, and two ways of handling auxiliary
randomness preserve it. The randomness can be fixed before calibration, or it
can be generated independently and in the same way for each calibration and
test observation. Using shared randomness for the calibration points but
fresh randomness for the test point may break exchangeability.

\begin{remark}[Ties, continuity and discrete outputs]
\label{rem:ties-validity}
\label{rem:th-ties}
The inequality in \eqref{eq:beta-law} follows by writing
$Z_{(k)}^\phi=F_\phi^{-1}(U_{(k)})$ for uniform order statistics
$U_{(k)}$ and using $F_\phi(F_\phi^{-1}(u))\ge u$. Ties among the scores,
including ties caused by numerical score evaluation, therefore make the
matched regimes conservative but do not make them invalid. Continuity is
needed only for equality, that is, for the matched regimes to be exact rather
than conservative. It is also needed for reading $\rho$ as expected coverage
(Section~\ref{sec:theory-indices}), and for
Assumption~\ref{ass:th-frontier}(a), which Theorem~\ref{thm:th-size} and the
local analysis use. The index calculations themselves are binomial and do
not depend on continuity.

Classification scores can contain ties. An independent uniform tie-breaker
restores continuity, and hence exactness. For the mass-normalised score
\eqref{eq:score-mass}, the atom-free condition of
Section~\ref{sec:hpd-structures} concerns the fitted predictive law and gives
exact predictive mass. Continuity of $F_\phi$, which is taken under the
data-generating law, follows from that condition under correct specification;
otherwise it remains an assumption. The same device applies to Monte Carlo evaluated scores whose
discretisation produces atoms in $F_\phi$.
\end{remark}

\subsection{Relation of the matched coupled regime to \texorpdfstring{$L^{+}$}{L+} threshold selection}
\label{app:lplus}

\begin{remark}[Relation to $L^{+}$ threshold selection]
\label{rem:lplus}
For a fixed candidate $\phi$ and binary miscoverage losses, the statistic
$L^{+}$ of \citet{snell2025conformal} weights the $n$ held-out losses and one
extra loss of $1$ by $U\sim\mathrm{Dirichlet}(1,\ldots,1)$ on $n+1$ points.
If $\ell$ held-out observations are miscovered at threshold $\tau$, then
\[
L^{+}(\tau)\sim\mathrm{Beta}(\ell+1,n-\ell)
\quad\text{for }0\le\ell<n,
\]
whereas $L^{+}(\tau)=1$ almost surely when $\ell=n$.
Writing $k=n-\ell$ for the number of covered held-out observations, the
feasibility condition $\Pr_U\{L^{+}(\tau)\le\alpha\}\ge1-\delta'$ is,
for $k\ge1$, equivalent to
$I_{1-\alpha}(k,n+1-k)\le\delta'$.
If $k_{\alpha,\delta'}(n)\le n$, the smallest feasible threshold is
$Z_{(k_{\alpha,\delta'}(n))}^{\phi}$. This identity also holds with tied
calibration scores, because feasibility depends only on how many scores
are at most the threshold.
Thus, whenever this feasibility condition can be met, the matched coupled
regime agrees with the $L^{+}$ threshold rule for $M=1$ and applies its
Bonferroni-adjusted version at $\delta'=\delta/M$ for $M>1$.
If $k_{\alpha,\delta'}(n)=n+1$, equivalently
$n<m_0(\alpha,\delta')$ from Corollary~\ref{cor:th-min-budget}, no threshold
satisfies this $L^{+}$ test with the extra loss fixed at $1$.
Our rule then returns $C_{\phi,+\infty}=\mathcal Y$ by the explicit
full-set fallback. Its miscoverage risk is zero, although it is not a
feasible point of that same $L^{+}$ test.
\end{remark}

\subsection{Ranking index in the decoupled regime}
\label{app:ranking-index}

In the decoupled regime \eqref{eq:decoupled-select}, the index used for
ranking need not match the index used for final calibration. With the
default index $k_\alpha(n_{\mathrm T})$, the candidates are ranked by their
sizes at the marginal level $k_\alpha(n_{\mathrm T})/(n_{\mathrm T}+1)$. The
matched regime \eqref{eq:vfcp-hp}, however, deploys at the higher level
$\rho_{\mathrm D}$ in \eqref{eq:nominal-levels}. If the candidates' sizes
cross between these two levels, the selected structure may not be the
smallest one at the deployed level. One alternative is to rank at the
deployed level; this choice does not affect validity, because
\eqref{eq:vfcp-hp} holds for any selection that uses only $\Dtrain$ and
$\Dtune$. The coupled regime has no such mismatch, because it ranks and deploys
at the same index. Theorems~\ref{thm:th-size} and~\ref{thm:th-local} use the
default index.

\subsection{Calibration indices and minimum held-out budgets}
\label{app:calibration-indices}

For a sample size $m$ and $k\in\{0,1,\dots,m+1\}$, define
\begin{equation}
  T_m(k) \;=\; \Pr\{\mathrm{Bin}(m,1-\alpha)\ge k\},
  \label{eq:th-tail}
\end{equation}
so that $T_m(0)=1$, $T_m(m+1)=0$, and $T_m(k)=I_{1-\alpha}(k,m+1-k)$ for
$1\le k\le m$. Then
$k_{\alpha,\delta'}(m)=\min\{k\in\{1,\dots,m+1\}:T_m(k)\le\delta'\}$, where
the value $m+1$ corresponds to the threshold $+\infty$. Further properties of
$k_{\alpha,\delta'}(m)$ are collected in Lemma~\ref{lem:th-index}.

\begin{corollary}[Minimum held-out budgets]
\label{cor:th-min-budget}
For $\delta'\in(0,1)$, $k_{\alpha,\delta'}(m)\le m$ (a finite threshold) if
and only if $m\ge m_0(\alpha,\delta')$, where
\begin{equation*}
  m_0(\alpha,\delta')=\left\lceil\frac{\log\delta'}{\log(1-\alpha)}\right\rceil.
  \label{eq:th-min-budget}
\end{equation*}
Hence the matched coupled regime returns a finite threshold if and only if
$n\ge m_0(\alpha,\delta/M)$, and the matched decoupled regime returns a finite
threshold if and only if $m\ge m_0(\alpha,\delta)$. With the default temporary
index $k_\alpha(n_{\mathrm T})$, the tuning thresholds in
\eqref{eq:decoupled-select} are finite if and only if
$n_{\mathrm T}\ge\lceil(1-\alpha)/\alpha\rceil$; otherwise every temporary set
is $\mathcal Y$ and selection reduces to the tie-breaking rule.
\end{corollary}

For $\alpha=\delta=0.1$, the decoupled calibration step needs at least 22
points. The coupled regime needs 29, 44, and 59 points for $M=2$, $10$, and $50$,
respectively. Thus a small held-out budget can make either procedure return
the trivial set $\mathcal Y$.

\subsection{Additional calibration results}
\label{app:calibration-results}

The following bounds quantify the calibration cost of each matched regime.
\begin{proposition}[Non-asymptotic conservativeness]
\label{prop:th-conservativeness}
For every $m\ge1$ and $\delta'\in(0,1)$,
\begin{equation}
  k_{\alpha,\delta'}(m)
  \;\le\;
  \Big\lceil m(1-\alpha)+\sqrt{m\log(1/\delta')/2}\,\Big\rceil,
  \label{eq:th-index-bound}
\end{equation}
and consequently
\begin{equation}
  \Delta(m,\delta')
  \;\le\;
  \frac{\sqrt{m\log(1/\delta')/2}+\alpha}{m+1}
  \;\le\;
  \sqrt{\frac{\log(1/\delta')}{2m}}+\frac{\alpha}{m+1}.
  \label{eq:th-conservativeness}
\end{equation}
\end{proposition}

\begin{remark}[The multiplicity cost of the matched coupled regime]
\label{rem:th-multiplicity-rate}
With $\Delta_{\mathrm C}=\Delta(n,\delta/M)$ and
$\Delta_{\mathrm D}=\Delta(m,\delta)$, \eqref{eq:th-conservativeness} gives
\begin{equation*}
  \Delta_{\mathrm C}\le\sqrt{\frac{\log(1/\delta)+\log M}{2n}}+\frac{\alpha}{n+1},
  \qquad
  \Delta_{\mathrm D}\le\sqrt{\frac{\log(1/\delta)}{2m}}+\frac{\alpha}{m+1}.
  \label{eq:th-two-regimes}
\end{equation*}
The coupled regime pays for the library size through $\log M$. Under the
matched guarantee, this cost appears as threshold conservativeness rather than
as the $\sqrt{\log M/n}$ coverage slack of the native coupled regime
(Section~\ref{sec:coupled}). The decoupled term does not depend on $M$, but
it uses only $m<n$ points.
\end{remark}

\begin{theorem}[Limit of the break-even fraction]
\label{thm:th-breakeven}
Let $\delta\in(0,1/2)$ and $M\ge2$, and let $c^\ast$ be given by
\eqref{eq:th-cstar}.
\begin{enumerate}
  \item[(i)] For every $c\in(c^\ast,1)$ there is $n_0$ such that, for all
  $n\ge n_0$, $\rho(m,\delta)<\rho(n,\delta/M)$ for every integer
  $m\in[cn,n-1]$.
  \item[(ii)] For every $c\in(0,c^\ast)$ there is $n_0$ such that, for all
  $n\ge n_0$, $\rho(\lfloor cn\rfloor,\delta)>\rho(n,\delta/M)$.
\end{enumerate}
Consequently $m^\ast(n)/n\to c^\ast$ as $n\to\infty$.
\end{theorem}

\subsection{Discreteness of the exact break-even}
\label{app:breakeven-discreteness}

The exact break-even fraction $m^\ast(n)/n$ of
Definition~\ref{def:th-breakeven} is discrete and need not vary monotonically
with $n$. Table~\ref{tab:th-breakeven} shows this directly: for $M=2$ it is
0.670 at $n=500$ and 0.707 at $n=1000$. The reason is that the coupled index
changes in steps of $1/(n+1)$, while the excess calibration level decreases
at the slower $n^{-1/2}$ scale. For $M=2$ and $n=1000$, one index step
corresponds to about 0.09 in allocation fraction. Different values of $M$
can also share the same index; for example, $M=9$ and $M=10$ both give index
922 at $n=1000$. The exact break-even therefore removes normal-approximation
error but still has an $O(n^{-1/2})$ discreteness scale.

\subsection{Finite-sample deployed-size bounds}
\label{sec:theory-size}

This subsection gives the finite-sample oracle inequalities summarised at
the start of Section~\ref{sec:theory-local}. They use the size-risk frontier
$v_\phi$ of \eqref{eq:th-frontier} and the oracle size $V^\star$ of
\eqref{eq:th-oracle-value}.

\begin{assumption}[Regularity]
\label{ass:th-frontier}
Conditional on $\Dtrain$, the observations in $\Dhold$ are i.i.d., and:
\begin{enumerate}
  \item[(a)] for every $\phi\in\Phibold$, $F_\phi$ is continuous and strictly
  increasing on $\{\tau:0<F_\phi(\tau)<1\}$;
  \item[(b)] $0\le\mu(C_{\phi,\tau}(x))\le B$ for all $\phi$, $\tau$ and $x$;
  \item[(c)] there are $w>0$ with $\mathcal W=[\alpha-w,\alpha+w]\subset(0,1)$,
  $L>0$ and $\gamma\in(0,1]$ such that, for every $\phi\in\Phibold$ and
  $u,u'\in \mathcal W$, $|v_\phi(u)-v_\phi(u')|\le L|u-u'|^\gamma$.
\end{enumerate}
\end{assumption}

Part (c) requires local H\"older continuity of the
size-risk frontier near $\alpha$. Because it is stated on the risk scale, the
condition is invariant to rescaling of $A_\phi$. It can fail for density-level
candidates if the predictive density is flat on a set of positive measure near
the target level. In that case the set size can jump as the threshold crosses
the flat region. A component that shrinks continuously to a point is allowed,
although the frontier slope may change there. If each numerical set-size
evaluation has error at most $\epsilon_\mu$, the bounds below gain an
additional $2\epsilon_\mu$.

\paragraph{Bounded output space.}
Theorem~\ref{thm:th-size} is stated for a bounded output space. Because
$C_{\phi,+\infty}(x)=\mathcal Y$, Assumption~\ref{ass:th-frontier}(b) requires
$\mu(\mathcal Y)\le B$. This is automatic for classification. In regression
it is an assumption that $\mathcal Y$ is a bounded set, for example a known
physical range, so that every prediction set, including the trivial set
$\mathcal Y$, has measure at most $\mu(\mathcal Y)$. Under this assumption,
the size $V$ in \eqref{eq:size} and the library oracle
\eqref{eq:oracle-size} use full prediction-set measure.

\paragraph{Unbounded outputs: a windowed size.}
For $\mathcal Y=\mathbb R$, Assumption~\ref{ass:th-frontier}(b) fails. Sets
can then be compared through a \emph{windowed size} on a fixed bounded
window $K$,
\[
  V_K(\phi,\tau)=\mathbb E\bigl[\mu\bigl(C_{\phi,\tau}(X)\cap K\bigr)\bigr],
\]
with $\widehat V_{K,\mathcal S}$, the frontier $v_{\phi,K}$ and the oracle
size $V^\star_K$ defined in the same way. The proof of
Theorem~\ref{thm:th-size} uses only three facts about the size being
compared: it is bounded by $B$, it is non-decreasing in $\tau$, and its
frontier satisfies Assumption~\ref{ass:th-frontier}(c). The theorem therefore
holds with $V$ replaced by $V_K$ throughout, $B=\mu(K)$, and
Assumption~\ref{ass:th-frontier}(c) imposed on $v_{\phi,K}$. The prediction
sets themselves are not truncated, so the window affects neither the matched
regimes nor their validity.

$V_K$ is, however, a different efficiency target from $V$. Under $V_K$,
coverage obtained outside $K$ has no size cost. The minimum-volume problem with marginal coverage $1-\alpha$ is therefore
in general not solved by a common true-density threshold under this
windowed objective, and the oracle size
$V^\star_K$ and the oracle gain of a library are defined relative to $K$. The
motivation in Section~\ref{sec:hpd-structures} and
Proposition~\ref{prop:th-mixture} concern $V$, not $V_K$. The two targets
coincide on sets contained in $K$. In particular, if every candidate's sets
at thresholds with risk in $\mathcal W=[\alpha-w,\alpha+w]$ lie in $K$, then
$v_{\phi,K}=v_\phi$ on $\mathcal W$ for every $\phi$, and the frontiers, oracle sizes and
bounds are the same for both targets. The local analysis of
Section~\ref{sec:theory-local} does not require bounded sizes, so it applies
to $V$ directly whenever Assumption~\ref{ass:th-local} holds.

\paragraph{Numerical grids.}
The bounded grid used in Section~\ref{sec:experiments} is a numerical device,
distinct from both of the above. It approximates $\mu(C\cap K)$, where $K$ is
the grid range, and its approximation error enters the bounds only through
the term $\epsilon_\mu$ above. If the candidates' sets at the relevant
thresholds lie inside the grid range, the reported sizes approximate $V$
itself; otherwise they approximate $V_K$.

For a sample size $n'$, a number of structures $M'$ and $\eta\in(0,1)$, define
\begin{equation*}
\begin{aligned}
  e_R(n',M',\eta)&=\sqrt{\frac{\log(2M'/\eta)}{2n'}}+\frac{1}{n'+1},\\
  e_V(n',M',\eta)&=B\left[\frac{1}{\sqrt{n'}}
  +\sqrt{\frac{\log\!\big(4M'\lceil\sqrt{n'}\,\rceil/\eta\big)}{2n'}}\,\right].
\end{aligned}
  \label{eq:th-radii}
\end{equation*}
The first radius controls order-statistic risk. The second controls
set-size estimation uniformly over structures and thresholds.

\begin{lemma}[Uniform size estimation]
\label{lem:th-uniform-size}
Under Assumption~\ref{ass:th-frontier}(b), let $S$ consist of $n'$ i.i.d.\
draws of $X$. Then, for every $\eta\in(0,1)$,
\begin{equation*}
  \Pr\Big\{\sup_{\phi\in\Phibold,\;\tau\in\mathbb R}
  \big|\widehat V_S(\phi,\tau)-V(\phi,\tau)\big|
  > e_V(n',M,\eta)\Big\}\le\eta.
  \label{eq:th-uniform-size}
\end{equation*}
\end{lemma}

\begin{theorem}[Deployed size in the two regimes]
\label{thm:th-size}
Suppose Assumption~\ref{ass:th-frontier} holds and let $\eta\in(0,1)$.
\begin{enumerate}
  \item[(a)] \emph{Coupled.} Let $(\widehat\phi_{\mathrm C},\widehat\tau_{\mathrm C})$
  be given by \eqref{eq:coupled-select} with $k=k_{\alpha,\delta/M}(n)$. If
  $n\ge m_0(\alpha,\delta/M)$ and
  $s_{\mathrm C}=\Delta_{\mathrm C}+e_R(n,1,\eta/2)\le w$, then, with
  probability at least $1-\eta$ over $\Dhold$ conditional on $\Dtrain$,
  \begin{equation*}
    V(\widehat\phi_{\mathrm C},\widehat\tau_{\mathrm C})
    \;\le\;
    V^\star+2e_V(n,M,\eta/2)+L\,(s_{\mathrm C})_+^{\gamma}.
    \label{eq:th-size-coupled}
  \end{equation*}
  \item[(b)] \emph{Decoupled.} Let $n_{\mathrm T}=n-m$, let
  $\widehat\phi_{\mathrm T}$ be given by \eqref{eq:decoupled-select} with
  temporary thresholds at index $k_\alpha(n_{\mathrm T})$ on $\Dtune$, and let
  $\widehat\tau^{\mathrm{HP}}_{\mathrm D}$ be the matched threshold of
  \eqref{eq:vfcp-hp}. If $m\ge m_0(\alpha,\delta)$,
  $n_{\mathrm T}\ge\lceil(1-\alpha)/\alpha\rceil$,
  $s_{\mathrm T}=1/(n_{\mathrm T}+1)+e_R(n_{\mathrm T},M,\eta/3)\le w$ and
  $s_{\mathrm D}=\Delta_{\mathrm D}+e_R(m,1,\eta/3)\le w$, then, with probability
  at least $1-\eta$ over $\Dtune\cup\Dcal$ conditional on $\Dtrain$,
  \begin{equation}
    V\big(\widehat\phi_{\mathrm T},\widehat\tau^{\mathrm{HP}}_{\mathrm D}\big)
    \;\le\;
    V^\star+2e_V(n_{\mathrm T},M,\eta/3)+2L\,s_{\mathrm T}^{\gamma}
    +L\,(s_{\mathrm D})_+^{\gamma}.
    \label{eq:th-size-decoupled}
  \end{equation}
\end{enumerate}
\end{theorem}

\begin{remark}[Reading Theorem~\ref{thm:th-size}]
\label{rem:th-size-reading}
The proof follows the oracle-inequality strategy of
\citet{yang2025selection}, with exact order statistics replacing their
DKW-based calibration step. The purpose of the theorem is to establish
consistency toward the oracle value $V^\star$ and to expose the terms paid by
each regime. The bounds are not tight enough to rank the regimes. The coupled
regime uses all $n$ held-out observations for selection, but Bonferroni makes its
calibration term depend on $M$. The decoupled regime removes $M$ from final
calibration, but selects on only $n-m$ observations and calibrates on only
$m$. A larger $m$ improves final calibration but leaves less data for tuning.
Section~\ref{sec:theory-local} therefore gives a first-order local analysis in
which candidate gaps and dependence enter explicitly.
\end{remark}

\subsection{Formal local asymptotic assumptions}
\label{app:local-assumptions}

\paragraph{Local parameterisation.}
Consider a sequence of problems indexed by $n$, with candidate labels fixed
and population quantities allowed to vary along the sequence. Write
$v_{\phi,n}$ for the size-risk frontier and
$V_n^\star=\min_{\phi\in\Phibold}v_{\phi,n}(\alpha)$. Let $m/n\to c\in(0,1)$
and $p=1-\alpha$. The local gap $h_\phi$ and slope $\lambda_\phi$ are defined in
Assumption~\ref{ass:th-local}(a). The slope is invariant to strictly
increasing reparameterisations of the score.

Let $q_{\phi,n}=\tau_{\phi,n}(\alpha)$ be the population threshold and
$I_{\phi,n}(X,Y)=\mathbf 1\{A_{\phi,n}(X,Y)\le q_{\phi,n}\}$ the coverage
indicator. We also assume that the empirical coverage indicators and set
sizes at these thresholds satisfy a joint central limit theorem with a
centred Gaussian limit $(G,W)$. The $G$ block records calibration noise. Its
covariance is
\begin{equation}
  \Sigma^G_{\phi\psi}
  =\lim_n\Big[
  \Pr\{I_{\phi,n}=1,I_{\psi,n}=1\}-p^2
  \Big],
  \qquad
  \Sigma^G_{\phi\phi}=\sigma_\alpha^2.
  \label{eq:th-local-cov}
\end{equation}
The $W$ block records noise in set-size estimation. In the coupled regime,
$G$ and $W$ are computed from the same observations and need not be
independent. The following assumption formalises these conditions for
Section~\ref{sec:theory-local}, including uniqueness of the limiting
selection criteria.

\begin{assumption}[Local asymptotic regularity]
\label{ass:th-local}
Conditional on $\Dtrain$, the observations in $\Dhold$ are i.i.d. Let
$m/n\to c\in(0,1)$ and set $p=1-\alpha$. For every $\phi\in\Phibold$ and
every $n$:
\begin{enumerate}
  \item[(o)] $F_{\phi,n}$ is continuous and strictly increasing on
  $\{\tau:0<F_{\phi,n}(\tau)<1\}$;
  \item[(a)] there are $h_\phi\in[0,\infty]$ and $\lambda_\phi\in(0,\infty)$
  such that
  \begin{equation}
  \sqrt n\{v_{\phi,n}(\alpha)-V_n^\star\}\to h_\phi,
  \qquad
  \sqrt n\{v_{\phi,n}(\alpha+t/\sqrt n)-v_{\phi,n}(\alpha)\}
  \to-\lambda_\phi t .
  \label{eq:th-local-frontier}
\end{equation}
  where the second limit holds uniformly in $|t|\le L_0$ for every
  finite $L_0>0$. At least one candidate has $h_\phi=0$.
  Candidates with a fixed positive oracle gap are represented by
  $h_\phi=+\infty$.
  \item[(b)] let $q_{\phi,n}=\tau_{\phi,n}(\alpha)$,
  \[
    I_{\phi,n}(X,Y)=\mathbf 1\{A_{\phi,n}(X,Y)\le q_{\phi,n}\},
    \qquad
    g_{\phi,n}(X)=\mu(C_{\phi,q_{\phi,n}}(X)).
  \]
  Let $S$ be a sample of $N$ held-out observations with $N/n\to\kappa\in(0,\infty)$.
  The joint empirical vector satisfies
  \begin{equation}
    \left(
    -\frac{1}{\sqrt N}\sum_{i\in S}\{I_{\phi,n}(X_i,Y_i)-p\},
    \frac{1}{\sqrt N}\sum_{i\in S}\{g_{\phi,n}(X_i)-v_{\phi,n}(\alpha)\}
    \right)_{\phi\in\Phibold}
    \ \Rightarrow\ (G,W),
    \label{eq:th-local-clt}
  \end{equation}
  where $(G,W)$ is centred Gaussian, its law does not depend on $\kappa$,
  and the $G$ block has covariance \eqref{eq:th-local-cov}. Moreover, the
  size empirical process is stochastically equicontinuous on the risk scale:
  for every finite $L_0>0$,
  \begin{equation}
    \sup_{|u|\le L_0}\sqrt N\,\Big|
    \big(\widehat V_S-V\big)\big(\phi,\tau_{\phi,n}(\alpha+u/\sqrt n)\big)
    -\big(\widehat V_S-V\big)\big(\phi,q_{\phi,n}\big)\Big|
    \ \xrightarrow{\ \Pr\ }\ 0 .
    \label{eq:th-local-equicont}
  \end{equation}
  \item[(c)] the Gaussian criteria \eqref{eq:th-local-jc} and
  \eqref{eq:th-local-jt} have a unique minimiser almost surely.
\end{enumerate}
\end{assumption}

No equicontinuity condition is imposed on the coverage process. Under (o),
the probability integral transforms $F_{\phi,n}(A_{\phi,n}(X_i,Y_i))$ are
i.i.d.\ uniform, and the required equicontinuity follows from Donsker's
theorem for the uniform empirical process (Lemma~\ref{lem:th-bahadur}).

\begin{remark}[Local asymptotic assumptions]
\label{rem:th-local-scope}
Theorem~\ref{thm:th-local} is a local comparison, not a replacement for the
finite-sample guarantee in Theorem~\ref{thm:th-size}. Its uniqueness condition
excludes exact first-order duplicates from the generic argmin statement.
Such duplicates can be removed from the library. The fully correlated limit
$r=1$ in Proposition~\ref{prop:th-effective} is handled directly because all
candidate criteria have the same first-order calibration fluctuation.
\end{remark}

\subsection{Additional deployment results}
\label{app:deployment-results}

The first-order winning set in \eqref{eq:winning-set-first} is related
to the finite-sample winning set in \eqref{eq:winning-set} as follows.
If the expectation conclusion of Theorem~\ref{thm:th-local}
holds at a fixed $c$, then
$\sqrt n\{\overline V_{\mathrm D}(c)-\overline V_{\mathrm C}\}\to
\mathbb E Q_{\mathrm D}(c)-\mathbb E Q_{\mathrm C}$. Hence
$c\in\mathcal C^{(1)}_{\mathrm D}$ implies $c\in\mathcal C_{\mathrm D}$ for all
sufficiently large $n$, and $\mathbb E Q_{\mathrm D}(c)>\mathbb E Q_{\mathrm C}$
implies $c\notin\mathcal C_{\mathrm D}$ for all sufficiently large $n$. This
correspondence holds for each fixed $c$, not uniformly in $c$. At a given
budget, $\mathcal C_{\mathrm D}$ can therefore differ from
$\mathcal C^{(1)}_{\mathrm D}$ near its boundary, and it need not have a
single-threshold form.

\begin{corollary}[Separated candidates]
\label{cor:th-separated}
Suppose one candidate $\phi^\circ$ has $h_{\phi^\circ}=0$ and every other
candidate has $h_\phi=+\infty$. If the expectation conclusion of
Theorem~\ref{thm:th-local} applies, then
\begin{equation}
  \sqrt n\,\{\overline V_{\mathrm C}-V_n^\star\}
  \to \lambda_{\phi^\circ}z_{\mathrm C}\sigma_\alpha,
  \qquad
  \sqrt n\,\{\overline V_{\mathrm D}(c)-V_n^\star\}
  \to \lambda_{\phi^\circ}\frac{z_{\mathrm D}\sigma_\alpha}{\sqrt c},
  \label{eq:th-separated}
\end{equation}
where $\overline V_{\mathrm C}$ and $\overline V_{\mathrm D}(c)$ are the
deployed sizes in \eqref{eq:deployed-size}.
Hence decoupling has the smaller first-order expected deployed size exactly
when $c>c^\ast$ in \eqref{eq:th-cstar}, that is,
$\mathcal C^{(1)}_{\mathrm D}=(c^\ast,1)$.
\end{corollary}

\begin{corollary}[A necessary allocation condition]
\label{cor:th-necessary}
Assume the expectation conclusion of Theorem~\ref{thm:th-local} and suppose
$W^{\mathrm C}=0$ almost surely. If $c\le c^\ast$, then
\begin{equation*}
  \mathbb E Q_{\mathrm D}\ge \mathbb E Q_{\mathrm C}.
  \label{eq:th-necessary}
\end{equation*}
Therefore $\mathcal C^{(1)}_{\mathrm D}\subseteq(c^\ast,1)$: $c>c^\ast$ is
necessary, but not sufficient, for decoupling to improve first-order expected
deployed size in this setting.
\end{corollary}

The condition $W=0$ covers exact evaluation of $V$ and, under the
relevant regularity conditions, an independent unlabelled $X$ sample
whose size grows faster than $n$. With a same-order evaluation sample,
the full limits in \eqref{eq:th-local-qc} and \eqref{eq:th-local-qd} apply.

For the tied-candidate model, write $\varphi_{\mathcal N}$ and $\Phi_{\mathcal N}$
for the standard normal density and distribution function.

\begin{proposition}[Effective multiplicity for tied candidates]
\label{prop:th-effective}
Under Assumption~\ref{ass:th-local}(o)--(b), suppose the two scaled
deployed-size sequences in Theorem~\ref{thm:th-local} are uniformly
integrable. Assume $h_\phi=0$, $\lambda_\phi=\lambda>0$ and $W=0$ for all
$\phi\in\Phibold$. Suppose the standardised calibration vector
$G/\sigma_\alpha$ is equicorrelated with pairwise correlation $r\in[0,1]$.
Let $Z_1,\dots,Z_M$ be i.i.d.\ standard normal and define
\begin{equation*}
  \mu_M=\mathbb E\min_{1\le j\le M} Z_j<0,
  \qquad
  a_{M,r}=z_{\mathrm C}+\sqrt{1-r}\,\mu_M.
  \label{eq:th-effective-a}
\end{equation*}
Then
\begin{equation}
  \mathbb E Q_{\mathrm C}=\lambda\sigma_\alpha a_{M,r},
  \qquad
  \mathbb E Q_{\mathrm D}=\lambda\sigma_\alpha\frac{z_{\mathrm D}}{\sqrt c}.
  \label{eq:th-effective-size}
\end{equation}
The limiting violation probability of the coupled regime is
\begin{equation*}
  \delta_{\mathrm{eff}}(r)
  =\Pr\{z_{\mathrm C}\sigma_\alpha+\min_\phi G_\phi<0\}.
  \label{eq:th-effective-delta}
\end{equation*}
For $0\le r<1$,
\begin{equation*}
  \delta_{\mathrm{eff}}(r)
  =1-\int_{-\infty}^{\infty}\varphi_{\mathcal N}(t)
  \Phi_{\mathcal N}\!\left(\frac{z_{\mathrm C}-\sqrt r\,t}{\sqrt{1-r}}\right)^M dt,
  \label{eq:th-effective-integral}
\end{equation*}
with endpoints
\begin{equation*}
  \delta_{\mathrm{eff}}(0)=1-(1-\delta/M)^M,
  \qquad
  \delta_{\mathrm{eff}}(1)=\delta/M.
  \label{eq:th-effective-endpoints}
\end{equation*}
If $a_{M,r}>z_{\mathrm D}$, decoupling has the smaller first-order expected
deployed size exactly when
\begin{equation*}
  c>c_{\mathrm{dep}}^\ast(r,M)
  :=\left(\frac{z_{\mathrm D}}{a_{M,r}}\right)^2.
  \label{eq:th-effective-cdep}
\end{equation*}
so that $\mathcal C^{(1)}_{\mathrm D}=(c^\ast_{\mathrm{dep}}(r,M),1)$. If
$a_{M,r}\le z_{\mathrm D}$, no $c\in(0,1)$ gives a smaller first-order
expected deployed size for the decoupled regime, and
$\mathcal C^{(1)}_{\mathrm D}=\emptyset$. At $r=1$,
$c_{\mathrm{dep}}^\ast(1,M)=c^\ast$. Finally, for the oracle indices of
Section~\ref{sec:comparison-benchmarks},
$(k_{\mathrm{SIM}}-k_{\mathrm{SA}})/\sqrt n\to0$, and
$\{k_{\alpha,\delta/M}(n)-k_{\mathrm{SIM}}\}/\sqrt n$ converges to a limit
that is non-decreasing in $r$.
\end{proposition}

\subsection{Plug-in evaluation of the first-order limits}
\label{app:plugin}

\begin{remark}[Plug-in evaluation of Theorem~\ref{thm:th-local}]
\label{rem:th-plugin}
Proposition~\ref{prop:th-effective} is a closed-form special case based on
equal gaps, equal slopes, $W=0$, and equicorrelation. The general limits
\eqref{eq:th-local-qc} and \eqref{eq:th-local-qd} require the candidate gaps
$h_\phi$, slopes $\lambda_\phi$, and the joint covariance of the coverage
indicators and conditional set sizes. Their expectations can be evaluated by
simulating the Gaussian vector $(G,W)$. This preserves the root-$n$ scale of
the local theory rather than declaring candidates tied using a fixed
tolerance.

In simulation, these inputs can be estimated accurately from large reference
samples generated from the known data-generating process. In applications,
the gaps $h_\phi$ must themselves be estimated at root-$n$ scale, so their
uncertainty is first order. A practical plug-in rule would therefore need an
additional uncertainty assessment, such as repeated splitting or bootstrap
resampling. For finite $n$, we replace the asymptotic shifts
$z_{\mathrm C}\sigma_\alpha$ and $z_{\mathrm D}\sigma_\alpha$ by
$\sqrt n\{\rho(n,\delta/M)-p\}$ and $\sqrt m\{\rho(m,\delta)-p\}$. These
converge to the asymptotic values by Lemma~\ref{lem:th-binom-clt}.
\end{remark}

\subsection{Misspecification}
\label{sec:theory-scope}

\begin{remark}[Misspecification]
\label{rem:th-misspecification}
The calibration and deployed-size results of Section~\ref{sec:theory} do not
require a correctly specified predictive model.
Assumptions~\ref{ass:th-frontier} and~\ref{ass:th-local} are stated under the
true data-generating distribution. Correct specification is used only in
Proposition~\ref{prop:th-mixture} (Section~\ref{sec:finite-library-opt}),
which studies the oracle value of the HPD construction.
\end{remark}

\FloatBarrier
\section{Proofs for Sections~\ref{sec:framework} and~\ref{sec:theory}}
\label{app:theory-proofs}

Throughout, all probabilities and expectations are conditional on $\Dtrain$
(and, for the final calibration step of the decoupled regime, also on
$\Dtune$), and this conditioning is not repeated. We write $p=1-\alpha$,
$\sigma_\alpha=\sqrt{\alpha(1-\alpha)}$, $B_m\sim\mathrm{Bin}(m,p)$, and
$\Phi_{\mathcal N}$ for the standard normal distribution function. For a
fixed structure $\phi$ whose score distribution $F_\phi$ is continuous, the
probability integral transforms $U_i^\phi=F_\phi(A_\phi(X_i,Y_i))$ of the
calibration points are i.i.d.\ uniform on $(0,1)$, and
$R(\phi,\tau)=1-F_\phi(\tau)$.

\subsection{Order-statistic preliminaries}
\label{app:proofs-prelim}

\begin{lemma}[Properties of the matched index]
\label{lem:th-index}
Let $m\ge1$ and $\delta'\in(0,1)$, and let $T_m$ be as in
\eqref{eq:th-tail}.
\begin{enumerate}
  \item[(i)] $T_m(k)=I_{1-\alpha}(k,m+1-k)$ for $1\le k\le m$, and $T_m$ is
  non-increasing in $k$. Consequently the definition \eqref{eq:conf-index}
  agrees with $k_{\alpha,\delta'}(m)=\min\{k\in\{1,\dots,m+1\}:T_m(k)\le\delta'\}$.
  \item[(ii)] (Binomial-quantile representation.)
  $k_{\alpha,\delta'}(m)=1+Q_m(1-\delta')$, where
  $Q_m(u)=\min\{j\in\{0,\dots,m\}:\Pr(B_m\le j)\ge u\}$.
  \item[(iii)] $\delta'\mapsto k_{\alpha,\delta'}(m)$ is non-increasing.
  \item[(iv)] $k_{\alpha,\delta'}(m)\le k_{\alpha,\delta'}(m+1)\le k_{\alpha,\delta'}(m)+1$.
  \item[(v)] If $Z_{(1)}^\phi\le\dots\le Z_{(m)}^\phi$ are the ordered scores
  of $m$ i.i.d.\ calibration points of a fixed structure, then
  $\Pr\{R(\phi,Z_{(k)}^\phi)>\alpha\}\le T_m(k)$ for $1\le k\le m$, with
  equality when $F_\phi$ is continuous. In that case
  $F_\phi(Z_{(k)}^\phi)\sim\mathrm{Beta}(k,m+1-k)$.
\end{enumerate}
\end{lemma}

\begin{proof}
(i) Let $U_{(k)}$ be the $k$th order statistic of $m$ i.i.d.\ uniforms. Then
$U_{(k)}\le x$ if and only if at least $k$ of the uniforms are at most $x$,
so $\Pr(U_{(k)}\le x)=\Pr\{\mathrm{Bin}(m,x)\ge k\}$. Since
$U_{(k)}\sim\mathrm{Beta}(k,m+1-k)$, the left side equals
$I_x(k,m+1-k)$; take $x=p$. Monotonicity of $T_m$ is immediate. Because
$T_m(m+1)=0\le\delta'$, the minimum over $\{1,\dots,m+1\}$ equals the
minimum in \eqref{eq:conf-index} when that set is non-empty, and equals
$m+1$ otherwise.

(ii) $T_m(k)\le\delta'$ is equivalent to $\Pr(B_m\le k-1)\ge1-\delta'$, so
the smallest such $k\ge1$ is one plus the smallest $j\ge0$ with
$\Pr(B_m\le j)\ge1-\delta'$.

(iii) $Q_m(1-\delta')$ is non-increasing in $\delta'$.

(iv) Couple $B_{m+1}=B_m+\xi$ with $\xi\sim\mathrm{Bernoulli}(p)$
independent of $B_m$. Then
$\Pr(B_{m+1}\le j)\le\Pr(B_m\le j)\le\Pr(B_{m+1}\le j+1)$ for all $j$,
so $Q_m(u)\le Q_{m+1}(u)\le Q_m(u)+1$; apply (ii).

(v) With $F_\phi^{-1}(u)=\inf\{t:F_\phi(t)\ge u\}$, the ordered scores have
the same joint law as $F_\phi^{-1}(U_{(1)})\le\dots\le F_\phi^{-1}(U_{(m)})$.
Since $F_\phi(F_\phi^{-1}(u))\ge u$, we have $F_\phi(Z^\phi_{(k)})\ge U_{(k)}$
in distribution, and
$\Pr\{R(\phi,Z^\phi_{(k)})>\alpha\}=\Pr\{F_\phi(Z^\phi_{(k)})<p\}
\le\Pr(U_{(k)}<p)=T_m(k)$ by (i). If $F_\phi$ is continuous, then
$F_\phi(F_\phi^{-1}(u))=u$, so $F_\phi(Z^\phi_{(k)})$ has the law of
$U_{(k)}$ and equality holds.
\end{proof}

Part (v) is \eqref{eq:beta-law} and gives Remark~\ref{rem:ties-validity}.
Proposition~\ref{prop:coupled-hp} and \eqref{eq:vfcp-hp} follow from (v) as
shown in Section~\ref{sec:certification}.

\begin{lemma}[First-order behaviour of the matched level]
\label{lem:th-binom-clt}
For fixed $\delta'\in(0,1)$, as $m\to\infty$,
\[
  \sqrt m\,\Delta(m,\delta')
  =\sqrt m\,\{\rho(m,\delta')-p\}\ \longrightarrow\ z_{1-\delta'}\sigma_\alpha .
\]
The same holds for the marginal index: $\sqrt m\{k_\alpha(m)/(m+1)-p\}\to0$.
\end{lemma}

\begin{proof}
Let $S_m=(B_m-mp)/(\sigma_\alpha\sqrt m)$, so that $S_m\Rightarrow N(0,1)$
by the central limit theorem, and let
$x_m=\{k_{\alpha,\delta'}(m)-1-mp\}/(\sigma_\alpha\sqrt m)$. By
Lemma~\ref{lem:th-index}(ii), $x_m$ is the smallest point $x$ of the lattice
$\{(j-mp)/(\sigma_\alpha\sqrt m):j=0,\dots,m\}$ with
$\Pr(S_m\le x)\ge1-\delta'$. Write $z=z_{1-\delta'}$ and fix $\epsilon>0$.
Since $\Pr(S_m\le z+\epsilon)\to\Phi_{\mathcal N}(z+\epsilon)>1-\delta'$, the
largest lattice point not exceeding $z+\epsilon$ eventually satisfies the
defining inequality, so $x_m\le z+\epsilon$ eventually. Since
$\Pr(S_m\le z-\epsilon)\to\Phi_{\mathcal N}(z-\epsilon)<1-\delta'$, eventually
no lattice point $x\le z-\epsilon$ satisfies it, so $x_m>z-\epsilon$. Hence
$x_m\to z$. Writing $k=k_{\alpha,\delta'}(m)=mp+1+\sigma_\alpha\sqrt m\,x_m$,
\[
  \sqrt m\{\rho(m,\delta')-p\}
  =\sqrt m\,\frac{k-(m+1)p}{m+1}
  =\frac{\sqrt m\,\alpha}{m+1}+\frac{m}{m+1}\,\sigma_\alpha x_m
  \ \longrightarrow\ \sigma_\alpha z .
\]
For the marginal index, $0\le k_\alpha(m)/(m+1)-p<1/(m+1)$.
\end{proof}

\begin{lemma}[Order statistics of uniforms]
\label{lem:th-bahadur}
Let $U_1,\dots,U_N$ be i.i.d.\ uniform on $(0,1)$, let $\widehat G_N$ be
their empirical distribution function, and let
$\mathbb U_N(u)=\sqrt N\{\widehat G_N(u)-u\}$. Let $k_N$ be integers with
$\sqrt N(k_N/N-p)=O(1)$ for some $p\in(0,1)$. Then
\[
  \sqrt N\,(U_{(k_N)}-p)=\sqrt N\,(k_N/N-p)-\mathbb U_N(p)+o_p(1).
\]
\end{lemma}

\begin{proof}
Write $k=k_N$. Since $U_{(k)}\sim\mathrm{Beta}(k,N+1-k)$ has mean $k/(N+1)$
and variance at most $1/\{4(N+2)\}$, Chebyshev's inequality gives
$U_{(k)}-k/N=O_p(N^{-1/2})$, and hence $U_{(k)}\to p$ in probability. Almost
surely there are no ties, so $\widehat G_N(U_{(k)})=k/N$, that is,
$\mathbb U_N(U_{(k)})=\sqrt N(k/N-U_{(k)})$. By Donsker's theorem,
$\mathbb U_N$ converges weakly in $\ell^\infty[0,1]$ to a Brownian bridge,
whose sample paths are continuous; hence $\mathbb U_N$ is asymptotically
uniformly equicontinuous in probability
\citep[Chapter~19]{vandervaart1998asymptotic}, and
$\mathbb U_N(u_N)-\mathbb U_N(p)\to0$ in probability for every random
sequence $u_N\to p$ in probability. Taking $u_N=U_{(k)}$ gives
$\sqrt N(k/N-U_{(k)})=\mathbb U_N(p)+o_p(1)$, which rearranges to the claim.
\end{proof}

\subsection{Proofs of the calibration results}
\label{app:proofs-calibration}

\begin{proof}[Proof of Proposition~\ref{prop:th-conservativeness}]
Let $t=\sqrt{m\log(1/\delta')/2}$ and
$k_0=\lceil mp+t\rceil\ge1$. By Hoeffding's inequality
\citep{hoeffding1963probability},
$T_m(k_0)=\Pr(B_m\ge k_0)\le\Pr(B_m-mp\ge t)\le\exp(-2t^2/m)=\delta'$. If
$k_0\le m+1$, then $k_{\alpha,\delta'}(m)\le k_0$ by
Lemma~\ref{lem:th-index}(i). If $k_0>m+1$, the bound holds because
$k_{\alpha,\delta'}(m)\le m+1$. This proves \eqref{eq:th-index-bound}. Then
\[
  \Delta(m,\delta')\le\frac{mp+t+1}{m+1}-p=\frac{t+\alpha}{m+1},
\]
and $t/(m+1)\le\sqrt{\log(1/\delta')/(2m)}$ because $\sqrt m/(m+1)\le1/\sqrt m$.
\end{proof}

\begin{proof}[Proof of Corollary~\ref{cor:th-min-budget}]
By Lemma~\ref{lem:th-index}(i), $k_{\alpha,\delta'}(m)\le m$ if and only if
$T_m(m)\le\delta'$. Since $T_m(m)=p^m=(1-\alpha)^m$ and $\log(1-\alpha)<0$,
this is equivalent to $m\ge\log\delta'/\log(1-\alpha)$, that is,
$m\ge m_0(\alpha,\delta')$. The statements for the two matched regimes follow
with $(m,\delta')=(n,\delta/M)$ and $(m,\delta')=(m,\delta)$. For the tuning
index, $k_\alpha(n_{\mathrm T})=\lceil(n_{\mathrm T}+1)(1-\alpha)\rceil\le n_{\mathrm T}$
if and only if $(n_{\mathrm T}+1)(1-\alpha)\le n_{\mathrm T}$, that is,
$n_{\mathrm T}\ge(1-\alpha)/\alpha$. Otherwise the index is
$n_{\mathrm T}+1$, every temporary threshold is $+\infty$, every temporary
set is $\mathcal Y$, and all candidates have the same estimated size.
\end{proof}

\begin{proof}[Proof of Theorem~\ref{thm:th-breakeven}]
Write $z_{\mathrm C}=z_{1-\delta/M}$ and $z_{\mathrm D}=z_{1-\delta}$. Since
$\delta\in(0,1/2)$ and $M\ge2$, $0<z_{\mathrm D}<z_{\mathrm C}$, and
$c>c^\ast$ is equivalent to $z_{\mathrm D}/\sqrt c<z_{\mathrm C}$.

(i) Fix $c\in(c^\ast,1)$ and choose $\epsilon>0$ with
$(z_{\mathrm D}\sigma_\alpha+\epsilon)/\sqrt c<z_{\mathrm C}\sigma_\alpha-\epsilon$.
By Lemma~\ref{lem:th-binom-clt} there is $m_1$ such that
$\sqrt m\,\Delta(m,\delta)\le z_{\mathrm D}\sigma_\alpha+\epsilon$ for all
$m\ge m_1$, and $n_1$ such that
$\sqrt n\,\Delta(n,\delta/M)\ge z_{\mathrm C}\sigma_\alpha-\epsilon$ for all
$n\ge n_1$. Let $n_0=\max(n_1,\lceil m_1/c\rceil)$. For $n\ge n_0$ and every
integer $m\in[cn,n-1]$, we have $m\ge m_1$ and
\[
  \rho(m,\delta)-p\le\frac{z_{\mathrm D}\sigma_\alpha+\epsilon}{\sqrt m}
  \le\frac{z_{\mathrm D}\sigma_\alpha+\epsilon}{\sqrt{c\,n}}
  <\frac{z_{\mathrm C}\sigma_\alpha-\epsilon}{\sqrt n}
  \le\rho(n,\delta/M)-p .
\]

(ii) Fix $c\in(0,c^\ast)$ and choose $\epsilon\in(0,z_{\mathrm D}\sigma_\alpha)$
with $(z_{\mathrm D}\sigma_\alpha-\epsilon)/\sqrt c>z_{\mathrm C}\sigma_\alpha+\epsilon$.
With $m=\lfloor cn\rfloor\to\infty$, Lemma~\ref{lem:th-binom-clt} gives, for
$n$ large,
\[
  \rho(m,\delta)-p\ge\frac{z_{\mathrm D}\sigma_\alpha-\epsilon}{\sqrt m}
  \ge\frac{z_{\mathrm D}\sigma_\alpha-\epsilon}{\sqrt{c\,n}}
  >\frac{z_{\mathrm C}\sigma_\alpha+\epsilon}{\sqrt n}
  \ge\rho(n,\delta/M)-p .
\]

Finally, $m^\ast(n)$ exists because $m=n$ satisfies
\eqref{eq:th-breakeven-def} vacuously. For $c\in(c^\ast,1)$, part (i) shows
that $m=\lceil cn\rceil$ satisfies \eqref{eq:th-breakeven-def} for large $n$,
so $\limsup_n m^\ast(n)/n\le c$. For $c\in(0,c^\ast)$, part (ii) shows that
$m'=\lfloor cn\rfloor\in\{1,\dots,n-1\}$ violates the strict inequality for
large $n$, so $m^\ast(n)>\lfloor cn\rfloor$ and
$\liminf_n m^\ast(n)/n\ge c$. Letting $c\to c^\ast$ from both sides gives
$m^\ast(n)/n\to c^\ast$.
\end{proof}

\subsection{Proofs of the finite-sample bounds}
\label{app:proofs-finite}

\begin{proof}[Proof of Lemma~\ref{lem:th-uniform-size}]
Fix $\phi$ and write $g_\tau(x)=\mu(C_{\phi,\tau}(x))\in[0,B]$,
$g_{\tau-}(x)=\mu(\{y:A_\phi(x,y)<\tau\})$, $G(\tau)=V(\phi,\tau)=\mathbb E g_\tau(X)$
and $G(\tau-)=\mathbb E g_{\tau-}(X)$. By nestedness, $g_\tau$ is
non-decreasing in $\tau$. Since the sets have finite measure, continuity of
$\mu$ from above and from below and dominated convergence show that $G$ is
right-continuous, that $G(\tau)\to0$ as $\tau\to-\infty$, and that
$G(\tau)\to U:=\mu(\mathcal Y)\le B$ as $\tau\to+\infty$. The set at
$\tau=+\infty$ is $\mathcal Y$, whose size does not depend on $x$, so it has
no estimation error. If $U=0$ there is nothing to prove; assume $U>0$.

Let $N=\lceil\sqrt{n'}\,\rceil$, $t_0=-\infty$, $t_N=+\infty$ and, for
$1\le j\le N-1$, $t_j=\inf\{\tau:G(\tau)\ge jU/N\}$, which is finite. Set
$g_{t_0}\equiv0$ and $g_{t_N-}\equiv U$. By right-continuity,
$G(t_j)\ge jU/N$, and by definition $G(t_j-)\le jU/N$. Every $\tau\in\mathbb R$
lies in some $[t_{j-1},t_j)$, and then $g_{t_{j-1}}\le g_\tau\le g_{t_j-}$
pointwise and $G(t_j-)-G(t_{j-1})\le U/N\le B/N$. Writing $D_f$ for the
deviation of the empirical mean of $f$ over $\mathcal S$ from its expectation,
\[
  \widehat V_{\mathcal S}(\phi,\tau)-V(\phi,\tau)
  \le D_{g_{t_j-}}+\{G(t_j-)-G(t_{j-1})\}
  \le D_{g_{t_j-}}+B/N,
\]
and similarly $\widehat V_{\mathcal S}(\phi,\tau)-V(\phi,\tau)\ge D_{g_{t_{j-1}}}-B/N$.
The functions $g_{t_0}$ and $g_{t_N-}$ have $D=0$. The remaining
$2(N-1)$ functions $g_{t_j}$ and $g_{t_j-}$, $1\le j\le N-1$, are fixed given
$\Dtrain$ and take values in $[0,B]$. By Hoeffding's inequality and a union
bound over these functions and over the $M$ structures,
\[
  \Pr\Big\{\max|D_f|>s\Big\}\le4NM\exp\!\Big(-\frac{2n's^2}{B^2}\Big)=\eta
  \quad\text{for}\quad
  s=B\sqrt{\frac{\log(4MN/\eta)}{2n'}} .
\]
On the complementary event,
$\sup_{\phi,\tau}|\widehat V_{\mathcal S}-V|\le s+B/N\le e_V(n',M,\eta)$,
because $N\ge\sqrt{n'}$.
\end{proof}

The following lower-tail bound is used for both regimes.

\begin{lemma}[Risk of the matched threshold]
\label{lem:th-risk-lower}
Under Assumption~\ref{ass:th-frontier}(a), let $\phi$ be fixed, let
$Z^\phi_{(1)}\le\dots\le Z^\phi_{(N)}$ be the ordered scores of $N$ i.i.d.\
calibration points, let $1\le k\le N$, and let
$\Delta=k/(N+1)-p$. For $\eta'\in(0,1)$ and
$s=\Delta+e_R(N,1,\eta')$,
\[
  \Pr\{R(\phi,Z^\phi_{(k)})<\alpha-s\}\le\eta'/2 .
\]
\end{lemma}

\begin{proof}
By Assumption~\ref{ass:th-frontier}(a), $R(\phi,Z^\phi_{(k)})=1-U_{(k)}$ with
$U_{(k)}$ the $k$th order statistic of $N$ uniforms. Let $x=p+s$; if $x\ge1$
the probability is zero, and $x>0$ because $\Delta>-p$. The event is
$\{U_{(k)}>x\}=\{\mathrm{Bin}(N,x)\le k-1\}$. Since $k=(N+1)(p+\Delta)$,
\[
  Nx-(k-1)=N\,e_R(N,1,\eta')+\alpha-\Delta
  =\sqrt{N\log(2/\eta')/2}+\Big\{\frac{N}{N+1}+\alpha-\Delta\Big\}.
\]
The bracket is at least $1$, because $k\le N$ gives
$\Delta\le N/(N+1)-p$. Hoeffding's inequality therefore bounds the
probability by $\exp\{-2(Nx-k+1)^2/N\}\le\eta'/2$.
\end{proof}

\begin{proof}[Proof of Theorem~\ref{thm:th-size}]
Let $\phi^\ast\in\arg\min_\phi v_\phi(\alpha)$, so that
$V^\star=v_{\phi^\ast}(\alpha)$; it is fixed given $\Dtrain$. Under
Assumption~\ref{ass:th-frontier}(a), every finite order-statistic threshold
$\tau$ satisfies $0<F_\phi(\tau)<1$ almost surely, so
$\tau=\tau_\phi(R(\phi,\tau))$ and
\begin{equation}
  V(\phi,\tau)=v_\phi\big(R(\phi,\tau)\big).
  \label{eq:proof-v-of-r}
\end{equation}
Because $v_\phi$ is non-increasing, Assumption~\ref{ass:th-frontier}(c) gives,
for $0\le s\le w$,
\begin{equation}
  R(\phi,\tau)\ge\alpha-s
  \ \Longrightarrow\
  V(\phi,\tau)\le v_\phi(\alpha)+L s^\gamma,
  \label{eq:proof-holder}
\end{equation}
and $R(\phi,\tau)\ge\alpha-s$ with $s\le0$ gives $V(\phi,\tau)\le v_\phi(\alpha)$.

(a) Since $n\ge m_0(\alpha,\delta/M)$, the index $k=k_{\alpha,\delta/M}(n)$
is at most $n$ and all thresholds $\widehat\tau_\phi$ are finite. Let $E_1$
be the event of Lemma~\ref{lem:th-uniform-size} on $\Dhold$ with
$\eta/2$, and $E_2=\{R(\phi^\ast,\widehat\tau_{\phi^\ast})\ge\alpha-s_{\mathrm C}\}$.
By Lemmas~\ref{lem:th-uniform-size} and~\ref{lem:th-risk-lower} (with $N=n$,
$\Delta=\Delta_{\mathrm C}$, $\eta'=\eta/2$), $\Pr(E_1^c\cup E_2^c)\le\eta$.
On $E_1\cap E_2$, by the definition \eqref{eq:coupled-select} of
$\widehat\phi_{\mathrm C}$ and \eqref{eq:proof-holder},
\[
  V(\widehat\phi_{\mathrm C},\widehat\tau_{\mathrm C})
  \le\widehat V_{\Dhold}(\widehat\phi_{\mathrm C},\widehat\tau_{\mathrm C})+e_V
  \le\widehat V_{\Dhold}(\phi^\ast,\widehat\tau_{\phi^\ast})+e_V
  \le V(\phi^\ast,\widehat\tau_{\phi^\ast})+2e_V
  \le V^\star+2e_V+L(s_{\mathrm C})_+^\gamma,
\]
with $e_V=e_V(n,M,\eta/2)$.

(b) The conditions on $m$ and $n_{\mathrm T}$ make all thresholds finite
(Corollary~\ref{cor:th-min-budget}). Consider three events, each failing with
probability at most $\eta/3$. $E_1$ is the event of
Lemma~\ref{lem:th-uniform-size} on $\Dtune$ with $\eta/3$. $E_2$ is the event
that $|R(\phi,\widetilde\tau_\phi)-\alpha|\le s_{\mathrm T}$ for every
$\phi\in\Phibold$. $E_3$ is the event
$R(\widehat\phi_{\mathrm T},\widehat\tau^{\mathrm{HP}}_{\mathrm D})\ge\alpha-s_{\mathrm D}$.

For $E_2$, fix $\phi$, let $k=k_\alpha(n_{\mathrm T})$, so that
$(n_{\mathrm T}+1)p\le k<(n_{\mathrm T}+1)p+1$, and let
$\epsilon=\sqrt{\log(6M/\eta)/(2n_{\mathrm T})}$, so that
$s_{\mathrm T}=2/(n_{\mathrm T}+1)+\epsilon$. As in the proof of
Lemma~\ref{lem:th-risk-lower}, $R(\phi,\widetilde\tau_\phi)=1-U_{(k)}$. For
the upper tail of $U_{(k)}$,
$\Pr(U_{(k)}>p+s_{\mathrm T})=\Pr\{\mathrm{Bin}(n_{\mathrm T},p+s_{\mathrm T})\le k-1\}$
and $n_{\mathrm T}(p+s_{\mathrm T})-(k-1)>n_{\mathrm T}\epsilon+2n_{\mathrm T}/(n_{\mathrm T}+1)-p\ge n_{\mathrm T}\epsilon$.
For the lower tail,
$\Pr(U_{(k)}<p-s_{\mathrm T})\le\Pr\{\mathrm{Bin}(n_{\mathrm T},p-s_{\mathrm T})\ge k\}$
and $k-n_{\mathrm T}(p-s_{\mathrm T})\ge p+n_{\mathrm T}s_{\mathrm T}\ge n_{\mathrm T}\epsilon$;
here $p-s_{\mathrm T}>0$ because $s_{\mathrm T}\le w<1-\alpha$. Hoeffding's
inequality bounds each tail by $\exp(-2n_{\mathrm T}\epsilon^2)=\eta/(6M)$,
and a union bound over both tails and the $M$ structures gives
$\Pr(E_2^c)\le\eta/3$.

For $E_3$, the selected structure is fixed given $\Dtune$ and $\Dcal$ is
independent of $\Dtune$. Lemma~\ref{lem:th-risk-lower} with $N=m$,
$k=k_{\alpha,\delta}(m)$, $\Delta=\Delta_{\mathrm D}$ and $\eta'=\eta/3$
gives $\Pr(E_3^c\mid\Dtune)\le\eta/6$.

On $E_1\cap E_2\cap E_3$, with $e_V=e_V(n_{\mathrm T},M,\eta/3)$ and
$\widehat\phi=\widehat\phi_{\mathrm T}$,
\begin{align*}
  V(\widehat\phi,\widehat\tau^{\mathrm{HP}}_{\mathrm D})
  &\le v_{\widehat\phi}(\alpha)+L(s_{\mathrm D})_+^\gamma
  &&\text{by }E_3\text{ and \eqref{eq:proof-holder}},\\
  v_{\widehat\phi}(\alpha)
  &\le v_{\widehat\phi}\big(R(\widehat\phi,\widetilde\tau_{\widehat\phi})\big)+Ls_{\mathrm T}^\gamma
  =V(\widehat\phi,\widetilde\tau_{\widehat\phi})+Ls_{\mathrm T}^\gamma
  &&\text{by }E_2,\ \text{(c) and \eqref{eq:proof-v-of-r}},\\
  V(\widehat\phi,\widetilde\tau_{\widehat\phi})
  &\le\widehat V_{\Dtune}(\widehat\phi,\widetilde\tau_{\widehat\phi})+e_V
  \le\widehat V_{\Dtune}(\phi^\ast,\widetilde\tau_{\phi^\ast})+e_V
  \le V(\phi^\ast,\widetilde\tau_{\phi^\ast})+2e_V
  &&\text{by }E_1\text{ and \eqref{eq:decoupled-select}},\\
  V(\phi^\ast,\widetilde\tau_{\phi^\ast})
  &\le V^\star+Ls_{\mathrm T}^\gamma
  &&\text{by }E_2\text{ and \eqref{eq:proof-holder}}.
\end{align*}
Combining the four lines gives \eqref{eq:th-size-decoupled}. If each
numerical size evaluation has error at most $\epsilon_\mu$, the two
comparisons of $\widehat V$ with $V$ in each chain gain $\epsilon_\mu$ each,
which gives the additional $2\epsilon_\mu$.
\end{proof}

\subsection{Proofs of the deployment results}
\label{app:proofs-local}

\begin{lemma}[Argmin over a finite set]
\label{lem:th-argmin}
Let $\Phibold_0\subseteq\Phibold$ be non-empty. Let $\xi_n\in\mathbb R^{\Phibold}$
and $\eta_n\in\mathbb R^d$ be random vectors such that
$\big((\xi_{n,\phi})_{\phi\in\Phibold_0},\eta_n\big)\Rightarrow(\zeta,\eta)$,
where $\zeta$ has a unique minimiser almost surely, and
$\xi_{n,\phi}\to+\infty$ in probability for $\phi\notin\Phibold_0$. Let
$\widehat\jmath_n$ be any minimiser of $\xi_n$. Then
$\Pr(\widehat\jmath_n\in\Phibold_0)\to1$ and
$(\widehat\jmath_n,\eta_n)\Rightarrow(\arg\min_{\phi\in\Phibold_0}\zeta_\phi,\eta)$.
\end{lemma}

\begin{proof}
The vector $(\xi_{n,\phi})_{\phi\in\Phibold_0}$ is tight, so
$\Pr\{\min_{\phi\notin\Phibold_0}\xi_{n,\phi}>\max_{\phi\in\Phibold_0}\xi_{n,\phi}\}\to1$.
On this event $\widehat\jmath_n\in\Phibold_0$ and $\widehat\jmath_n$ is a
minimiser of $(\xi_{n,\phi})_{\phi\in\Phibold_0}$. The map
$(x,y)\mapsto(\arg\min_\phi x_\phi,y)$ from
$\mathbb R^{\Phibold_0}\times\mathbb R^d$ to $\Phibold_0\times\mathbb R^d$
(with any fixed tie-breaking rule and the discrete topology on
$\Phibold_0$) is continuous at every $(x,y)$ for which $x$ has a unique
minimiser, because a unique minimiser of a finite vector is unchanged by
sufficiently small perturbations. The limit puts probability one on such
points, and the continuous mapping theorem gives the claim.
\end{proof}

\begin{lemma}[Expansions for order-statistic thresholds]
\label{lem:th-local-expansion}
Suppose Assumption~\ref{ass:th-local} holds. Let $S$ be a sample of $N$
held-out observations with $N/n\to\kappa\in(0,\infty)$, let $k_N\le N$ be
integers with $\sqrt N\{k_N/(N+1)-p\}\to b$, and for each $\phi$ let
$\widehat\tau^S_\phi=Z^{\phi,S}_{(k_N)}$ and
$\widehat r^S_\phi=R(\phi,\widehat\tau^S_\phi)-\alpha$. Write
$G^S_\phi=-N^{-1/2}\sum_{i\in S}\{I_{\phi,n}(X_i,Y_i)-p\}$ and
$W^S_\phi=N^{-1/2}\sum_{i\in S}\{g_{\phi,n}(X_i)-v_{\phi,n}(\alpha)\}$.
Then, for every $\phi$:
\begin{enumerate}
  \item[(i)] $\sqrt N\,\widehat r^S_\phi=-b-G^S_\phi+o_p(1)$;
  \item[(ii)] for any random $\widehat r$ with $\sqrt n\,\widehat r=O_p(1)$
  and $\widehat\tau=\tau_{\phi,n}(\alpha+\widehat r)$,
  \[
    \sqrt n\{V(\phi,\widehat\tau)-V_n^\star\}
    =\sqrt n\{v_{\phi,n}(\alpha)-V_n^\star\}-\lambda_\phi\sqrt n\,\widehat r+o_p(1);
  \]
  \item[(iii)] for $\widehat\tau$ as in (ii),
  $\sqrt N\,(\widehat V_S-V)(\phi,\widehat\tau)=W^S_\phi+o_p(1)$.
\end{enumerate}
By (o), $\widehat\tau^S_\phi=\tau_{\phi,n}(\alpha+\widehat r^S_\phi)$ almost
surely, and $\sqrt n\,\widehat r^S_\phi=O_p(1)$ by (i) and
\eqref{eq:th-local-clt}, so (ii) and (iii) apply to $\widehat\tau^S_\phi$.
\end{lemma}

\begin{proof}
(i) Write $U_i=F_{\phi,n}(A_{\phi,n}(X_i,Y_i))$ for $i\in S$. By
Assumption~\ref{ass:th-local}(o), these are i.i.d.\ uniform,
$R(\phi,\widehat\tau^S_\phi)=1-U_{(k_N)}$, and
$I_{\phi,n}(X_i,Y_i)=\mathbf 1\{U_i\le p\}$ almost surely, so that
$\mathbb U_N(p)=-G^S_\phi$ in the notation of Lemma~\ref{lem:th-bahadur}.
Since $\sqrt N\{k_N/N-k_N/(N+1)\}\to0$, Lemma~\ref{lem:th-bahadur} gives
$\sqrt N(U_{(k_N)}-p)=b+G^S_\phi+o_p(1)$, and
$\sqrt N\,\widehat r^S_\phi=\sqrt N(p-U_{(k_N)})$.

(ii) By \eqref{eq:proof-v-of-r}, which holds under (o),
$V(\phi,\widehat\tau)=v_{\phi,n}(\alpha+\widehat r)$. Given $\epsilon>0$,
choose $L_0$ with $\Pr(\sqrt n|\widehat r|>L_0)<\epsilon$. On the complement,
$|\sqrt n\{v_{\phi,n}(\alpha+\widehat r)-v_{\phi,n}(\alpha)\}+\lambda_\phi\sqrt n\,\widehat r|$
is at most the supremum over $|t|\le L_0$ in
Assumption~\ref{ass:th-local}(a), which tends to zero.

(iii) Since $V(\phi,q_{\phi,n})=v_{\phi,n}(\alpha)$, we have
$\sqrt N(\widehat V_S-V)(\phi,q_{\phi,n})=W^S_\phi$. Choosing $L_0$ as in (ii),
\eqref{eq:th-local-equicont} shows that replacing $q_{\phi,n}$ by
$\widehat\tau$ changes this quantity by $o_p(1)$.
\end{proof}

\begin{proof}[Proof of Theorem~\ref{thm:th-local}]
Since $m,n_{\mathrm T}\to\infty$, the index conditions of
Corollary~\ref{cor:th-min-budget} hold for all large $n$, and all thresholds
below are then finite.

\emph{Coupled regime.} Apply Lemma~\ref{lem:th-local-expansion} with
$S=\Dhold$, $N=n$ and $k_N=k_{\alpha,\delta/M}(n)$, for which
$b=z_{\mathrm C}\sigma_\alpha$ by Lemma~\ref{lem:th-binom-clt}. Write
$G^n=G^{\Dhold}$ and $W^n=W^{\Dhold}$. Parts (i)--(iii) give, for every
$\phi$,
\begin{equation}
  \sqrt n\{V(\phi,\widehat\tau_\phi)-V_n^\star\}
  =\sqrt n\{v_{\phi,n}(\alpha)-V_n^\star\}
  +\lambda_\phi(z_{\mathrm C}\sigma_\alpha+G^n_\phi)+o_p(1),
  \label{eq:proof-coupled-size}
\end{equation}
and the selection criterion satisfies
\[
  \xi_{n,\phi}:=\sqrt n\{\widehat V_{\Dhold}(\phi,\widehat\tau_\phi)-V_n^\star\}
  =\sqrt n\{v_{\phi,n}(\alpha)-V_n^\star\}
  +\lambda_\phi(z_{\mathrm C}\sigma_\alpha+G^n_\phi)+W^n_\phi+o_p(1).
\]
By Assumption~\ref{ass:th-local}(a), the first term tends to $h_\phi$ for
$\phi\in\Phibold_0$ and to $+\infty$ otherwise, while the remaining terms are
$O_p(1)$ by \eqref{eq:th-local-clt}. Hence, by \eqref{eq:th-local-clt} and
Slutsky's lemma, $((\xi_{n,\phi})_{\phi\in\Phibold_0},G^n)\Rightarrow
((h_\phi+\lambda_\phi(z_{\mathrm C}\sigma_\alpha+G^{\mathrm C}_\phi)+W^{\mathrm C}_\phi)_{\phi\in\Phibold_0},G^{\mathrm C})$,
and $\xi_{n,\phi}\to\infty$ in probability for $\phi\notin\Phibold_0$.
Lemma~\ref{lem:th-argmin} and Assumption~\ref{ass:th-local}(c) give
$(\widehat\phi_{\mathrm C},G^n)\Rightarrow(J_{\mathrm C},G^{\mathrm C})$ and
$\Pr(\widehat\phi_{\mathrm C}\in\Phibold_0)\to1$. By
\eqref{eq:proof-coupled-size},
\[
  \sqrt n\{V(\widehat\phi_{\mathrm C},\widehat\tau_{\mathrm C})-V_n^\star\}
  =\sum_{\phi\in\Phibold_0}\mathbf 1\{\widehat\phi_{\mathrm C}=\phi\}
  \{h_\phi+\lambda_\phi(z_{\mathrm C}\sigma_\alpha+G^n_\phi)\}+o_p(1),
\]
and the continuous mapping theorem, applied to
$(j,g)\mapsto h_j+\lambda_j(z_{\mathrm C}\sigma_\alpha+g_j)$ on
$\Phibold_0\times\mathbb R^{\Phibold}$, gives \eqref{eq:th-local-qc}.

\emph{Decoupled regime: selection.} Apply Lemma~\ref{lem:th-local-expansion}
with $S=\Dtune$, $N=n_{\mathrm T}$, $\kappa=1-c$ and
$k_N=k_\alpha(n_{\mathrm T})$, for which $b=0$ by
Lemma~\ref{lem:th-binom-clt}. With $G^{\mathrm T,n}=G^{\Dtune}$,
$W^{\mathrm T,n}=W^{\Dtune}$ and $n/n_{\mathrm T}\to1/(1-c)$, part (i) gives
$\sqrt n\,\widetilde r_\phi=-G^{\mathrm T,n}_\phi/\sqrt{1-c}+o_p(1)$, and
parts (ii)--(iii) give
\[
  \sqrt n\{\widehat V_{\Dtune}(\phi,\widetilde\tau_\phi)-V_n^\star\}
  =\sqrt n\{v_{\phi,n}(\alpha)-V_n^\star\}
  +\frac{\lambda_\phi G^{\mathrm T,n}_\phi+W^{\mathrm T,n}_\phi}{\sqrt{1-c}}+o_p(1).
\]
As for the coupled regime, Lemma~\ref{lem:th-argmin} gives
$\widehat\phi_{\mathrm T}\Rightarrow J_{\mathrm T}$ and
$\Pr(\widehat\phi_{\mathrm T}\in\Phibold_0)\to1$.

\emph{Decoupled regime: final calibration.} For the proof, define a threshold
$\widehat\tau^{\mathrm D}_\phi=Z^{\phi,\Dcal}_{(k_{\alpha,\delta}(m))}$ for
every $\phi$; the deployed threshold is
$\widehat\tau^{\mathrm{HP}}_{\mathrm D}=\widehat\tau^{\mathrm D}_{\widehat\phi_{\mathrm T}}$.
Apply Lemma~\ref{lem:th-local-expansion} with $S=\Dcal$, $N=m$, $\kappa=c$
and $b=z_{\mathrm D}\sigma_\alpha$. With $G^{\mathrm D,m}=G^{\Dcal}$ and
$n/m\to1/c$, parts (i)--(ii) give, for every $\phi$,
\[
  \sqrt n\{V(\phi,\widehat\tau^{\mathrm D}_\phi)-V_n^\star\}
  =\sqrt n\{v_{\phi,n}(\alpha)-V_n^\star\}
  +\frac{\lambda_\phi}{\sqrt c}(z_{\mathrm D}\sigma_\alpha+G^{\mathrm D,m}_\phi)+o_p(1).
\]
The vector $G^{\mathrm D,m}$ is a function of $\Dcal$, and
$\widehat\phi_{\mathrm T}$ is a function of $\Dtune$, which is independent of
$\Dcal$. Hence $(\widehat\phi_{\mathrm T},G^{\mathrm D,m})$ has a product law,
and since each marginal converges, $(\widehat\phi_{\mathrm T},G^{\mathrm D,m})\Rightarrow(J_{\mathrm T},G^{\mathrm D})$
with $G^{\mathrm D}$ an independent copy of the $G$ block. Summing over
$\phi\in\Phibold_0$ as for the coupled regime and applying the continuous
mapping theorem gives \eqref{eq:th-local-qd}.

\emph{Expectations.} Weak convergence together with uniform integrability
implies convergence of means \citep[Theorem~2.20]{vandervaart1998asymptotic}.
For \eqref{eq:th-local-ed}, $h_{J_{\mathrm T}}\le\max_{\phi\in\Phibold_0}h_\phi<\infty$,
and independence of $J_{\mathrm T}$ and $G^{\mathrm D}$ gives
$\mathbb E[\lambda_{J_{\mathrm T}}G^{\mathrm D}_{J_{\mathrm T}}]
=\sum_{\phi}\lambda_\phi\Pr(J_{\mathrm T}=\phi)\,\mathbb E G^{\mathrm D}_\phi=0$.
\end{proof}

The same argument identifies the limiting violation probability of the
matched coupled regime. By part (i) of Lemma~\ref{lem:th-local-expansion},
$\sqrt n\{R(\widehat\phi_{\mathrm C},\widehat\tau_{\mathrm C})-\alpha\}
\Rightarrow-(z_{\mathrm C}\sigma_\alpha+G^{\mathrm C}_{J_{\mathrm C}})$, so
whenever the limit has a continuous distribution,
\begin{equation}
  \Pr\{R(\widehat\phi_{\mathrm C},\widehat\tau_{\mathrm C})>\alpha\}
  \to\Pr\{z_{\mathrm C}\sigma_\alpha+G^{\mathrm C}_{J_{\mathrm C}}<0\}.
  \label{eq:proof-violation}
\end{equation}

\begin{proof}[Proof of Corollary~\ref{cor:th-separated}]
Here $\Phibold_0=\{\phi^\circ\}$, so $J_{\mathrm C}=J_{\mathrm T}=\phi^\circ$
and Assumption~\ref{ass:th-local}(c) holds trivially. Then
$\mathbb EQ_{\mathrm C}=\lambda_{\phi^\circ}z_{\mathrm C}\sigma_\alpha$ and,
by \eqref{eq:th-local-ed},
$\mathbb EQ_{\mathrm D}=\lambda_{\phi^\circ}z_{\mathrm D}\sigma_\alpha/\sqrt c$.
Since $\overline V=\mathbb E[V(\widehat\phi,\widehat\tau)\mid\Dtrain]$, the
expectation conclusion of Theorem~\ref{thm:th-local} gives
\eqref{eq:th-separated}. As $\lambda_{\phi^\circ}\sigma_\alpha>0$ and
$0<z_{\mathrm D}<z_{\mathrm C}$, the decoupled limit is smaller exactly when
$z_{\mathrm D}/\sqrt c<z_{\mathrm C}$, that is, when $c>c^\ast$; hence
$\mathcal C^{(1)}_{\mathrm D}=(c^\ast,1)$.
\end{proof}

\begin{proof}[Proof of Corollary~\ref{cor:th-necessary}]
Since $W^{\mathrm C}=0$, the coupled criterion in
\eqref{eq:th-local-jc} coincides with the quantity whose value at the
minimiser is $Q_{\mathrm C}$, so
\[
  Q_{\mathrm C}=\min_{\phi\in\Phibold_0}
  \big\{h_\phi+\lambda_\phi(z_{\mathrm C}\sigma_\alpha+G^{\mathrm C}_\phi)\big\}.
\]
Let $J'$ have the law of $J_{\mathrm T}$ and be independent of
$G^{\mathrm C}$. Since the minimum is at most the value at $J'$, and
$\mathbb E[\lambda_{J'}G^{\mathrm C}_{J'}]=0$ by independence,
\[
  \mathbb EQ_{\mathrm C}
  \le\mathbb E h_{J'}+z_{\mathrm C}\sigma_\alpha\,\mathbb E\lambda_{J'}
  =\mathbb E h_{J_{\mathrm T}}+z_{\mathrm C}\sigma_\alpha\,\mathbb E\lambda_{J_{\mathrm T}}.
\]
If $c\le c^\ast$, then $z_{\mathrm C}\le z_{\mathrm D}/\sqrt c$, and since
$\lambda_\phi>0$ the right side is at most $\mathbb EQ_{\mathrm D}$ by
\eqref{eq:th-local-ed}. Hence $c\notin\mathcal C^{(1)}_{\mathrm D}$, which
proves $\mathcal C^{(1)}_{\mathrm D}\subseteq(c^\ast,1)$. That $c>c^\ast$ is not sufficient follows from
Proposition~\ref{prop:th-effective}: for $r<1$, $c^\ast_{\mathrm{dep}}(r,M)>c^\ast$
whenever it exists, and for $c\in(c^\ast,c^\ast_{\mathrm{dep}}]$ decoupling
does not have the smaller first-order expected deployed size
(Table~\ref{tab:th-effective}).
\end{proof}

\begin{proof}[Proof of Proposition~\ref{prop:th-effective}]
Represent the equicorrelated Gaussian vectors as
$G_\phi=\sigma_\alpha(\sqrt r\,Z_0+\sqrt{1-r}\,Z_\phi)$ with
$Z_0,Z_1,\dots,Z_M$ i.i.d.\ standard normal, and similarly for
$G^{\mathrm T}$ and $G^{\mathrm D}$. Since $M\ge2$,
$\mu_M=\mathbb E\min_jZ_j<\mathbb EZ_1=0$.

\emph{Case $r<1$.} The differences $G_\phi-G_\psi$ have variance
$2\sigma_\alpha^2(1-r)>0$, so with $h_\phi=0$, equal slopes and $W=0$ both
criteria \eqref{eq:th-local-jc} and \eqref{eq:th-local-jt} have a unique
minimiser almost surely, and Theorem~\ref{thm:th-local} applies.
$J_{\mathrm C}$ minimises $G^{\mathrm C}_\phi$, so
$\mathbb EQ_{\mathrm C}=\lambda\{z_{\mathrm C}\sigma_\alpha+\mathbb E\min_\phi G^{\mathrm C}_\phi\}
=\lambda\sigma_\alpha(z_{\mathrm C}+\sqrt{1-r}\,\mu_M)$, and
\eqref{eq:th-local-ed} gives
$\mathbb EQ_{\mathrm D}=\lambda\sigma_\alpha z_{\mathrm D}/\sqrt c$.

\emph{Case $r=1$.} All coordinates of $G$ coincide, so uniqueness fails, but
it is not needed. In \eqref{eq:proof-coupled-size} and its decoupled
analogue the expansion holds for every $\phi$, whatever is selected, and
$G^n_\phi-G^n_\psi\Rightarrow0$, hence $\to0$ in probability. Therefore
$G^n_{\widehat\phi_{\mathrm C}}=G^n_{\phi_1}+o_p(1)$ and
$G^{\mathrm D,m}_{\widehat\phi_{\mathrm T}}=G^{\mathrm D,m}_{\phi_1}+o_p(1)$
for a fixed $\phi_1$, which gives
$Q_{\mathrm C}=\lambda(z_{\mathrm C}\sigma_\alpha+G_{\phi_1})$ and
$Q_{\mathrm D}=\lambda(z_{\mathrm D}\sigma_\alpha+G^{\mathrm D}_{\phi_1})/\sqrt c$.
Their means agree with \eqref{eq:th-effective-size}, because $a_{M,1}=z_{\mathrm C}$.

\emph{Violation probability.} By \eqref{eq:proof-violation} (and the $r=1$
argument above), the limiting violation probability is
$\Pr\{z_{\mathrm C}\sigma_\alpha+\min_\phi G_\phi<0\}$. For $r<1$, using the
symmetry $Z\mapsto-Z$,
\[
  1-\delta_{\mathrm{eff}}(r)
  =\Pr\Big\{\max_\phi(\sqrt r\,Z_0+\sqrt{1-r}\,Z_\phi)\le z_{\mathrm C}\Big\}
  =\int\varphi_{\mathcal N}(t)\,
  \Phi_{\mathcal N}\!\Big(\frac{z_{\mathrm C}-\sqrt r\,t}{\sqrt{1-r}}\Big)^M dt,
\]
by conditioning on $Z_0=t$. At $r=0$ this is $\Phi_{\mathcal N}(z_{\mathrm C})^M=(1-\delta/M)^M$.
At $r=1$, $\delta_{\mathrm{eff}}(1)=\Pr(Z_0<-z_{\mathrm C})=\delta/M$.
Slepian's inequality implies that $\Pr(\max_\phi G_\phi/\sigma_\alpha\le t)$
is non-decreasing in $r$ for each $t$, so $\delta_{\mathrm{eff}}(r)$
is non-increasing.

\emph{Oracle indices.} For an index with $\sqrt n\{k/(n+1)-p\}\to b$,
Lemma~\ref{lem:th-local-expansion}(i), applied jointly over $\phi$, gives
the simultaneous limiting violation probability $\Pr(b+\min_\phi G_\phi<0)$. In the tied equal-slope model
with $W=0$, the selected candidate minimises the same fluctuation, so its
limiting violation probability is identical. This also holds at $r=1$,
where all fluctuations agree. The continuous, strictly decreasing limiting
violation curve determines the simultaneous first-order index and the
selection-aware first-order index: both have shift equal to the
$(1-\delta)$-quantile of $-\min_\phi G_\phi$. For the selection-aware
minimum, smaller indices cannot certify: any sequence of bounded shifts
below this quantile has a subsequence with limiting violation probability
above $\delta$, and shifts tending to $-\infty$ violate with probability
approaching one by the fixed-candidate order-statistic bounds and a finite
union bound. The first-order Bonferroni shift is fixed in $r$, whereas
Slepian's inequality makes the common oracle shift non-increasing in $r$.
Hence their first-order gap is non-decreasing in $r$.

\emph{Break-even.} Since $\lambda\sigma_\alpha>0$, decoupling is smaller
exactly when $z_{\mathrm D}/\sqrt c<a_{M,r}$. If $a_{M,r}>z_{\mathrm D}>0$,
this is $c>(z_{\mathrm D}/a_{M,r})^2$. If $a_{M,r}\le z_{\mathrm D}$, then
$z_{\mathrm D}/\sqrt c>z_{\mathrm D}\ge a_{M,r}$ for every $c\in(0,1)$, so $\mathcal C^{(1)}_{\mathrm D}=\emptyset$. At
$r=1$, $a_{M,1}=z_{\mathrm C}$ and $c^\ast_{\mathrm{dep}}(1,M)=c^\ast$.
Finally, $a_{M,r}\le z_{\mathrm C}$ because $\mu_M<0$, so
$c^\ast_{\mathrm{dep}}(r,M)\ge c^\ast$ whenever it exists, with strict
inequality for $r<1$.
\end{proof}

\subsection{Proof of Proposition~\ref{prop:th-mixture}}
\label{app:proofs-mixture}

\begin{lemma}[Minimality of density superlevel sets]
\label{lem:th-hpd-min}
Let $Y$ have a Lebesgue density $f$, let $t>0$ and $H=\{y:f(y)\ge t\}$. Every
measurable $C$ with $\Pr(Y\in C)\ge\Pr(Y\in H)$ satisfies
$\mu(C)\ge\mu(H)$.
\end{lemma}

\begin{proof}
From $\Pr(Y\in C)\ge\Pr(Y\in H)$ we get
$\Pr(Y\in C\setminus H)\ge\Pr(Y\in H\setminus C)$. Since $f<t$ on
$C\setminus H$ and $f\ge t$ on $H\setminus C$,
$t\,\mu(C\setminus H)\ge\Pr(Y\in C\setminus H)\ge\Pr(Y\in H\setminus C)\ge t\,\mu(H\setminus C)$.
Hence $\mu(C)-\mu(H)=\mu(C\setminus H)-\mu(H\setminus C)\ge0$.
\end{proof}

\begin{proof}[Proof of Proposition~\ref{prop:th-mixture}]
The density is
$f(y)=\tfrac12\varphi_{\mathcal N}(y+a)+\tfrac12\varphi_{\mathcal N}(y-a)
=\varphi_{\mathcal N}(y)e^{-a^2/2}\cosh(ay)$. It is real-analytic, positive
and tends to zero at $\pm\infty$, so each level set $\{f=t\}$, $t>0$, is
finite. Hence $t\mapsto\Pr\{f(Y)\ge t\}$ is continuous and decreases from
$1$ to $0$, and the HPD set $H$ with coverage exactly $1-\alpha$ exists. By
Lemma~\ref{lem:th-hpd-min}, $V_{\mathrm{HPD}}(a)=\mu(H)$ is the smallest
Lebesgue measure among all sets with coverage at least $1-\alpha$.

(i) $(\log f)''(y)=-1+a^2\,\mathrm{sech}^2(ay)\le a^2-1\le0$ for $a\le1$, so
$f$ is log-concave, and its superlevel sets are intervals. Thus $H$ is an
interval, giving $V_{\mathrm{conn}}(a)\le V_{\mathrm{HPD}}(a)$, and the
reverse inequality holds by minimality of $H$.

(ii) Let $z=z_{1-\alpha/2}$ and
$H'=[-a-z,-a+z]\cup[a-z,a+z]$. Each mixture component gives mass at least
$1-\alpha$ to its own interval, so $\Pr(Y\in H')\ge1-\alpha$ and, by
minimality, $V_{\mathrm{HPD}}(a)\le\mu(H')\le4z$. For the lower bound, let
$I=[l,u]$ be an interval with $\Pr(Y\in I)\ge1-\alpha$. Then
$\alpha\ge\Pr(Y>u)\ge\tfrac12\{1-\Phi_{\mathcal N}(u-a)\}$, so
$\Phi_{\mathcal N}(u-a)\ge1-2\alpha$ and $u\ge a+z_{1-2\alpha}$; here
$\alpha<1/2$ is used. By symmetry, $l\le-a-z_{1-2\alpha}$, so
$\mu(I)\ge2a+2z_{1-2\alpha}$. Taking the infimum over $I$ and subtracting
gives the last claim.
\end{proof}

\subsection{Proof of Remark~\ref{rem:lplus}}
\label{app:proofs-lplus}

\begin{proof}
Fix the candidate and the held-out scores, and let
$k(\tau)=\sum_{i=1}^{n}\mathbf 1\{Z_i^\phi\le\tau\}$ be the number of
covered observations. The $n-k(\tau)$ miscoverage losses and the extra
loss equal to $1$ contribute $n+1-k(\tau)$ coordinates of the Dirichlet
weight vector. If $k(\tau)=0$, their sum is $1$ almost surely, so the
feasibility condition fails because $\alpha<1$ and $\delta'<1$.
If $1\le k(\tau)\le n$, the aggregation property of the Dirichlet
distribution gives
\[
L^{+}(\tau)\sim
\mathrm{Beta}\bigl(n+1-k(\tau),k(\tau)\bigr).
\]
Using $I_x(a,b)=1-I_{1-x}(b,a)$, we obtain
\[
\Pr_U\{L^{+}(\tau)\le\alpha\}\ge1-\delta'
\quad\Longleftrightarrow\quad
I_{1-\alpha}\bigl(k(\tau),n+1-k(\tau)\bigr)\le\delta'.
\]

Let $k^*=k_{\alpha,\delta'}(n)$. By Lemma~\ref{lem:th-index}, the
Beta-tail expression on the right is non-increasing in the integer
$k(\tau)$. If $k^*\le n$, feasibility is therefore equivalent to
$k(\tau)\ge k^*$. For ordered scores, including ties,
\[
k(\tau)\ge k^*
\quad\Longleftrightarrow\quad
\tau\ge Z_{(k^*)}^{\phi}.
\]
Hence $Z_{(k^*)}^{\phi}$ is the smallest feasible threshold, without a
continuity assumption on the score distribution.

If $k^*=n+1$, even $k(\tau)=n$ is infeasible: with all held-out points
covered,
\[
\Pr_U\{L^{+}(\tau)\le\alpha\}
=I_\alpha(1,n)=1-(1-\alpha)^n<1-\delta'.
\]
By Corollary~\ref{cor:th-min-budget}, this is precisely the case
$n<m_0(\alpha,\delta')$. Returning the full set is then the prescribed
fallback, whose true miscoverage is zero; it is not an assertion that the
displayed $L^{+}$ feasibility inequality holds at $+\infty$.
The choices $\delta'=\delta$ for $M=1$ and $\delta'=\delta/M$ for $M>1$
give the claimed correspondence with the matched coupled regime.
\end{proof}

\section{Experimental details}
\label{app:experiments}

\subsection{Configurations, scores and paired protocols}
\label{app:exp-matched}

\paragraph{Data-generating distributions.}
In every setting $X\sim\mathrm{Unif}[-2,2]$. In the first three,
\[
Y\mid X=x\sim w\,\mathcal N(x,s^2)
 +(1-w)\,\mathcal N(0.5x+a,s^2).
\]
The separated, overlapping and unimodal parameters $(a,w,s)$ are respectively
$(4,0.5,0.4)$, $(2.5,0.7,0.8)$ and $(0,0.5,0.8)$.
In the misspecified setting the equal-weight component means are
$x+0.4x^2-0.6$ and $0.5x+3.5-0.3x^2$, with independent component noise
$0.4t_4$. The fitted predictor is always a two-component Gaussian mixture
of linear experts, trained by deterministic EM on 300 observations. The
fourth predictor is deliberately misspecified; certification holds without a
correctly specified density.

\paragraph{Candidate constructions.}
Let $\widehat\mu(x)$, $\widehat\sigma(x)$ and $\widehat F(y\mid x)$ denote
the fitted mixture mean, standard deviation and CDF. The connected scores
are $|y-\widehat\mu(x)|$, $|y-\widehat\mu(x)|/\widehat\sigma(x)$ and
$|\widehat F(y\mid x)-1/2|$. The density-level score is
$-\log\widehat p(y\mid x)$; the mass-normalised score ranks a response by
the fitted mass at densities at least as large as its own
(\eqref{eq:hpd_score}--\eqref{eq:score-mass}). The mass is integrated and
normalised on the numerical output grid, so the numerical score is part of
the deployed procedure. Density-level thresholds share a density cutoff
across inputs; mass-score thresholds share an approximately common
predictive mass. The two scores can select different candidates and give
different calibrated sizes, and either can return connected sets.

The libraries are nested: connected $M=3$; HPD $M=5$, adding the two
untempered density-based scores; and tempered $M=9$, adding both scores
with every fitted component scale multiplied by 1.5 or 2. The two-candidate
library contains only the equal-tailed and untempered density-level scores.
All candidate fits are fixed before held-out data are used, and library
comparisons vary score and geometry together under common predictors.

\paragraph{Exploratory allocations and validation.}
The exploratory study uses seeds 0--299, $n\in\{200,1000\}$ and
$c\in\mathcal G=\{0.20,0.25,\ldots,0.95\}$. A seed has one fitted model
and a shared 1000-observation held-out pool; the first $n$ observations
supply the chosen budget. The first $n-\mathrm{round}(cn)$ are tuning
observations and the rest final calibration observations. VFCP-HP tunes
with the native marginal index, discards the temporary threshold and
recalibrates the chosen structure with the matched HP index. EFCP-HP uses
all $n$ observations and the $\delta/M$ index. Differences are paired by
training seed and held-out data, and library comparisons fix $c=0.75$.

For the HPD precision study at $n=1000$, allocations are locked
using seeds 0--299: 0.90, 0.75, 0.90 and 0.85 for the separated, overlapping,
unimodal and misspecified settings. All principal EFCP-HP/EFCP-SIM/VFCP-HP comparisons
then use the common 700 seeds 300--999, which form the independent
validation cohort. Their paired 95\% intervals use 5000 seed-bootstrap
resamples with allocations held fixed. The 300-fit library-gain intervals
use paired seed bootstraps, and allocation-curve intervals use pointwise
analytic paired Student-t intervals (299 degrees of freedom).

\paragraph{Population-informed benchmarks.}
The reference estimate of each candidate's population threshold defines
simultaneous failure events. Exploratory EFCP-SIM uses 4000 inner
resamples and the precision study 20\,000. These estimate, conditional on
each fitted model, the common index that controls simultaneous violation.
Because the estimate draws on population references and inner Monte Carlo,
EFCP-SIM is a population-informed benchmark. SA calibration is likewise
conditional on each fitted model (Appendix~\ref{app:exp-conditional-sa});
pooling replicates across refitted models would target a mixture over
training fits. Native marginal methods carry their own marginal guarantees
(Appendix~\ref{app:exp-native}).

\subsection{Library value, normalisation and selected identities}
\label{app:exp-library}

Table~\ref{tab:exp-value} reports within-library oracle estimates. The
oracle is computed separately for every fitted library before averaging,
so it estimates $\mathbb E\min_\phi v_\phi(\alpha)$. Coverage-indicator
correlations use population-reference thresholds; C denotes the three
connected scores and H the six density-based scores in the tempered
library. The block means summarise a non-equicorrelated library.

\begin{table}[!htbp]
\centering
\footnotesize
\setlength{\tabcolsep}{3pt}
\caption{400-point oracle values and coverage-indicator dependence (300 exploratory seeds, $\alpha=0.1$). Gain is the connected-to-HPD oracle reduction relative to the connected oracle. Correlations average the C--C, C--H and H--H pair blocks of the nine-candidate library at reference population thresholds. Oracle sizes use finite references.}
\label{tab:exp-value}

\begin{tabular}{@{}lccccccc@{}}
\toprule
Setting & $M=3$ & $M=5$ & $M=9$ & Gain & C--C & C--H & H--H \\
\midrule
Separated & 5.033 & 2.646 & 2.641 & 47.4\% & 0.57 & 0.38 & 0.94 \\
Overlapping & 4.465 & 4.396 & 4.394 & 1.6\% & 0.67 & 0.72 & 0.71 \\
Unimodal & 2.807 & 2.798 & 2.792 & 0.3\% & 0.92 & 0.92 & 0.94 \\
Misspecified & 4.789 & 4.073 & 4.051 & 14.9\% & 0.79 & 0.57 & 0.73 \\
\bottomrule
\end{tabular}
\end{table}

Table~\ref{tab:exp-deployed-gain} gives the paired library gains under the
400-point protocol. Retention ratios summarise the substantial oracle gains;
the near-zero unimodal denominator makes its ratios unstable, and
Appendix~\ref{app:exp-numerical} treats that setting.

\begin{table}[!htbp]
\centering
\footnotesize
\setlength{\tabcolsep}{3pt}
\caption{400-point $M=3$ minus $M=5$ library gains at $n=1000$, $\alpha=\delta=0.1$ (300 paired seeds). Entries give mean gain and the 95\% paired bootstrap interval. VFCP-HP uses $c=0.75$ in both libraries.}
\label{tab:exp-deployed-gain}

\begin{tabular}{@{}lccc@{}}
\toprule
Setting & Oracle & EFCP-HP & VFCP-HP \\
\midrule
Separated & \topstack{$2.3872$\\$[2.3847,2.3896]$} & \topstack{$2.3082$\\$[2.2991,2.3172]$} & \topstack{$2.3485$\\$[2.3379,2.3588]$} \\
Overlapping & \topstack{$0.0693$\\$[0.0659,0.0725]$} & \topstack{$0.0429$\\$[0.0368,0.0488]$} & \topstack{$0.0650$\\$[0.0538,0.0769]$} \\
Unimodal & \topstack{$0.0084$\\$[0.0077,0.0091]$} & \topstack{$-0.0111$\\$[-0.0128,-0.0094]$} & \topstack{$0.0056$\\$[0.0033,0.0081]$} \\
Misspecified & \topstack{$0.7156$\\$[0.7080,0.7228]$} & \topstack{$0.5984$\\$[0.5830,0.6131]$} & \topstack{$0.6463$\\$[0.6286,0.6632]$} \\
\bottomrule
\end{tabular}
\end{table}

\begin{table}[!htbp]
\centering
\footnotesize
\setlength{\tabcolsep}{3pt}
\caption{Tempered-candidate expansion, $M=5$ to $M=9$, using 300 paired seeds at $n=1000$, $\alpha=\delta=0.1$. Deployed gains are $M=5$ minus $M=9$ mean size, with analytic paired SEs in parentheses; negative values indicate worse deployment after expansion. VFCP-HP uses $c=0.75$. Oracle values use the 400-point reference/grid convention.}
\label{tab:app-exp-tempered}

\begin{tabular}{@{}lcccc@{}}
\toprule
Setting & Oracle $M=5$ & Oracle $M=9$ & EFCP-HP gain (SE) & VFCP-HP gain (SE) \\
\midrule
Separated & 2.6457 & 2.6414 & $-0.0059$ (0.0013) & $-0.0035$ (0.0017) \\
Overlapping & 4.3957 & 4.3944 & $-0.0213$ (0.0013) & $-0.0036$ (0.0031) \\
Unimodal & 2.7982 & 2.7921 & $-0.0088$ (0.0011) & 0.0022 (0.0013) \\
Misspecified & 4.0731 & 4.0513 & $-0.0108$ (0.0032) & $-0.0113$ (0.0056) \\
\bottomrule
\end{tabular}
\end{table}

Tempered candidates improve the oracle marginally and worsen
deployment. Every coupled point comparison in
Table~\ref{tab:app-exp-tempered} is negative, and the decoupled comparisons
are mixed. Final VFCP-HP calibration uses $\delta$ without an $M$
correction, so its negative contrasts show that library growth acts through
selection as well as certification.

\begin{table}[!htbp]
\centering
\footnotesize
\setlength{\tabcolsep}{3pt}
\caption{400-point density/mass candidates at reference risk $\alpha=0.1$ (300 exploratory seeds). Slopes are central-difference estimates of the risk-to-size conversion. Oracle wins count, per fit, the minimiser among all five HPD-library candidates; the remaining wins belong to connected candidates.}
\label{tab:app-exp-candidates}

\begin{tabular}{@{}llccc@{}}
\toprule
Setting & Score & Mean oracle size & Mean slope & Oracle wins \\
\midrule
Separated & Density & 2.6545 & 7.877 & 4/300 \\
Separated & Mass & 2.6457 & 7.874 & 296/300 \\
Overlapping & Density & 4.4021 & 11.270 & 178/300 \\
Overlapping & Mass & 4.4074 & 10.874 & 115/300 \\
Unimodal & Density & 2.8152 & 8.287 & 3/300 \\
Unimodal & Mass & 2.8018 & 8.287 & 223/300 \\
Misspecified & Density & 4.0957 & 12.477 & 189/300 \\
Misspecified & Mass & 4.1201 & 11.046 & 111/300 \\
\bottomrule
\end{tabular}
\end{table}

\begin{table}[!htbp]
\centering
\footnotesize
\setlength{\tabcolsep}{3pt}
\caption{Deployed candidate identities for $M=5$, $n=1000$, $\alpha=\delta=0.1$ on the 400-point numerical protocol (300 exploratory seeds; VFCP-HP at $c=0.75$). Counts sum to 300 in each row. R, S and E are residual, standardised-residual and equal-tailed scores. D and N are density-level and mass-normalised HPD scores.}
\label{tab:app-exp-selection}

\begin{tabular}{@{}llccccc@{}}
\toprule
Setting & Rule & R & S & E & D & N \\
\midrule
Separated & HP & 0 & 0 & 0 & 69 & 231 \\
Separated & VF & 0 & 0 & 0 & 85 & 215 \\
Overlapping & HP & 2 & 10 & 34 & 135 & 119 \\
Overlapping & VF & 17 & 26 & 36 & 120 & 101 \\
Unimodal & HP & 85 & 31 & 31 & 18 & 135 \\
Unimodal & VF & 89 & 44 & 49 & 18 & 100 \\
Misspecified & HP & 0 & 0 & 0 & 124 & 176 \\
Misspecified & VF & 0 & 0 & 1 & 154 & 145 \\
\bottomrule
\end{tabular}
\end{table}

Density-level and mass-normalised candidates exchange their oracle ranking
across distributions (Table~\ref{tab:app-exp-candidates}). On the 400-point
grid, the separated oracle chooses the mass score in 296 of 300 fits and the
misspecified oracle chooses the density score in 189. Deployed identities
depart from these oracle choices (Table~\ref{tab:app-exp-selection}): in the
misspecified setting, coupled calibration selects mass in 176 fits and
decoupled selection chooses density in 154. Calibration levels and
estimation noise thus shape selection alongside the population-$\alpha$
ranking.

\subsection{Numerical sensitivity: metric versus deployed procedure}
\label{app:exp-numerical}

\paragraph{400-point evaluation.}
The baseline metric uses trapezoidal cell widths on a 400-point output grid
and averages set length over 2000 independent reference covariates.
For the Gaussian settings, grid endpoints are the extreme component means
at $x=\pm2$, enlarged by 5.5 times the largest component noise scale; the
misspecified grid is $[-5.5,8.5]$. Risk uses 20\,000 independent labelled
reference observations in the exploratory study. The size and risk streams
are shared across procedures within a seed to preserve pairing. Precision
validation increases the labelled risk reference to 100\,000 but retains
the same size convention.

A fixed-score check on representative fits changes sizes by at most
0.00322 across its tested grids and domains, with HPD-mass scores and
selection held fixed. The representative reference-$X$ check gives standard
errors of 0.00027--0.01810 for individual candidate sizes, and replacing
seed-0 reference averages by 512-node quadrature changes equal-tail sizes by
about 0.01921 (separated), 0.01716 (overlapping), $-0.00149$ (unimodal) and
0.01974 (misspecified). Errors of this scale matter for close candidate
rankings, which motivates the frozen-fit study below.

\paragraph{Frozen-fit numerical sensitivity.}
The numerical study uses 32 unimodal fits and two fits each from the
separated and misspecified settings, with five configurations per fit.
Training fits, held-out observations and common reference streams remain
fixed across configurations; hashes and baseline-output checks verify
pairing. Cohort size was set adaptively from a pilot, with fits ordered by a
fixed random permutation, and the bootstrap intervals are descriptive and
conditional on the evaluated cohort.

The configurations have 400, 800 and 1600 grid points on the baseline
score-construction domain, and 1600 and 2400 on a domain expanded by a
factor of 1.5 about its centre. End-to-end refinement recomputes score
construction, reference quantiles, candidate selection and calibration
thresholds, so it changes the numerical procedure itself. Evaluation-only
comparisons freeze the 400-point selected candidates and thresholds.

Continuous set length is evaluated through fitted-CDF inversion for
connected sets and density-level root finding for density-based sets,
including stationary points to detect narrow components. The grid-defined
mass score is inverted consistently with that numerical score. Real-line
length is averaged using 256/512-node Gauss--Legendre integration over
$X$; reference averages with 2000/8192 covariates and baseline/expanded
output-domain clipping provide additional checks.

\begin{table}[!htbp]
\centering
\footnotesize
\setlength{\tabcolsep}{3pt}
\caption{Numerical configurations on the same 32 unimodal fits: $M=3$ minus $M=5$ gain, $n=1000$, $\alpha=\delta=0.1$, VFCP-HP at $c=0.75$. Entries show means and descriptive 95\% paired bootstrap intervals. Continuous rows use real-line length with 512-node $X$ quadrature. Expanded score domains are 1.5-fold. The 400-rule continuous row freezes selection and calibration; later rows recompute both.}
\label{tab:app-exp-numerical}

\begin{tabular}{@{}lccc@{}}
\toprule
Configuration & Oracle & EFCP-HP & VFCP-HP \\
\midrule
Original 400-grid metric & \topstack{$0.00866$\\$[0.00655,0.01070]$} & \topstack{$-0.01116$\\$[-0.01611,-0.00619]$} & \topstack{$0.00861$\\$[0.00403,0.01354]$} \\
400 rule; continuous length & \topstack{$0.00032$\\$[0.00003,0.00083]$} & \topstack{$-0.01936$\\$[-0.02460,-0.01437]$} & \topstack{$0.00329$\\$[-0.00096,0.00824]$} \\
800; full refinement & \topstack{$0.00034$\\$[0.00004,0.00083]$} & \topstack{$-0.01653$\\$[-0.02111,-0.01189]$} & \topstack{$0.00274$\\$[-0.00119,0.00748]$} \\
1600; full refinement & \topstack{$0.00033$\\$[0.00003,0.00083]$} & \topstack{$-0.01587$\\$[-0.02021,-0.01167]$} & \topstack{$0.00378$\\$[-0.00058,0.00872]$} \\
1600 expanded; full refinement & \topstack{$0.00030$\\$[0.00003,0.00077]$} & \topstack{$-0.01652$\\$[-0.02090,-0.01243]$} & \topstack{$0.00280$\\$[-0.00193,0.00822]$} \\
2400 expanded; full refinement & \topstack{$0.00034$\\$[0.00003,0.00085]$} & \topstack{$-0.01597$\\$[-0.02029,-0.01199]$} & \topstack{$0.00390$\\$[-0.00044,0.00900]$} \\
\bottomrule
\end{tabular}
\end{table}

\begin{figure}[!htbp]
\centering
\includegraphics[width=\linewidth]{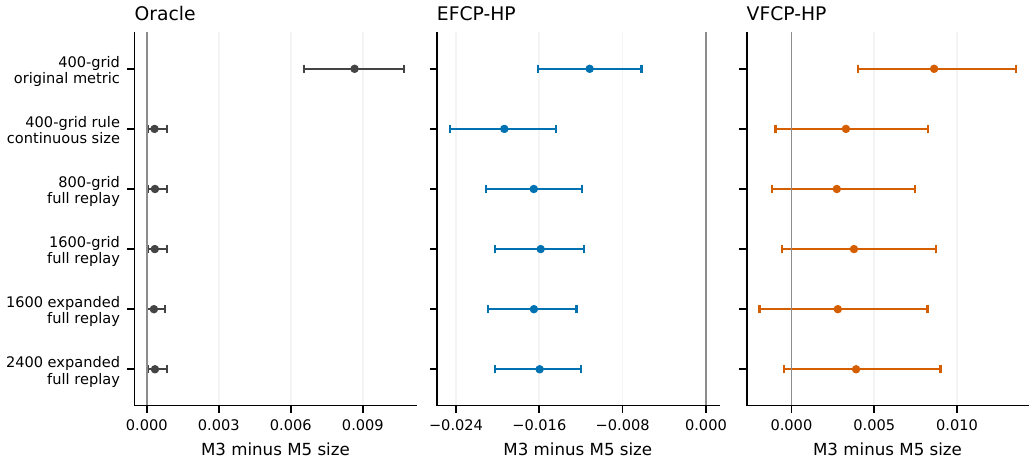}
\caption{Numerical sensitivity on the same 32 unimodal fits, comparing
$M=3$ versus $M=5$ at $n=1000$, $\alpha=\delta=0.1$ and VFCP-HP allocation
$c=0.75$. Points are paired expected-size gains, with descriptive
95\% seed-bootstrap intervals. The first row uses the 400-point grid metric;
the second holds the 400-grid procedure fixed and measures continuous
length. Later rows reselect and recalibrate under the indicated numerical
score configurations, then use real-line length and 512-node integration
over $X$. Expanded configurations use a 1.5-fold score domain. Columns
have different horizontal scales.}
\label{fig:app-exp-numerical}
\end{figure}

Continuous measurement alone moves the coupled gain to $-0.01936$, and
complete refinement gives $-0.01597$ at the finest configuration
(Table~\ref{tab:app-exp-numerical}, Figure~\ref{fig:app-exp-numerical}).
The finest replay changes the $M=5$ selected identity in 12/32 coupled and
6/32 decoupled fits (1/32 and 0/32 for $M=3$). The coupled sign is stable
across configurations while its magnitude varies, and the small decoupled
improvement stays within seed-level noise.

The maximum baseline reproduction error is $4.63\times10^{-11}$. Doubling
the density root mesh changes individual lengths by at most
$4.12\times10^{-13}$, and moving from 256 to 512 quadrature nodes changes a
32-fit unimodal mean contrast by at most about $5.51\times10^{-5}$. In the
two-fit controls, coupled gains stay within 2.3793--2.3946 (separated) and
0.5308--0.5336 (misspecified) across refined configurations, and decoupled
gains within 2.3881--2.3918 and 0.5679--0.5992, so the large gains are
numerically stable. The overlapping setting was outside this study.

\paragraph{Full-set fallback.}
No infinite threshold occurs among the 806\,400 evaluated matched-study
rows or the 18\,000 precision-study rows per setting. The index $n+1$ serves
as the full-set fallback in diagnostic configurations. On the bounded grid
the fallback has the finite grid span as its length, and on the real line
it has infinite length; we therefore report no fallback as a finite
real-line volume.

\subsection{Controlled dependence and coupling-cost mechanisms}
\label{app:exp-mechanism}

The controlled dependence model uses Gaussian-copula scores with standard normal
marginals. The latent correlation is chosen so that the coverage indicators
at probability $p=1-\alpha$ have correlation $r$. Its controlled size
criterion is
\[
b_j+\lambda_j\{\Phi_{\mathcal N}(Z_{j,(k)})-p\},\qquad
b_1=0,\quad b_j=\widetilde h\,s\ (j>1),\quad
s=\overline\lambda\sqrt{\alpha(1-\alpha)}/\sqrt n.
\]
Thus $\widetilde h$ specifies the gap on the local size scale. The main
grid has equal slopes and no extra size-estimation noise, and selection
chooses the smallest criterion at each common index. The construction
isolates dependence and candidate gaps.

The controlled dependence study contains 492 configurations. Its main grid is
\[
\begin{aligned}
M&\in\{2,5,10,20,50,100\},\qquad
r\in\{0,0.3,0.6,0.8,0.9,0.95,0.99\},\\
\widetilde h&\in\{0,0.25,0.5,1,2,4,8\}.
\end{aligned}
\]
The remaining configurations vary size-estimation noise or candidate
slopes, and include diagnostic checks. Main configurations use up to
20\,000 calibration and 5000 independent evaluation replicates; larger
libraries have the reduced budgets recorded in the configuration table.
The SIM index is estimated from simultaneous events. The selection-aware
diagnostic searches the index window from the native marginal index to the
Bonferroni index, and the fitted-model conditional oracle searches every
index in $1,\ldots,n+1$. Evaluation bootstraps condition on the estimated
indices.

For tied independent equal-slope candidates, the selected failure event is
exactly the union event. With
$q_k=\Pr\{\mathrm{Bin}(1000,0.9)\ge k\}$, deterministic inversion of
$1-(1-q_k)^M\le0.1$ gives SIM=SA indices 916, 920 and 925 for
$M=2,5,20$, against the single-candidate index 913. These exact
calculations agree with the tied-independent simulation. The separated and
strongly dependent rows of Figure~\ref{fig:exp-coupling-cost} are estimated
controlled-model diagnostics.

\begin{figure}[p]
\centering
\includegraphics[width=\linewidth]{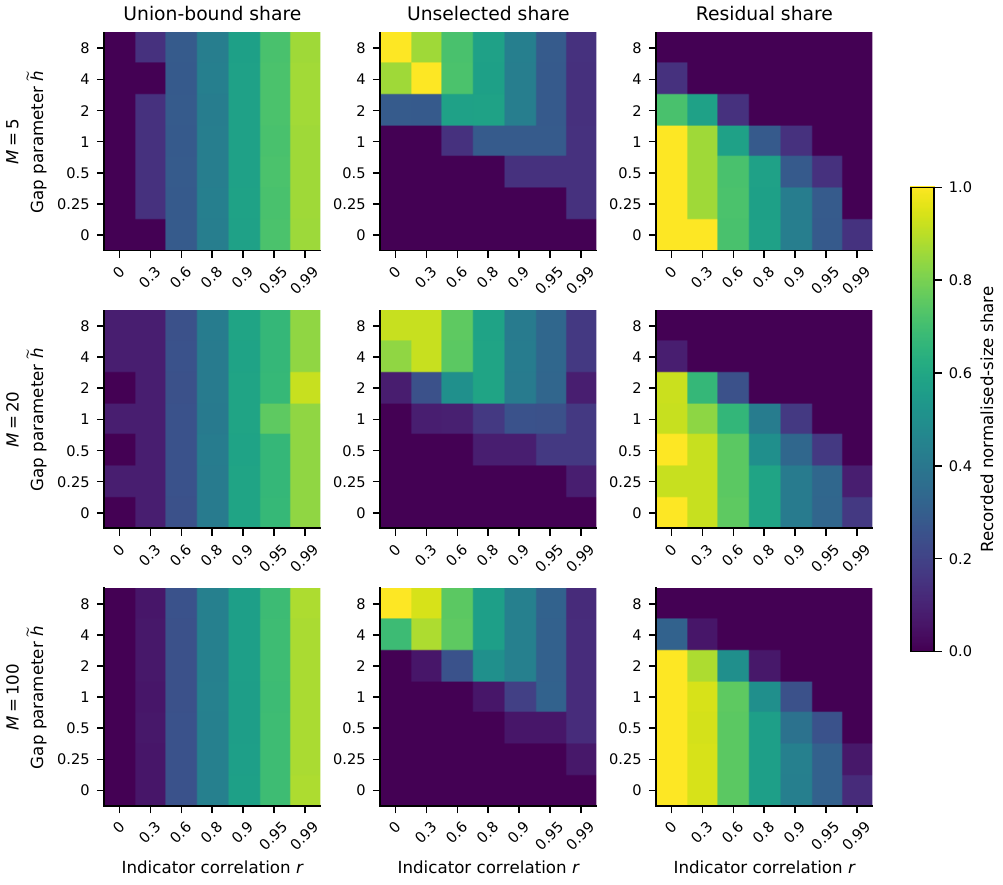}
\caption{Normalised-size cost shares for the main equal-slope,
zero-extra-noise grid, with $n=1000$ and $\alpha=\delta=0.1$.
Rows of panels use $M=5,20,100$; columns are union-bound slack, protection
of unselected candidates and signed residual reuse, translated through
this controlled model's size mapping. Axes are categorical positions for
the non-uniform $r$ and gap values. Colours show point estimates; each cell
is one controlled configuration with its specified inner-replicate budget.
Shares are specific to this controlled size model.}
\label{fig:app-exp-s1-grid}
\end{figure}

The shares in Figure~\ref{fig:app-exp-s1-grid} change with gap, dependence
and library size. For tied $M=5$ candidates at $r=0.99$, the estimated
indices are $k_{\mathrm{SIM}}=k_{\mathrm{SA}}=914$, and the empirical
EFCP-HP violation rate is 0.0232 against 0.0854 for EFCP-SIM. This illustrates
the conservativeness mechanism of Proposition~\ref{prop:th-effective} under
its tied, equal-slope, no-size-noise assumptions.

Four finite-Monte-Carlo exceptions remain in the source diagnostics: one of
492 SIM estimates exceeds the Bonferroni index by one
($M=2,r=0,\widetilde h=8$: 917 versus 916), and three 5\% theory-overlay
checks miss their target. Both are consistent with Monte Carlo error around
the population oracle ordering. Full parameter tables and diagnostics are
in the supplementary material.

\subsection{Frozen-training conditional-SA pilot}
\label{app:exp-conditional-sa}

The conditional diagnostic conditions on each fitted training model, uses
shared inner held-out replicates for SIM and SA, reselects at every index,
and searches all $k\in\{1,\ldots,n+1\}$ without assuming SA monotonicity.
Calibration replicates, independent evaluation holds and risk-reference
streams have separate roles and recorded hashes. The construction targets
the training-conditional oracle in \eqref{eq:oracle-sa}.

A lower-precision check with two fits per setting and 128 calibration
replicates per fit gives a unimodal SIM=SA estimate of 912, showing the
coarse Monte Carlo sensitivity. The precision pilot uses seven fitted
libraries: four overlapping fits (seeds 0--3) and seed 0 in each other setting.
It uses 4000 inner calibration replicates, 1000 independent evaluation holds
and two independently generated million-point risk references A and B.

\begin{table}[!htbp]
\centering
\footnotesize
\setlength{\tabcolsep}{3pt}
\caption{Conditional-SA precision pilot: HPD library, $M=5$, $n=1000$, $\alpha=\delta=0.1$, seven frozen training fits, 4000 calibration holds and 1000 independent evaluation holds per fit. Slash-separated entries use independent million-observation risk references A/B; $D_3=\widehat k_{\rm SA}-913$. The last column gives conditional 90\% inner-bootstrap SA-index intervals for A and B (1000 resamples). $k_{\rm B}=920$.}
\label{tab:app-conditional-sa-pilot}

\begin{tabular}{@{}lccccc@{}}
\toprule
Setting & Seed & $\widehat k_{\rm SIM}$ A/B & $\widehat k_{\rm SA}$ A/B & $D_3$ A/B & SA 90\% A; B \\
\midrule
Separated & 0 & 918/919 & 913/913 & 0/0 & \topstack{[913,914]\\{}[913,914]} \\
Overlapping & 0 & 918/919 & 916/917 & 3/4 & \topstack{[916,917]\\{}[917,917]} \\
Overlapping & 1 & 918/918 & 915/915 & 2/2 & \topstack{[915,916]\\{}[915,915]} \\
Overlapping & 2 & 918/918 & 916/916 & 3/3 & \topstack{[916,916]\\{}[916,916]} \\
Overlapping & 3 & 918/918 & 916/916 & 3/3 & \topstack{[916,917]\\{}[916,917]} \\
Unimodal & 0 & 914/914 & 914/914 & 1/1 & \topstack{[914,914]\\{}[914,915]} \\
Misspecified & 0 & 918/918 & 914/914 & 1/1 & \topstack{[913,914]\\{}[914,915]} \\
\bottomrule
\end{tabular}
\end{table}

The point estimates in Table~\ref{tab:app-conditional-sa-pilot} agree
closely across the two references. The SA index exceeds the
single-candidate index 913 by 0--4 positions, with the largest excesses in
the overlapping fits. A separate precision analysis builds a joint
DKW/Clopper--Pearson envelope over the configured pilot jobs, budgets,
references, oracle events and indices, with total failure budget 0.05; its
minimum-index ranges are wider than the point bootstrap intervals. Raising
overlapping seed 0 to 10\,000 inner draws checks precision for that fit. With
seven outer fits, the pilot provides implementation and local precision
checks; population-wide component shares would require many more fits.

\subsection{Complete allocation grids and eventual-crossing summaries}
\label{app:exp-breakeven}

\begin{figure}[p]
\centering
\includegraphics[width=\linewidth]{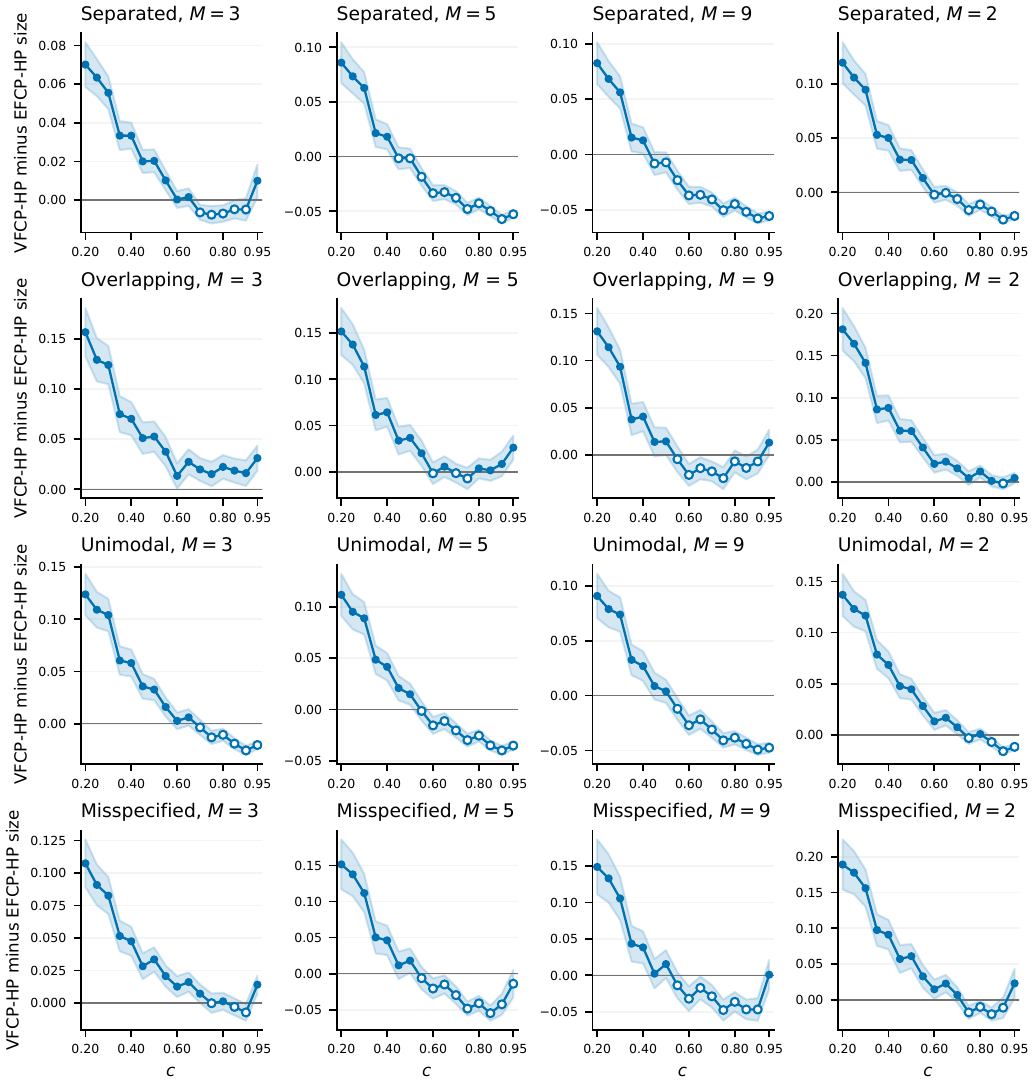}
\caption{Complete exploratory allocation contrasts at $n=1000$,
$\alpha=\delta=0.1$, 300 paired seeds per panel. Rows are the four
settings; columns are connected ($M=3$), HPD ($M=5$), tempered ($M=9$)
and two-candidate ($M=2$) libraries. Curves are VFCP-HP minus EFCP-HP
expected grid size; negative values favour decoupling, hollow markers
indicate negative point means, and shading is an analytic paired pointwise
95\% Student-t interval (299 degrees of freedom). Vertical scales differ.
All curves compare matched PAC procedures.}
\label{fig:app-exp-allocation-full}
\end{figure}

\begin{figure}[p]
\centering
\includegraphics[width=\linewidth]{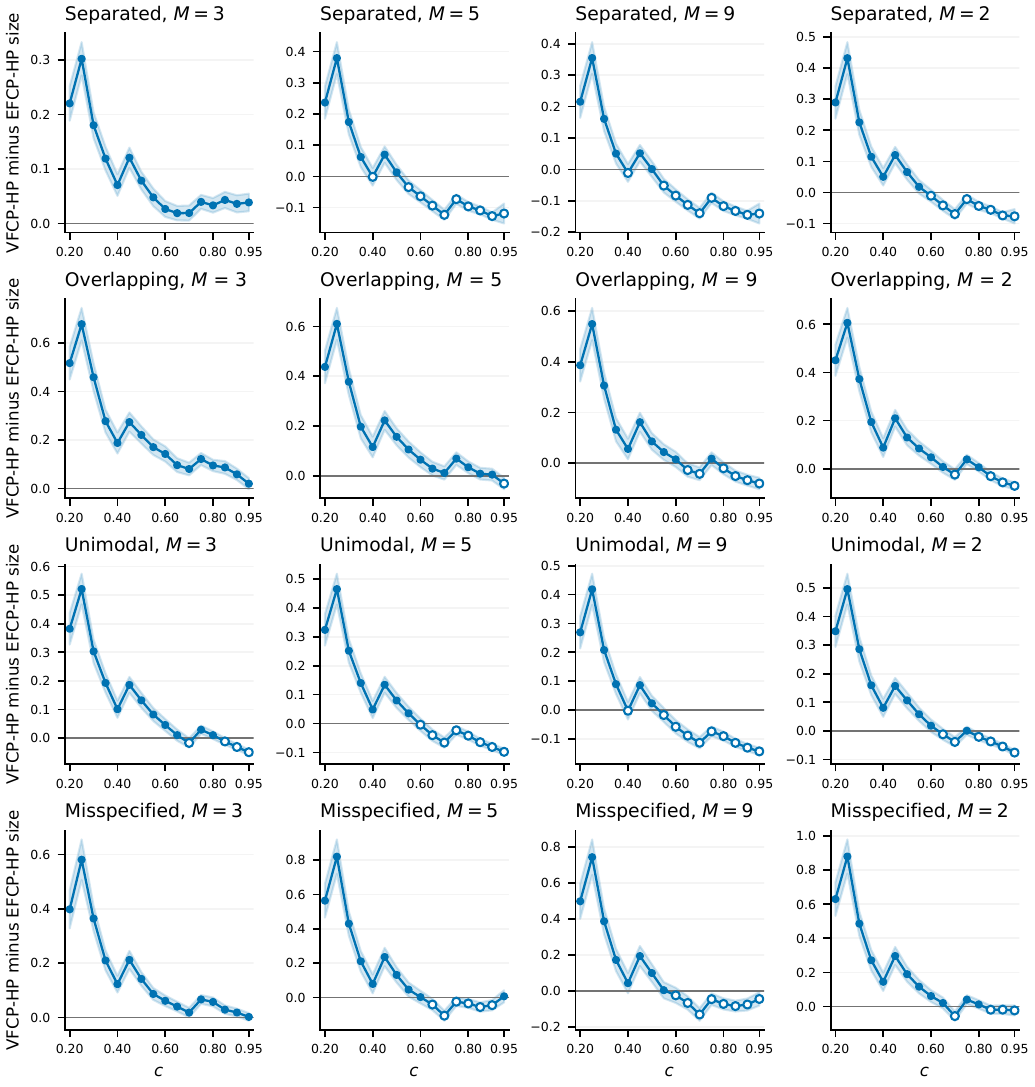}
\caption{Complete allocation contrasts at $n=200$, otherwise using the
same libraries, 300-seed pairing, 400-point size metric, matched PAC
methods and pointwise 95\% paired t-interval convention as
Figure~\ref{fig:app-exp-allocation-full}. Negative values favour VFCP-HP;
hollow markers denote negative point means. Vertical scales differ.}
\label{fig:exp-allocation-200}
\end{figure}

The primary finite-sample object is the empirical winning grid
\eqref{eq:exp-winning-grid}. Figures~\ref{fig:app-exp-allocation-full}
and \ref{fig:exp-allocation-200} show all four settings and four libraries,
and a negative point mean marks an exploratory favourable allocation.
Winning grids can contain gaps: overlapping $M=5,n=1000$ wins at
$c=0.60,0.70,0.75$ and loses at 0.65, and misspecified $M=9,n=1000$ wins at
0.55--0.90 and loses at 0.95. Small gaps can reflect sampling noise.
Table~\ref{tab:app-exp-winning-grid} gives the complete grids.

\begin{table}[!htbp]
\centering
\footnotesize
\setlength{\tabcolsep}{3pt}
\caption{Complete point-mean winning grids: VFCP-HP smaller than EFCP-HP, using 300 paired exploratory seeds, $\alpha=\delta=0.1$. Ranges list tested step-0.05 points; isolated points and gaps are retained.}
\label{tab:app-exp-winning-grid}

\begin{tabular}{@{}llp{3.6cm}p{3.6cm}@{}}
\toprule
Setting & Library & $n=200$ & $n=1000$ \\
\midrule
Separated & Connected & none & 0.70--0.90 \\
Separated & HPD & 0.40; 0.55--0.95 & 0.45--0.95 \\
Separated & Tempered & 0.40; 0.55--0.95 & 0.45--0.95 \\
Separated & Two-candidate & 0.60--0.95 & 0.60--0.95 \\
Overlapping & Connected & none & none \\
Overlapping & HPD & 0.95 & 0.60; 0.70--0.75 \\
Overlapping & Tempered & 0.65--0.70; 0.80--0.95 & 0.55--0.90 \\
Overlapping & Two-candidate & 0.70; 0.85--0.95 & 0.90 \\
Unimodal & Connected & 0.70; 0.85--0.95 & 0.70--0.95 \\
Unimodal & HPD & 0.60--0.95 & 0.55--0.95 \\
Unimodal & Tempered & 0.40; 0.55--0.95 & 0.55--0.95 \\
Unimodal & Two-candidate & 0.65--0.70; 0.80--0.95 & 0.75; 0.85--0.95 \\
Misspecified & Connected & none & 0.75; 0.85--0.90 \\
Misspecified & HPD & 0.65--0.90 & 0.55--0.95 \\
Misspecified & Tempered & 0.60--0.95 & 0.55--0.90 \\
Misspecified & Two-candidate & 0.70; 0.85--0.95 & 0.75--0.90 \\
\bottomrule
\end{tabular}
\end{table}

\paragraph{Eventual-grid-crossing summaries.}
Tables~\ref{tab:exp-breakeven} and \ref{tab:app-breakeven-200} complement
the winning grids with an \emph{eventual-grid-crossing} summary: the
interpolated start of the final run of negative contrasts that continues
through $c=0.95$. The summary is undefined when the last grid point is
non-negative; such cells can still have intermediate winning allocations.

The table reports the point-curve crossing, the conditional 90\%
interval among finite crossings in 2000 paired seed-bootstrap resamples,
and the probability $p_{\mathrm{none}}$ of a non-crossing bootstrap curve;
the interval and $p_{\mathrm{none}}$ are read together. The columns
$c^\ast$ and $m^\ast(n)/n$ give the asymptotic and exact calibration
references of \eqref{eq:th-cstar} and Definition~\ref{def:th-breakeven};
the exact reference enumerates integer calibration sizes.

\begin{table}[!htbp]
\centering
\footnotesize
\setlength{\tabcolsep}{3pt}
\caption{Eventual-grid-crossing diagnostics at $n=1000$ (300 exploratory seeds, $\alpha=\delta=0.1$). $c^\ast$ and $m^\ast/n$ are calibration references. Empirical entries give the point crossing and conditional 90\% bootstrap interval among finite crossings; $p_{\rm none}$ is the non-crossing mass from 2000 resamples. ``None'' means the point curve loses at the last tested allocation. Pred. is the plug-in crossing. The last column is the empirical point summary versus the population-informed SIM benchmark.}
\label{tab:exp-breakeven}
\label{tab:app-exp-breakeven-full}
\begin{tabular}{@{}llcccccc@{}}
\toprule
Setting & Library & $c^\ast$ & $m^\ast/n$ & Empirical [90\%] & Pred. & $p_{\rm none}$ & vs EFCP-SIM \\
\midrule
Separated & Connected & 0.488 & 0.555 & none & -- & 0.995 & -- \\
Separated & HPD & 0.389 & 0.446 & \topstack{$0.446$\\$[0.425,0.517]$} & 0.435 & 0.000 & 0.548 \\
Separated & Tempered & 0.314 & 0.368 & \topstack{$0.430$\\$[0.407,0.501]$} & 0.431 & 0.000 & 0.573 \\
Separated & Two-candidate & 0.607 & 0.707 & \topstack{$0.593$\\$[0.573,0.688]$} & 0.669 & 0.000 & 0.656 \\
Overlapping & Connected & 0.488 & 0.555 & none & -- & 1.000 & -- \\
Overlapping & HPD & 0.389 & 0.446 & none & -- & 1.000 & -- \\
Overlapping & Tempered & 0.314 & 0.368 & none & -- & 0.970 & -- \\
Overlapping & Two-candidate & 0.607 & 0.707 & none & -- & 0.928 & -- \\
Unimodal & Connected & 0.488 & 0.555 & \topstack{$0.682$\\$[0.590,0.712]$} & 0.674 & 0.000 & -- \\
Unimodal & HPD & 0.389 & 0.446 & \topstack{$0.546$\\$[0.522,0.571]$} & 0.543 & 0.000 & -- \\
Unimodal & Tempered & 0.314 & 0.368 & \topstack{$0.512$\\$[0.449,0.538]$} & 0.510 & 0.000 & -- \\
Unimodal & Two-candidate & 0.607 & 0.707 & \topstack{$0.805$\\$[0.711,0.829]$} & 0.796 & 0.000 & -- \\
Misspecified & Connected & 0.488 & 0.555 & none & -- & 1.000 & -- \\
Misspecified & HPD & 0.389 & 0.446 & \topstack{$0.537$\\$[0.510,0.572]$} & 0.521 & 0.087 & -- \\
Misspecified & Tempered & 0.314 & 0.368 & none & -- & 0.521 & -- \\
Misspecified & Two-candidate & 0.607 & 0.707 & none & -- & 0.994 & -- \\
\bottomrule
\end{tabular}
\end{table}
\begin{table}[!htbp]
\centering
\footnotesize
\setlength{\tabcolsep}{3pt}
\caption{Eventual-grid-crossing diagnostics at $n=200$ (300 exploratory seeds, $\alpha=\delta=0.1$). $c^\ast$ and $m^\ast/n$ are calibration references. Empirical entries give the point crossing and conditional 90\% bootstrap interval among finite crossings; $p_{\rm none}$ is the non-crossing mass from 2000 resamples. ``None'' means the point curve loses at the last tested allocation. Pred. is the plug-in crossing. The last column is the empirical point summary versus the population-informed SIM benchmark.}
\label{tab:app-breakeven-200}

\begin{tabular}{@{}llcccccc@{}}
\toprule
Setting & Library & $c^\ast$ & $m^\ast/n$ & Empirical [90\%] & Pred. & $p_{\rm none}$ & vs EFCP-SIM \\
\midrule
Separated & Connected & 0.488 & 0.700 & none & -- & 1.000 & -- \\
Separated & HPD & 0.389 & 0.520 & \topstack{$0.513$\\$[0.494,0.532]$} & 0.570 & 0.000 & 0.556 \\
Separated & Tempered & 0.314 & 0.390 & \topstack{$0.501$\\$[0.480,0.519]$} & 0.513 & 0.000 & 0.575 \\
Separated & Two-candidate & 0.607 & 0.700 & \topstack{$0.581$\\$[0.550,0.608]$} & 0.632 & 0.000 & 0.767 \\
Overlapping & Connected & 0.488 & 0.700 & none & -- & 0.943 & -- \\
Overlapping & HPD & 0.389 & 0.520 & \topstack{$0.907$\\$[0.837,0.928]$} & -- & 0.002 & -- \\
Overlapping & Tempered & 0.314 & 0.390 & \topstack{$0.773$\\$[0.606,0.800]$} & -- & 0.000 & -- \\
Overlapping & Two-candidate & 0.607 & 0.700 & \topstack{$0.808$\\$[0.787,0.827]$} & 0.932 & 0.000 & -- \\
Unimodal & Connected & 0.488 & 0.700 & \topstack{$0.822$\\$[0.795,0.844]$} & 0.872 & 0.000 & -- \\
Unimodal & HPD & 0.389 & 0.520 & \topstack{$0.595$\\$[0.574,0.618]$} & 0.691 & 0.000 & -- \\
Unimodal & Tempered & 0.314 & 0.390 & \topstack{$0.528$\\$[0.502,0.554]$} & 0.572 & 0.000 & -- \\
Unimodal & Two-candidate & 0.607 & 0.700 & \topstack{$0.751$\\$[0.602,0.778]$} & 0.752 & 0.000 & 0.911 \\
Misspecified & Connected & 0.488 & 0.700 & none & -- & 0.616 & -- \\
Misspecified & HPD & 0.389 & 0.520 & none & -- & 0.673 & -- \\
Misspecified & Tempered & 0.314 & 0.390 & \topstack{$0.557$\\$[0.532,0.609]$} & -- & 0.004 & -- \\
Misspecified & Two-candidate & 0.607 & 0.700 & \topstack{$0.819$\\$[0.786,0.904]$} & -- & 0.051 & -- \\
\bottomrule
\end{tabular}
\end{table}

At $n=1000$, the misspecified tempered cell has no point crossing
($p_{\mathrm{none}}\simeq0.521$) and still has intermediate winning
allocations. In the separated two-candidate cell, the empirical summary is
about 0.59 and the exact calibration reference is 0.707: selection moves the
crossing away from the calibration reference. Discrete index ratios can also
be non-monotone in the integer allocation.

\subsection{Plug-in theory: agreement and finite-sample limitations}
\label{app:exp-theory}

For each fitted library, population-reference samples estimate candidate oracle
values, central-difference slopes at risks $\alpha\pm0.01$, and the joint
covariance of coverage indicators and set-size estimates. The
Gaussian plug-in calculation evaluates Theorem~\ref{thm:th-local} using
finite-sample order-statistic shifts, a positive-semidefinite covariance
projection and simulated Gaussian vectors on an allocation grid of step
0.01. Observed comparisons use the coarse experimental grid, with
interpolation only for the crossing summary.

\begin{table}[!htbp]
\centering
\footnotesize
\setlength{\tabcolsep}{3pt}
\caption{Accuracy diagnostics for the first-order plug-in predictions. The 32 cells are four settings $\times$ four libraries $\times$ two budgets, with 300 fits per cell. Underprediction is observed minus predicted within-library excess. Crossing statistics use the eventual-grid definition and conditional 90\% intervals.}
\label{tab:app-exp-prediction}

\begin{tabular}{@{}lc@{}}
\toprule
Diagnostic & Value \\
\midrule
EFCP-HP violation correlation / MAE (32 cells) & 0.866 / 0.00973 \\
EFCP-SIM violation correlation / MAE (32 cells) & 0.916 / 0.01008 \\
EFCP-HP excess correlation / mean underprediction (32 cells) & 0.992 / 0.05556 \\
Crossing existence: agreement at $n=1000$; $n=200$ & 16/16; 12/16 \\
Predicted crossing in conditional interval, jointly finite & 8/8 at $n=1000$; 2/8 at $n=200$ \\
\bottomrule
\end{tabular}
\end{table}

Table~\ref{tab:app-exp-prediction} separates crossing-existence agreement,
location accuracy and excess accuracy. Coupled excess predictions correlate
highly with observations and sit about 0.05556 below them on average. At
$n=200$, two of eight jointly finite crossing predictions lie in the
conditional crossing interval, with a mean prediction-minus-observation gap
of about 0.0542. Accuracy therefore improves with the budget. The $W=0$
necessity condition applies to exact size selectors.

\subsection{Sample-size sensitivity of the plug-in approximation}
\label{app:exp-e5}

The analysis compares $n\in\{200,500,1000,2000\}$ using the corresponding
theory inputs, deployments and SIM indices for each setting and sample size.
The $n=200,1000$ and $n=500,2000$ configurations use separate training-fit
families.

\begin{table}[!htbp]
\centering
\footnotesize
\setlength{\tabcolsep}{3pt}
\caption{HPD sample-size sweep ($M=5$, $\alpha=\delta=0.1$, 300 seeds per setting/size). Empirical and plug-in values are eventual-grid-crossing summaries. Dashes mark an undefined crossing or error. Violation MAE averages the EFCP-HP and EFCP-SIM errors. Each size uses its corresponding run inputs.}
\label{tab:app-exp-e5-corrected}

\begin{tabular}{@{}lccccc@{}}
\toprule
Setting & $n$ & Empirical & Plug-in & Absolute error & Violation MAE \\
\midrule
Separated & 200 & 0.5135 & 0.5703 & 0.05681 & 0.01403 \\
Separated & 500 & 0.5217 & 0.5120 & 0.00970 & 0.00561 \\
Separated & 1000 & 0.4460 & 0.4353 & 0.01074 & 0.00892 \\
Separated & 2000 & 0.4266 & 0.4193 & 0.00736 & 0.00325 \\
Overlapping & 200 & 0.9065 & -- & -- & 0.00460 \\
Overlapping & 500 & -- & -- & -- & 0.03632 \\
Overlapping & 1000 & -- & -- & -- & 0.00914 \\
Overlapping & 2000 & -- & -- & -- & 0.00617 \\
Unimodal & 200 & 0.5949 & 0.6909 & 0.09595 & 0.00707 \\
Unimodal & 500 & 0.6296 & 0.6211 & 0.00851 & 0.01432 \\
Unimodal & 1000 & 0.5458 & 0.5425 & 0.00330 & 0.01519 \\
Unimodal & 2000 & 0.5348 & 0.5456 & 0.01081 & 0.00921 \\
Misspecified & 200 & -- & -- & -- & 0.02104 \\
Misspecified & 500 & -- & -- & -- & 0.01054 \\
Misspecified & 1000 & 0.5374 & 0.5208 & 0.01663 & 0.00311 \\
Misspecified & 2000 & 0.4231 & 0.4780 & 0.05489 & 0.00999 \\
\bottomrule
\end{tabular}
\end{table}

\begin{figure}[!htbp]
\centering
\includegraphics[width=\linewidth]{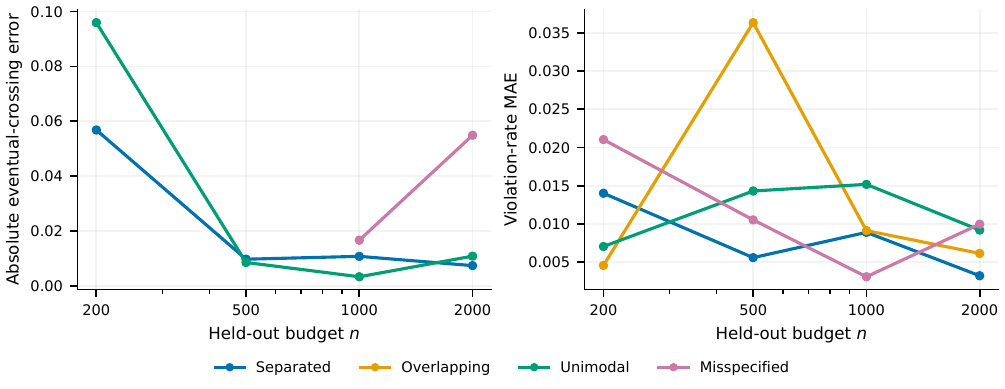}
\caption{HPD-library ($M=5$, $\alpha=\delta=0.1$) sample-size
analysis, using 300 seeds per setting and the corresponding
per-run inputs at $n=200,500,1000,2000$. Left: absolute error between
empirical and plug-in eventual-grid-crossing summaries; missing points mean
one or both summaries are undefined, as for the overlapping setting at every size. Right:
mean absolute error of EFCP-HP and EFCP-SIM violation-rate predictions.
Lines connect descriptive estimates across separately fitted families.}
\label{fig:exp-e5}
\end{figure}

Separated crossing errors fall from 0.05681 at $n=200$ to 0.00736 at
$n=2000$, with a small increase between $n=500$ and $n=1000$. Unimodal
error rises from 0.00330 at $n=1000$ to 0.01081 at $n=2000$, misspecified
error rises from 0.01663 to 0.05489, and overlapping-setting errors are undefined.
Approximation accuracy thus depends on both setting and budget and varies
non-monotonically.

\subsection{Exploratory sensitivity to $\alpha$ and $\delta$}
\label{app:exp-alpha-delta}
\label{app:alpha-delta-exploratory}

All matched comparisons above fix $\alpha=\delta=0.1$. This subsection
varies one level at a time, holding the other at $0.1$. The asymptotic
calibration reference $c^\ast$ in \eqref{eq:th-cstar} depends on $\delta$
and $M$ and is constant in $\alpha$. The sweep asks whether the empirical
deployment comparison moves as that reference predicts. It is exploratory
and reuses seeds 0--299 and the 400-point finite-reference protocol.

\paragraph{Scope.}
The sweep uses the HPD library ($M=5$), $n=1000$, training size 300, the
four synthetic settings, seeds 0--299 and allocations
$c\in\mathcal G=\{0.20,0.25,\ldots,0.95\}$. It covers five
configurations,
\[
(\alpha,\delta)\in\{(0.05,0.10),\,(0.10,0.10),\,(0.20,0.10),\,(0.10,0.05),\,(0.10,0.20)\},
\]
with the baseline $(0.10,0.10)$ shared by both sweeps. Only EFCP-HP and
VFCP-HP are run; SIM/SA benchmarks, plug-in predictions, $n=200$, numerical
replay and 700-seed validation are outside this sweep. The sweep comprises
102\,000 deployed outcomes.

\paragraph{What is fixed and what is recomputed.}
Within a seed, the fitted model, the labelled held-out data, the 2000
size-reference covariates and the 20\,000 labelled risk-reference
observations are shared across all five configurations. Every
configuration recomputes the complete deployed procedure:
$\alpha$-specific indices and thresholds, coupled selection, VFCP tuning
selection and final matched calibration. VFCP tuning depends on $\alpha$
and is constant in $\delta$, so its selected identity is common across the
$\delta$ sweep; this invariance was verified for every seed and allocation.
A risk-reference observation counts as a violation when the integer number
of reference errors strictly exceeds $\alpha\times20\,000$, which avoids
floating-point misclassification at the boundary.

\paragraph{Calibration references and budget preflight.}
Table~\ref{tab:app-ad-references} gives $c^\ast$ and the exact
finite-sample reference $m^\ast(n)/n$ of
Definition~\ref{def:th-breakeven} for each configuration. The exact
reference varies slightly with $\alpha$ because the binomial indices are
discrete. All $n=1000$ cells return finite matched thresholds, with no
infinite-threshold rows or full-set fallbacks. The preflight also explains
the omission of $n=200$: at $\alpha=0.05$, $\delta=0.1$ and $c=0.20$, final
calibration would have 40 observations, below the single-candidate minimum
budget $m_0(0.05,0.1)=\lceil\log 0.1/\log 0.95\rceil=45$, and the full-set
fallback would be invoked.

\begin{table}[!htbp]
\centering
\footnotesize
\setlength{\tabcolsep}{4pt}
\caption{Calibration references for the $\alpha/\delta$ sweep ($M=5$,
$n=1000$). $c^\ast$ is the asymptotic reference \eqref{eq:th-cstar};
$m^\ast/n$ is the exact reference of Definition~\ref{def:th-breakeven},
computed by enumeration over integer calibration sizes. Both compare
calibration penalties for a fixed candidate.}
\label{tab:app-ad-references}
\label{tab:alpha-delta-calibration}
\begin{tabular}{@{}cccc@{}}
\toprule
$\alpha$ & $\delta$ & $c^\ast$ & $m^\ast/n$ \\
\midrule
0.05 & 0.10 & 0.389 & 0.446 \\
0.10 & 0.10 & 0.389 & 0.446 \\
0.20 & 0.10 & 0.389 & 0.420 \\
0.10 & 0.05 & 0.500 & 0.571 \\
0.10 & 0.20 & 0.231 & 0.310 \\
\bottomrule
\end{tabular}
\end{table}

\paragraph{Summaries and uncertainty.}
The primary object is again the full paired curve of VFCP-HP minus EFCP-HP
mean deployed size, with pointwise paired 95\% Student-$t$ intervals
(Figures~\ref{fig:app-ad-alpha} and \ref{fig:app-ad-delta}). The secondary
summary is the eventual-grid crossing of
Appendix~\ref{app:exp-breakeven}. Uncertainty for crossings and for
paired crossing changes uses 2000 seed-bootstrap resamples, with the same
resampling indices for all five configurations within a setting. Crossing
intervals are 90\% intervals conditional on a finite bootstrap crossing,
and change intervals condition on both configurations having one. We
report the corresponding finite fraction wherever it is below one.

\begin{table}[!htbp]
\centering
\footnotesize
\setlength{\tabcolsep}{4pt}
\caption{Eventual-grid crossings across the $\alpha/\delta$ sweep ($M=5$,
$n=1000$, 300 exploratory seeds). Each entry gives the point crossing and
the 90\% paired-bootstrap interval conditional on a finite crossing (2000
resamples). The finite-crossing fraction is shown in parentheses after the point
crossing when it is below one. ``None'' means that the mean curve is non-negative at
$c=0.95$. The baseline row uses the recomputed baseline and the sweep's
common bootstrap indices; its point crossings agree with
Table~\ref{tab:exp-breakeven}, and its intervals and finite fractions can
differ slightly.}
\label{tab:app-ad-crossings}
\label{tab:alpha-delta-crossings}
\begin{tabular}{@{}cccccc@{}}
\toprule
$\alpha$ & $\delta$ & Separated & Overlapping & Unimodal & Misspecified \\
\midrule
0.05 & 0.10 & \topstack{$0.392$\\$[0.382,0.409]$} & none & \topstack{$0.550$\\$[0.437,0.597]$} & \topstack{$0.496\ (0.939)$\\$[0.398,0.664]$} \\
\addlinespace[4pt]
0.10 & 0.10 & \topstack{$0.446$\\$[0.425,0.516]$} & none & \topstack{$0.546$\\$[0.522,0.570]$} & \topstack{$0.537\ (0.925)$\\$[0.510,0.573]$} \\
\addlinespace[4pt]
0.20 & 0.10 & \topstack{$0.463$\\$[0.395,0.481]$} & none & \topstack{$0.495$\\$[0.473,0.556]$} & \topstack{$0.483$\\$[0.445,0.545]$} \\
\addlinespace[4pt]
0.10 & 0.05 & \topstack{$0.546$\\$[0.529,0.602]$} & none & \topstack{$0.642$\\$[0.622,0.719]$} & \topstack{$0.708\ (0.626)$\\$[0.631,0.901]$} \\
\addlinespace[4pt]
0.10 & 0.20 & \topstack{$0.294$\\$[0.274,0.370]$} & none & \topstack{$0.398$\\$[0.370,0.433]$} & \topstack{$0.366\ (0.992)$\\$[0.276,0.397]$} \\
\bottomrule
\end{tabular}
\end{table}

\paragraph{The $\delta$ sweep.}
Increasing $\delta$ moves the empirical crossing to smaller allocation
fractions in the separated, unimodal and misspecified settings, as the
reference $c^\ast$ predicts. In the separated setting the shifts are also
close in magnitude to the shifts in $c^\ast$
(Table~\ref{tab:app-ad-delta-shifts}); in the misspecified setting they are
larger, reflecting selection effects that $c^\ast$ omits. Every unimodal
bootstrap crossing is finite. In the misspecified setting at $\delta=0.05$,
62.6\% of resamples have a finite crossing, and its conditional interval
$[0.631,0.901]$ describes that share of the bootstrap mass. The overlapping
setting has no eventual-grid crossing in any configuration and has
intermediate winning allocations in four of the five. At $\delta=0.05$
every grid point has a positive mean difference. At $\delta=0.10$ and
$0.20$, intermediate allocations win and the final allocation loses; at
$\delta=0.20$ only 2.7\% of resamples have a finite crossing.

\begin{table}[!htbp]
\centering
\footnotesize
\setlength{\tabcolsep}{4pt}
\caption{Paired changes in the eventual-grid crossing relative to
$\delta=0.10$ ($\alpha=0.10$), with conditional 90\% paired-bootstrap
intervals, compared with the corresponding change in the calibration
reference $c^\ast$. Joint-finite fractions below one are shown in
parentheses after the interval.}
\label{tab:app-ad-delta-shifts}
\begin{tabular}{@{}lcc@{}}
\toprule
Setting & $\delta=0.05$ minus $\delta=0.10$ & $\delta=0.20$ minus $\delta=0.10$ \\
\midrule
Separated & $+0.100\ [0.043,0.117]$ & $-0.152\ [-0.217,-0.088]$ \\
Unimodal & $+0.097\ [0.085,0.169]$ & $-0.148\ [-0.170,-0.122]$ \\
Misspecified & $+0.170\ [0.103,0.264]\ (0.626)$ & $-0.171\ [-0.252,-0.149]\ (0.925)$ \\
Overlapping & undefined & undefined \\
\midrule
Change in $c^\ast$ & $+0.111$ & $-0.158$ \\
\bottomrule
\end{tabular}
\end{table}

\paragraph{The $\alpha$ sweep.}
The deployed crossing moves with $\alpha$ under this protocol. In the
separated setting it moves from 0.392 to 0.446 to 0.463 as $\alpha$
increases from 0.05 to 0.10 to 0.20. The change from $\alpha=0.10$ to
$0.05$ is $-0.054$ $[-0.122,-0.034]$, with all resamples jointly finite;
the change from $0.10$ to $0.20$ is $+0.017$ $[-0.051,0.033]$, within
noise. In the unimodal setting, the change from $0.10$ to $0.20$ is
$-0.051$ $[-0.071,-0.003]$. In the misspecified setting it is $-0.055$
$[-0.092,-0.003]$, with joint-finite fraction 0.925; the change from
$0.10$ to $0.05$ has a broad interval and joint-finite fraction 0.869,
reflecting finite-crossing fractions of 0.939 at $\alpha=0.05$ and 0.925
at the baseline. The overlapping setting has no eventual-grid crossing at any
$\alpha$; its point-mean winning grids are $0.70$--$0.80$,
$\{0.60,0.70,0.75\}$ and $0.50$--$0.90$ at $\alpha=0.05$, $0.10$ and
$0.20$.

\paragraph{The $\alpha$ sweep lies in the local regime.}
The asymptotic reference $c^\ast$ governs deployment to first order when
one candidate has local gap $h_\phi=0$ and every other candidate has
$h_\phi=+\infty$, the separated-candidate corollary of
Theorem~\ref{thm:th-local}. The separated setting has well-separated
\emph{mixture components} and nearly tied \emph{candidates}: its two HPD
candidates are close in oracle size (Table~\ref{tab:app-exp-candidates}).
Across $\alpha=0.05,0.10,0.20$, the median gap between the best and
second-best oracle sizes is 0.0088, 0.0089 and 0.0085. Dividing each
per-fit gap by the estimated local scale
$\lambda_{\rm best}\sqrt{\alpha(1-\alpha)/n}$ gives median ratios of
0.090, 0.120 and 0.146, and all 300 gaps lie below that scale at every
$\alpha$. EFCP-HP selects the estimated best-oracle candidate in 73.0\%,
75.7\% and 84.0\% of fits. In this local regime, Theorem~\ref{thm:th-local}
lets $\alpha$ enter the deployed comparison through the candidates' slopes
and coverage covariances, and the exact indices add finite-sample effects
(Table~\ref{tab:app-ad-references}). The $\alpha$-dependence of the
crossing is therefore what the local theory predicts. A direct test of the
separated-candidate corollary requires a library with a single, verified
separated optimum.

\begin{figure}[!htbp]
\centering
\includegraphics[width=\linewidth]{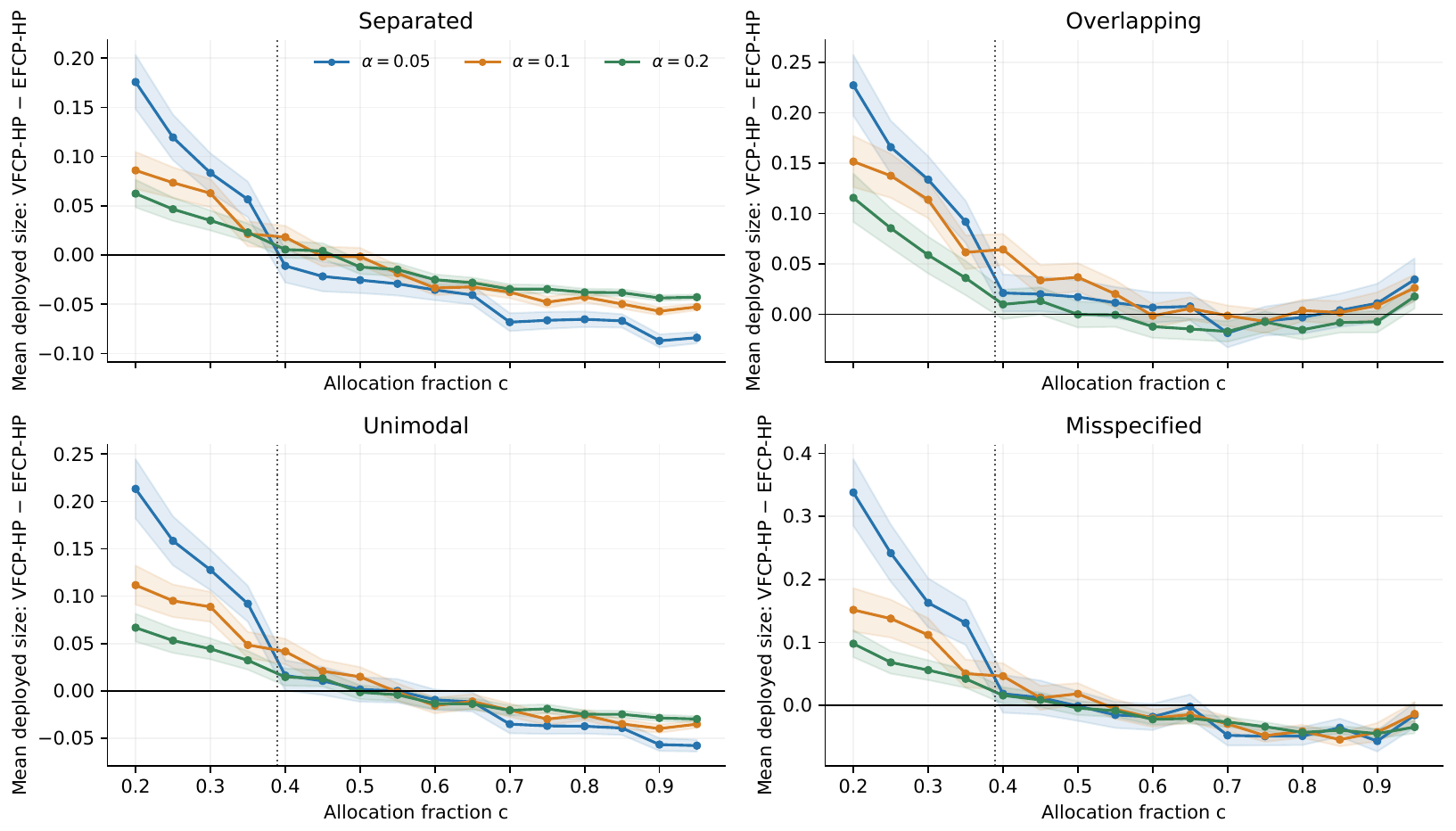}
\caption{Exploratory $\alpha$ sweep at $\delta=0.1$ ($M=5$, $n=1000$, 300
paired seeds, 400-point size protocol). Curves are VFCP-HP minus EFCP-HP
mean deployed size for $\alpha=0.05,0.10,0.20$. Negative values favour
decoupling. Shading is a pointwise paired 95\% Student-$t$ interval.}
\label{fig:app-ad-alpha}
\end{figure}

\begin{figure}[!htbp]
\centering
\includegraphics[width=\linewidth]{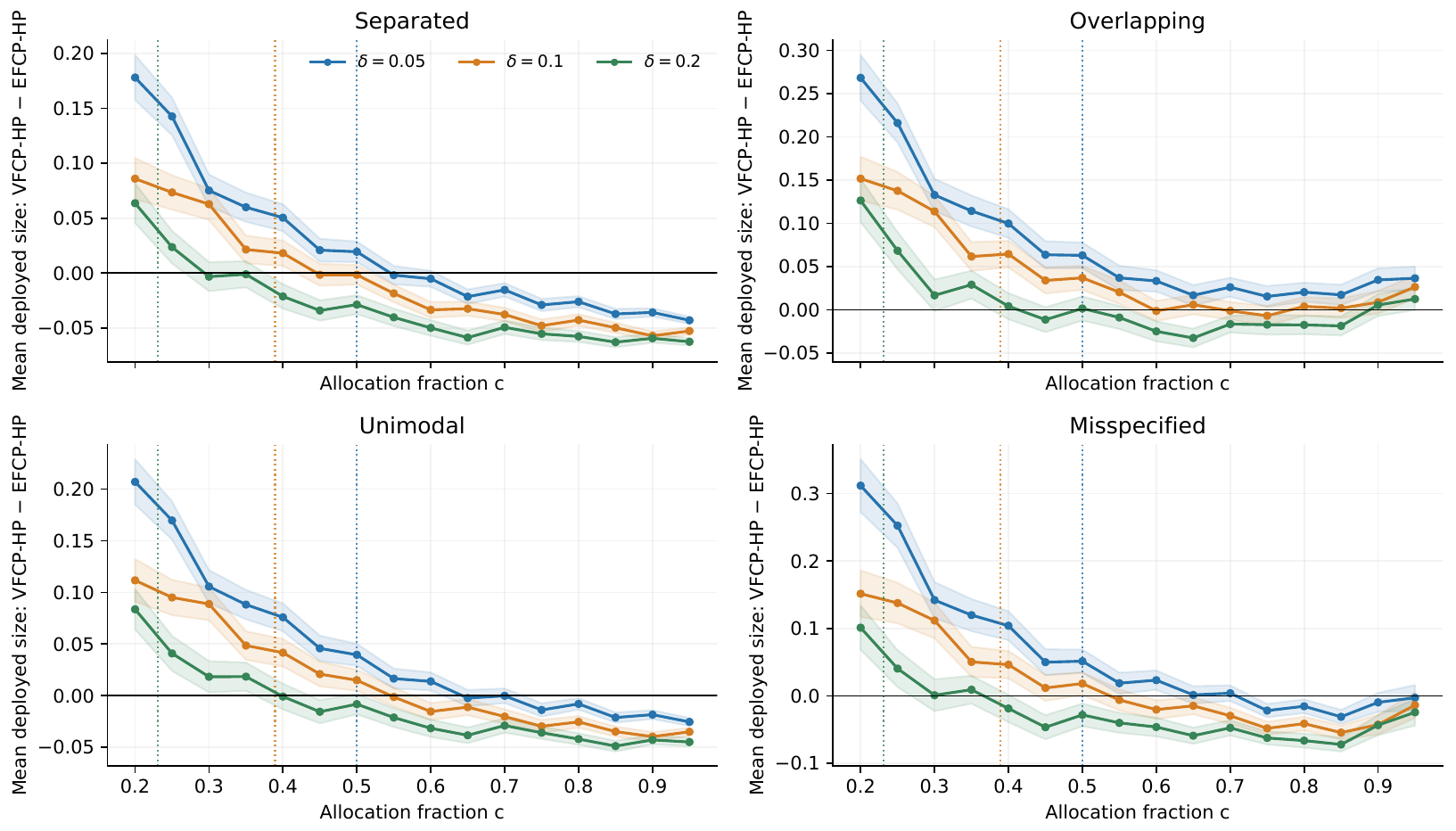}
\caption{Exploratory $\delta$ sweep at $\alpha=0.1$, otherwise as in
Figure~\ref{fig:app-ad-alpha}. Curves are VFCP-HP minus EFCP-HP mean
deployed size for $\delta=0.05,0.10,0.20$.}
\label{fig:app-ad-delta}
\end{figure}

\begin{figure}[!htbp]
\centering
\includegraphics[width=\linewidth]{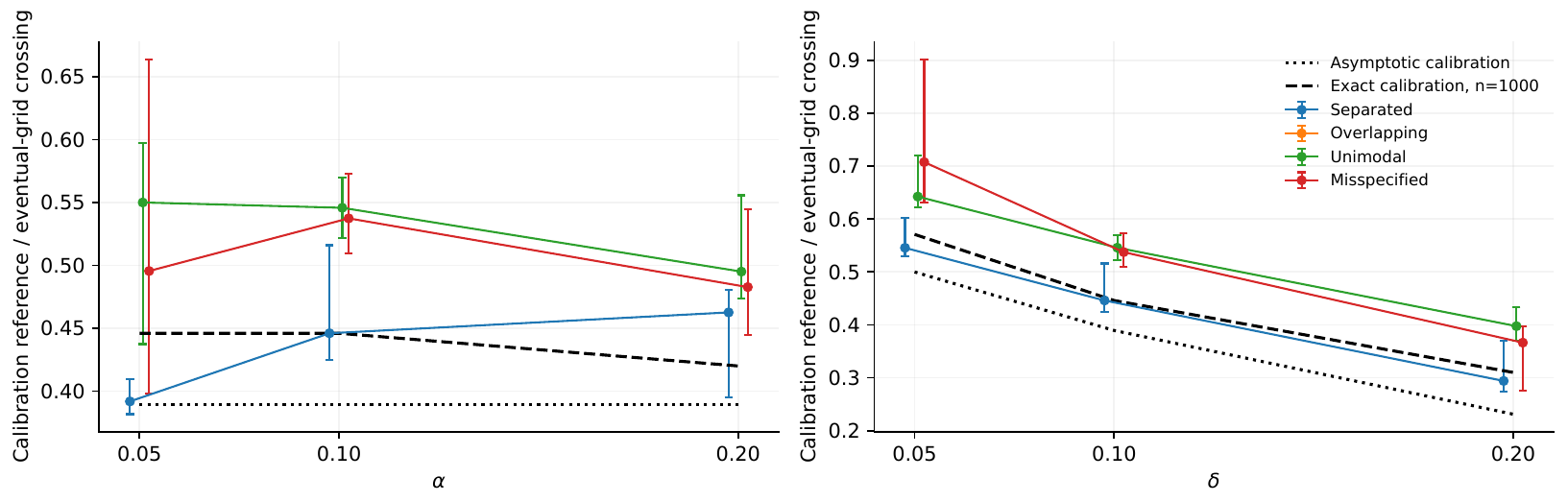}
\caption{Calibration references ($c^\ast$ and $m^\ast/n$) versus empirical
eventual-grid crossings across the five $\alpha/\delta$ configurations.
Crossing intervals are conditional on a finite bootstrap crossing.
Configurations without a point crossing are omitted.}
\label{fig:app-ad-calibration}
\end{figure}

\paragraph{Reproduction of the baseline.}
The baseline configuration was recomputed from saved and reconstructed
fits. For 36 fits the fitted parameters were restored from saved files; the
remaining fits were reconstructed deterministically from the recorded seed
and frozen with data hashes. Across the 20\,400 baseline deployed rows,
20\,395 selected candidate identities match the earlier study. Four of the
five differences are between the density-level and mass-normalised scores
and one is between the residual and mass-normalised scores; in the first
case the two tuning sizes differ by $6.3\times10^{-5}$. The earlier per-fit
score arrays are unavailable, so these five differences remain unexplained.
All same-identity sizes reproduce, all 6000 baseline candidate oracle sizes
agree within $10^{-9}$, the largest single deployed-size discrepancy is
0.125 and the largest change in a 300-seed mean curve is
$4.2\times10^{-4}$. All four baseline winning grids and eventual-grid
crossings are unchanged, and bootstrap distributions use the recomputed
baseline. The audit criterion was amended before outcomes were examined:
mismatches are recorded, reselected outcomes are retained and
same-identity outcomes must reproduce. The selection and calibration rules
are those of the original study.

\paragraph{Summary.}
The sweep supports two statements. First, in the three settings with
eventual crossings, increasing $\delta$ moves the crossing to smaller
allocation fractions, and in the separated setting the shift is close to the
shift in the calibration reference. Second, candidate competition and
allocation affect deployed efficiency beyond the calibration index, most
clearly in the overlapping setting, whose winning grids contain gaps.

\subsection{Empirical validity and native guarantees}
\label{app:exp-validity}

Table~\ref{tab:app-violation} reports exploratory empirical violation
rates for EFCP-HP and EFCP-SIM, their plug-in predictions, and the mean VFCP-HP
violation rate across allocations. The VFCP-HP mean is descriptive, since
allocations share training and held-out data. Principal validation rates
with Clopper--Pearson intervals use the independent 700-seed cohort in
Table~\ref{tab:exp-e3}. In that cohort, mean estimated miscoverage is
0.0810--0.0836 for EFCP-HP and 0.0868--0.0873 for VFCP-HP.

\begin{table}[!htbp]
\centering
\footnotesize
\setlength{\tabcolsep}{3pt}
\caption{Complete exploratory violation diagnostics at $n=200$  ($\alpha=\delta=0.1$; 300 seeds per setting/library/budget). Empirical EFCP-HP/EFCP-SIM rates carry analytic two-sided 95\% Clopper--Pearson intervals for the counted risk-exceedance labels; predictions are plug-in values. The VF column averages rates over the allocation grid.}
\label{tab:app-violation}

\begin{tabular}{@{}rllccccc@{}}
\toprule
$n$ & Setting & Library & EFCP-HP [95\%] & Pred. & EFCP-SIM [95\%] & Pred. & VFCP-HP mean \\
\midrule
200 & Separated & Connected & \topstack{$0.067$\\$[0.041,0.101]$} & 0.065 & \topstack{$0.067$\\$[0.041,0.101]$} & 0.065 & 0.077 \\
200 & Separated & HPD & \topstack{$0.017$\\$[0.005,0.038]$} & 0.032 & \topstack{$0.033$\\$[0.016,0.060]$} & 0.045 & 0.079 \\
200 & Separated & Tempered & \topstack{$0.010$\\$[0.002,0.029]$} & 0.028 & \topstack{$0.033$\\$[0.016,0.060]$} & 0.050 & 0.071 \\
200 & Separated & Two-candidate & \topstack{$0.037$\\$[0.018,0.065]$} & 0.048 & \topstack{$0.050$\\$[0.028,0.081]$} & 0.062 & 0.079 \\
200 & Overlapping & Connected & \topstack{$0.110$\\$[0.077,0.151]$} & 0.087 & \topstack{$0.110$\\$[0.077,0.151]$} & 0.087 & 0.084 \\
200 & Overlapping & HPD & \topstack{$0.070$\\$[0.044,0.105]$} & 0.069 & \topstack{$0.110$\\$[0.077,0.151]$} & 0.101 & 0.086 \\
200 & Overlapping & Tempered & \topstack{$0.033$\\$[0.016,0.060]$} & 0.050 & \topstack{$0.093$\\$[0.063,0.132]$} & 0.088 & 0.086 \\
200 & Overlapping & Two-candidate & \topstack{$0.077$\\$[0.049,0.113]$} & 0.071 & \topstack{$0.113$\\$[0.080,0.155]$} & 0.110 & 0.097 \\
200 & Unimodal & Connected & \topstack{$0.063$\\$[0.039,0.097]$} & 0.071 & \topstack{$0.100$\\$[0.068,0.140]$} & 0.109 & 0.080 \\
200 & Unimodal & HPD & \topstack{$0.047$\\$[0.026,0.077]$} & 0.047 & \topstack{$0.097$\\$[0.066,0.136]$} & 0.111 & 0.079 \\
200 & Unimodal & Tempered & \topstack{$0.040$\\$[0.021,0.069]$} & 0.034 & \topstack{$0.097$\\$[0.066,0.136]$} & 0.107 & 0.077 \\
200 & Unimodal & Two-candidate & \topstack{$0.060$\\$[0.036,0.093]$} & 0.059 & \topstack{$0.090$\\$[0.060,0.128]$} & 0.097 & 0.079 \\
200 & Misspecified & Connected & \topstack{$0.083$\\$[0.055,0.121]$} & 0.075 & \topstack{$0.097$\\$[0.066,0.136]$} & 0.090 & 0.087 \\
200 & Misspecified & HPD & \topstack{$0.017$\\$[0.005,0.038]$} & 0.039 & \topstack{$0.040$\\$[0.021,0.069]$} & 0.060 & 0.071 \\
200 & Misspecified & Tempered & \topstack{$0.020$\\$[0.007,0.043]$} & 0.030 & \topstack{$0.030$\\$[0.014,0.056]$} & 0.050 & 0.071 \\
200 & Misspecified & Two-candidate & \topstack{$0.017$\\$[0.005,0.038]$} & 0.050 & \topstack{$0.033$\\$[0.016,0.060]$} & 0.065 & 0.061 \\
\bottomrule
\end{tabular}
\end{table}
\begin{table}[!htbp]
\centering
\footnotesize
\setlength{\tabcolsep}{3pt}
\caption{Complete exploratory violation diagnostics at $n=1000$  ($\alpha=\delta=0.1$; 300 seeds per setting/library/budget). Empirical EFCP-HP/EFCP-SIM rates carry analytic two-sided 95\% Clopper--Pearson intervals for the counted risk-exceedance labels; predictions are plug-in values. The VF column averages rates over the allocation grid.}
\label{tab:app-violation-1000}

\begin{tabular}{@{}rllccccc@{}}
\toprule
$n$ & Setting & Library & EFCP-HP [95\%] & Pred. & EFCP-SIM [95\%] & Pred. & VFCP-HP mean \\
\midrule
1000 & Separated & Connected & \topstack{$0.043$\\$[0.023,0.073]$} & 0.044 & \topstack{$0.053$\\$[0.031,0.085]$} & 0.056 & 0.086 \\
1000 & Separated & HPD & \topstack{$0.033$\\$[0.016,0.060]$} & 0.024 & \topstack{$0.047$\\$[0.026,0.077]$} & 0.039 & 0.095 \\
1000 & Separated & Tempered & \topstack{$0.027$\\$[0.012,0.052]$} & 0.021 & \topstack{$0.050$\\$[0.028,0.081]$} & 0.045 & 0.092 \\
1000 & Separated & Two-candidate & \topstack{$0.067$\\$[0.041,0.101]$} & 0.056 & \topstack{$0.067$\\$[0.041,0.101]$} & 0.058 & 0.093 \\
1000 & Overlapping & Connected & \topstack{$0.047$\\$[0.026,0.077]$} & 0.051 & \topstack{$0.063$\\$[0.039,0.097]$} & 0.070 & 0.083 \\
1000 & Overlapping & HPD & \topstack{$0.023$\\$[0.009,0.047]$} & 0.042 & \topstack{$0.067$\\$[0.041,0.101]$} & 0.067 & 0.089 \\
1000 & Overlapping & Tempered & \topstack{$0.013$\\$[0.004,0.034]$} & 0.029 & \topstack{$0.043$\\$[0.023,0.073]$} & 0.062 & 0.090 \\
1000 & Overlapping & Two-candidate & \topstack{$0.060$\\$[0.036,0.093]$} & 0.074 & \topstack{$0.087$\\$[0.057,0.124]$} & 0.089 & 0.090 \\
1000 & Unimodal & Connected & \topstack{$0.060$\\$[0.036,0.093]$} & 0.052 & \topstack{$0.113$\\$[0.080,0.155]$} & 0.100 & 0.088 \\
1000 & Unimodal & HPD & \topstack{$0.043$\\$[0.023,0.073]$} & 0.034 & \topstack{$0.117$\\$[0.083,0.159]$} & 0.096 & 0.091 \\
1000 & Unimodal & Tempered & \topstack{$0.037$\\$[0.018,0.065]$} & 0.025 & \topstack{$0.103$\\$[0.071,0.143]$} & 0.093 & 0.089 \\
1000 & Unimodal & Two-candidate & \topstack{$0.070$\\$[0.044,0.105]$} & 0.067 & \topstack{$0.110$\\$[0.077,0.151]$} & 0.101 & 0.085 \\
1000 & Misspecified & Connected & \topstack{$0.060$\\$[0.036,0.093]$} & 0.047 & \topstack{$0.077$\\$[0.049,0.113]$} & 0.073 & 0.082 \\
1000 & Misspecified & HPD & \topstack{$0.023$\\$[0.009,0.047]$} & 0.027 & \topstack{$0.040$\\$[0.021,0.069]$} & 0.043 & 0.087 \\
1000 & Misspecified & Tempered & \topstack{$0.017$\\$[0.005,0.038]$} & 0.018 & \topstack{$0.033$\\$[0.016,0.060]$} & 0.038 & 0.092 \\
1000 & Misspecified & Two-candidate & \topstack{$0.053$\\$[0.031,0.085]$} & 0.056 & \topstack{$0.057$\\$[0.033,0.089]$} & 0.060 & 0.084 \\
\bottomrule
\end{tabular}
\end{table}

\paragraph{Native methods.}
\label{app:exp-native}
\label{app:exp-archived}
Table~\ref{tab:app-exp-native} uses the same exploratory protocol to
compare native EFCP and VFCP under their own guarantees: native VFCP gives
the split-conformal marginal guarantee, and native EFCP has a
selection-dependent marginal shortfall. The predictor and candidate library
are held fixed, and size differences partly reflect different risk usage.

\begin{table}[!htbp]
\centering
\footnotesize
\setlength{\tabcolsep}{3pt}
\caption{Native-guarantee reference comparison using the exploratory HPD comparison ($M=5$, $n=1000$, $\alpha=0.1$, 300 seeds). Entries are within-library grid excess and mean risk. VFCP allocations are exploratory grid minima. Negative excess arises when risk exceeds the oracle target.}
\label{tab:app-exp-native}

\begin{tabular}{@{}lccccc@{}}
\toprule
Setting & EFCP excess & EFCP risk & VFCP $c$ & VFCP excess & VFCP risk \\
\midrule
Separated & 0.0008 & 0.1006 & 0.65 & 0.0013 & 0.1008 \\
Overlapping & $-0.0196$ & 0.1035 & 0.40 & 0.0244 & 0.1005 \\
Unimodal & $-0.0069$ & 0.1022 & 0.90 & 0.0128 & 0.1003 \\
Misspecified & $-0.0062$ & 0.1016 & 0.45 & 0.0115 & 0.1010 \\
\bottomrule
\end{tabular}
\end{table}

The empirical PAC violation statistic counts risk estimates exceeding
$\alpha$; average miscoverage is a separate quantity. These empirical
checks corroborate the conditional i.i.d.\ validity arguments.

\subsection{Size-estimation and screening ablations}
\label{sec:exp-robustness}

The independent-reference selector variants (suffix -V) use a finite
reference-$X$ surrogate for held-out empirical size and so approximate
$W=0$ procedures. Among cells with crossings for both variants, the maximum
observed crossing change is 0.00585, and the reference selector adds
crossings in two misspecified $n=200$ cells. Crossings are thus robust to
size-estimation noise in these comparisons.

Level-matched tuning adjusts the temporary ranking level to approximate
the final calibration level, leaving final matched calibration unchanged.
At $n=1000,M=5$, mean size changes relative to default tuning, averaged
over the allocation grid, are $+0.00018$, $+0.00138$, $-0.00103$ and
$+0.00137$ across the four settings, so level matching leaves size
essentially unchanged.

HYB-HP retains the two smallest tuning sets, then performs matched coupled
selection and calibration on the remaining sample, using $\delta/2$. Across
the 32 tested combinations of setting, library and budget, its best
observed mean never improves on the better matched-rule mean, a negative
result for this shortlist rule.

\subsection{Dependence-aware coupled baselines}
\label{app:exp-baselines}

We add two data-only coupled baselines built on maximum-rank calibration.
The original Max-Rank construction of \citet{timans2025maxrank} targets
simultaneous marginal prediction; we use the corrected rank-to-score
implementation of \citet{schlembach2026correctedmaxrank}, with its next-order-statistic
correction and infinite-threshold fallback. Candidate scores form the
coordinates of a score vector evaluated at the same scalar response, and
each score function is fixed by training.

\paragraph{Corrected Max-Rank (CMR).}
For the $n\times M$ matrix of held-out scores, let $r_{i\phi}$ be the
column-wise upper rank of observation $i$ and
$r_i^{\max}=\max_\phi r_{i\phi}$. At joint marginal error $\beta$, set
$\ell=\lceil(n+1)(1-\beta)\rceil$ and let $q$ be the $\ell$th smallest
$r_i^{\max}$, with the full-set fallback if $\ell>n$. The corrected
candidate threshold is $Z^{\phi}_{(q+1)}$, set to $+\infty$ when $q+1>n$.
Upper ranks and inclusion of score ties make the implementation
conservative. The selected candidate minimises held-out empirical size at
these thresholds. The intersection of all candidate sets lies inside the
selected set, so joint marginal validity protects the selected set.
CMR-marginal uses $\beta=\alpha$ and serves as a marginal diagnostic;
CMR-HP uses $\beta=\alpha\delta$. With $R_\cap$ the miscoverage of the
intersection and $R_{\mathrm{sel}}$ that of the selected candidate,
conditional on training,
\[
\mathbb E_{D_{\mathrm{hold}}}R_{\mathrm{sel}}
\le\mathbb E_{D_{\mathrm{hold}}}R_\cap\le\alpha\delta,
\qquad
\Pr_{D_{\mathrm{hold}}}\{R_{\mathrm{sel}}>\alpha\}\le\delta
\]
by Markov's inequality. CMR-HP thus meets the common PAC target through a
stronger joint average-risk requirement: it adjusts the risk level, whereas
EFCP-HP adjusts the confidence budget $\delta$.

\paragraph{Training-fixed joint-rank calibration (JMR-HP).}
We freeze a strictly increasing map $T_\phi$ for each candidate from
training-score ranks. Distinct training scores map to their upper empirical
ranks divided by the training sample size plus one, and interpolation with
linear tail extrapolation extends the map to the whole real line. All maps
are fixed before held-out observations are used. Define
\[
B(x,y)=\max_{\phi\in\Phi}T_\phi\bigl(A_\phi(x,y)\bigr),\qquad
\widehat q=B_{(k_{\alpha,\delta}(n))},\qquad
\widehat\tau_\phi=T_\phi^{-1}(\widehat q).
\]
The intersection $\{y:B(x,y)\le\widehat q\}$ has conditional risk at most
$\alpha$ with probability at least $1-\delta$ by the ordinary PAC
order-statistic argument. On this event every candidate set has risk at
most $\alpha$, so any candidate selected on the same held-out data inherits
the guarantee. JMR-HP uses score dependence through the observed maximum
and needs no union bound. For identical candidate scores and maps it
reduces to the single-candidate PAC index; for heterogeneous candidate
events, protecting the intersection enlarges the calibrated sets.

\paragraph{Paired synthetic evaluation.}
The study replays the first 100 validation seeds (300--399) in each setting
with $M=5$, $n=1000$, the original predictors, held-out streams and locked
allocations. Size uses the original 2000 reference covariates and risk the
original 100\,000 labelled reference observations; the 700-seed comparison
of Table~\ref{tab:exp-e3} remains the principal estimate. Training and
held-out hashes and baseline replay checks are stored with the records.

Both joint constructions deploy larger sets than EFCP-HP in every setting
(Tables~\ref{tab:app-exp-baselines} and \ref{tab:app-exp-baseline-contrasts}):
CMR-HP by 1.61--2.68 and JMR-HP by 0.027--0.578. Their mean risks,
0.003--0.008 for CMR-HP and 0.040--0.080 for JMR-HP, show how much of the
risk budget the joint requirement leaves unused. CMR-marginal, with its
weaker joint marginal target, is smaller than EFCP-HP only in the unimodal
setting, where its violation probability reaches 0.180.

\begin{table}[!htbp]
\centering
\footnotesize
\setlength{\tabcolsep}{3pt}
\caption{Additional coupled baselines on the first 100 validation seeds (300--399), paired across methods; $M=5$, $n=1000$, $\alpha=\delta=0.1$. Size brackets are 95\% seed-bootstrap intervals; violation brackets are 95\% Clopper--Pearson intervals for reference-estimated risks. $^\dagger$CMR-marginal targets joint marginal coverage; the other rules meet the common PAC target.}
\label{tab:app-exp-baselines}

\begin{tabular}{@{}llccc@{}}
\toprule
Setting & Rule & Mean size [95\%] & Mean risk & Violation [95\%] \\
\midrule
Separated & EFCP-HP & $2.8107\;[2.7953,2.8259]$ & 0.0811 & $0.020\;[0.002,0.070]$ \\
Separated & VFCP-HP & $2.7565\;[2.7400,2.7737]$ & 0.0872 & $0.070\;[0.029,0.139]$ \\
Separated & CMR-marginal$^\dagger$ & $3.2569\;[3.2341,3.2794]$ & 0.0437 & $0.000\;[0.000,0.036]$ \\
Separated & CMR-HP & $4.8637\;[4.8006,4.9294]$ & 0.0032 & $0.000\;[0.000,0.036]$ \\
Separated & JMR-HP & $3.3281\;[3.2991,3.3573]$ & 0.0395 & $0.000\;[0.000,0.036]$ \\
\addlinespace
Overlapping & EFCP-HP & $4.5962\;[4.5760,4.6162]$ & 0.0840 & $0.010\;[0.000,0.054]$ \\
Overlapping & VFCP-HP & $4.5879\;[4.5575,4.6181]$ & 0.0881 & $0.130\;[0.071,0.212]$ \\
Overlapping & CMR-marginal$^\dagger$ & $4.9135\;[4.8867,4.9409]$ & 0.0600 & $0.000\;[0.000,0.036]$ \\
Overlapping & CMR-HP & $6.7523\;[6.7015,6.8059]$ & 0.0047 & $0.000\;[0.000,0.036]$ \\
Overlapping & JMR-HP & $4.9803\;[4.9543,5.0070]$ & 0.0561 & $0.000\;[0.000,0.036]$ \\
\addlinespace
Unimodal & EFCP-HP & $2.9644\;[2.9477,2.9810]$ & 0.0823 & $0.000\;[0.000,0.036]$ \\
Unimodal & VFCP-HP & $2.9231\;[2.9056,2.9408]$ & 0.0871 & $0.070\;[0.029,0.139]$ \\
Unimodal & CMR-marginal$^\dagger$ & $2.8970\;[2.8776,2.9161]$ & 0.0896 & $0.180\;[0.110,0.269]$ \\
Unimodal & CMR-HP & $4.5774\;[4.5355,4.6212]$ & 0.0077 & $0.000\;[0.000,0.036]$ \\
Unimodal & JMR-HP & $2.9909\;[2.9717,3.0092]$ & 0.0803 & $0.030\;[0.006,0.085]$ \\
\addlinespace
Misspecified & EFCP-HP & $4.3177\;[4.2934,4.3429]$ & 0.0819 & $0.020\;[0.002,0.070]$ \\
Misspecified & VFCP-HP & $4.2893\;[4.2575,4.3236]$ & 0.0864 & $0.050\;[0.016,0.113]$ \\
Misspecified & CMR-marginal$^\dagger$ & $4.7612\;[4.7247,4.7967]$ & 0.0576 & $0.000\;[0.000,0.036]$ \\
Misspecified & CMR-HP & $7.0000\;[6.9371,7.0645]$ & 0.0070 & $0.000\;[0.000,0.036]$ \\
Misspecified & JMR-HP & $4.8957\;[4.8581,4.9341]$ & 0.0531 & $0.000\;[0.000,0.036]$ \\
\bottomrule
\end{tabular}
\end{table}

\begin{table}[!htbp]
\centering
\footnotesize
\setlength{\tabcolsep}{4pt}
\caption{Paired size differences relative to EFCP-HP on the same 100 validation seeds per setting. Positive values mean larger sets. Brackets are 95\% paired seed-bootstrap intervals (5000 resamples). CMR-marginal targets joint marginal coverage; the other rules meet the PAC target.}
\label{tab:app-exp-baseline-contrasts}

\begin{tabular}{@{}llc@{}}
\toprule
Setting & Compared rule & Rule minus EFCP-HP [95\%] \\
\midrule
Separated & CMR-marginal & $0.4463\;[0.4271,0.4649]$ \\
Separated & CMR-HP & $2.0530\;[1.9922,2.1189]$ \\
Separated & JMR-HP & $0.5175\;[0.4914,0.5459]$ \\
Separated & VFCP-HP & $-0.0542\;[-0.0605,-0.0483]$ \\
\addlinespace
Overlapping & CMR-marginal & $0.3173\;[0.3001,0.3358]$ \\
Overlapping & CMR-HP & $2.1561\;[2.1051,2.2071]$ \\
Overlapping & JMR-HP & $0.3841\;[0.3619,0.4065]$ \\
Overlapping & VFCP-HP & $-0.0083\;[-0.0274,0.0117]$ \\
\addlinespace
Unimodal & CMR-marginal & $-0.0673\;[-0.0803,-0.0546]$ \\
Unimodal & CMR-HP & $1.6130\;[1.5688,1.6573]$ \\
Unimodal & JMR-HP & $0.0265\;[0.0157,0.0376]$ \\
Unimodal & VFCP-HP & $-0.0413\;[-0.0482,-0.0343]$ \\
\addlinespace
Misspecified & CMR-marginal & $0.4435\;[0.4205,0.4677]$ \\
Misspecified & CMR-HP & $2.6823\;[2.6234,2.7453]$ \\
Misspecified & JMR-HP & $0.5780\;[0.5403,0.6141]$ \\
Misspecified & VFCP-HP & $-0.0284\;[-0.0462,-0.0081]$ \\
\bottomrule
\end{tabular}
\end{table}

\subsection{Observed-data regression: NYC Taxi tipping}
\label{app:exp-taxi}

\paragraph{Data.}
The source is the January 2024 NYC Yellow Taxi release
\citep{nyctlc2024triprecords}. We use a deterministic sample of 300\,000 credit-card
trips, filtered to fares in $[3,100]$, positive trip distance, non-negative
recorded tips and durations of 1--120 minutes. The scalar response is
$100\times\text{tip}/\text{fare}$, clipped to $[0,50]$. Covariates are
distance, log fare, duration, pickup time, passenger count and
pickup/drop-off borough. The response has rounding peaks and an atom at
zero, so the fitted continuous density supplies candidate scores under
misspecification. All candidate sets are restricted to the response domain
$[0,50]$, where the full-set fallback has length 50.

\paragraph{Models.}
Three predetermined permutations (seeds 20261123--20261125) each reserve
20\,000 training rows, 2000 of which form the early-stopping validation
subset. A three-component mixture-density network with two 64-unit ReLU
layers is fitted by Adam (learning rate $10^{-3}$, batch size 512, at most
200 epochs, patience 15, improvement threshold $10^{-4}$) and frozen before
held-out evaluation. The five candidate scores follow the synthetic study.
JMR-HP maps use the first 1000 fitting observations and are then frozen.

\paragraph{Resampling protocol.}
For each fitted model, 20\,000 disjoint rows define a fixed empirical
population. Each of 300 held-out draws samples $n=1000$ observations with
replacement from this population; all methods use the same draw, and
VFCP-HP uses $c=0.75$. Risk is evaluated exactly under the empirical
population by counting all its responses, and size averages trapezoidal
set length over all its covariates on a 400-point grid on $[0,50]$.
Population and oracle values enter only the evaluation. The connected and
HPD libraries share draws and allocation, and no effect-size gate selects
or stops fits. Intervals resample draws within each fit and average the
three fit-specific means, so they are conditional on the three fitted
models and populations.

\begin{figure}[!htbp]
\centering
\includegraphics[width=\linewidth]{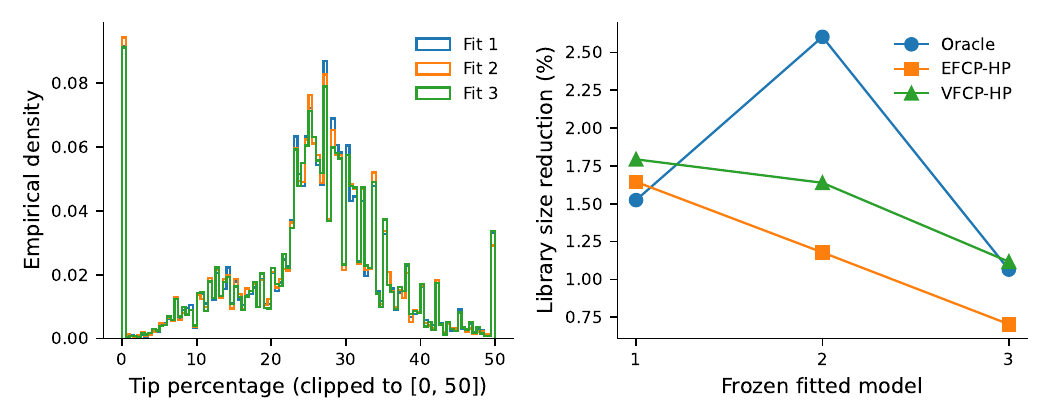}
\caption{Observed tip-percentage distribution and fit-specific library gains in the NYC Taxi resampling study. Left: the fixed empirical populations have rounding peaks and an atom at zero. Right: reductions from adding HPD scores for the oracle and each matched deployment, one marker per frozen model; the right panel repeats Figure~\ref{fig:exp-taxi}.}
\label{fig:app-exp-taxi}
\end{figure}

\paragraph{Results.}
VFCP-HP gives the smallest mean set among the PAC procedures, 0.22\% below
EFCP-HP, with violation probability 0.092 against 0.024
(Table~\ref{tab:app-exp-taxi}). The joint constructions are larger: JMR-HP
by 3.36 percentage points and CMR-HP by 16.83, the latter returning the
full domain in 669 of 900 draws. Per fit
(Table~\ref{tab:app-exp-taxi-fits}, Figure~\ref{fig:app-exp-taxi}), adding
HPD scores reduces oracle size by 1.07\%--2.60\%, the density-level oracle
set is disconnected on 26.6\%--39.6\% of covariates, and VFCP-HP violation
probabilities are 0.067--0.110.

\begin{table}[!htbp]
\centering
\footnotesize
\setlength{\tabcolsep}{4pt}
\caption{NYC Taxi resampling: three frozen models, each with 300 independent held-out draws; $n=1000$, $c=0.75$, $\alpha=\delta=0.1$. Sizes are percentage-point lengths on $[0,50]$. Size intervals are 95\% bootstraps stratified by fit. Risk and violation columns give means across fits. $^\dagger$CMR-marginal targets joint marginal coverage; the other rules meet the common PAC target.}
\label{tab:app-exp-taxi}

\begin{tabular}{@{}lccc@{}}
\toprule
Rule & Mean size [95\%] & Mean risk & Violation probability \\
\midrule
EFCP-HP & $32.4453\;[32.3801,32.5086]$ & 0.0834 & 0.0244 \\
VFCP-HP & $32.3752\;[32.2863,32.4665]$ & 0.0863 & 0.0922 \\
CMR-marginal$^\dagger$ & $34.7010\;[34.6514,34.7512]$ & 0.0659 & 0.0000 \\
CMR-HP & $49.2789\;[49.1753,49.3736]$ & 0.0007 & 0.0000 \\
JMR-HP & $35.8031\;[35.7562,35.8498]$ & 0.0581 & 0.0000 \\
\bottomrule
\end{tabular}
\end{table}

\begin{table}[!htbp]
\centering
\footnotesize
\setlength{\tabcolsep}{4pt}
\caption{Fit-specific NYC Taxi diagnostics. Oracle reduction compares the best HPD-library candidate with the best connected candidate in each empirical population. The disconnected fraction uses the density-level oracle set. Violation brackets are 95\% Clopper--Pearson intervals from 300 draws per fit, with population risks evaluated exactly within the empirical population.}
\label{tab:app-exp-taxi-fits}

\begin{tabular}{@{}ccccc@{}}
\toprule
Fit & Oracle reduction & Disconnected & EFCP-HP [95\%] & VFCP-HP [95\%] \\
\midrule
1 & 1.52\% & 26.6\% & $0.030\;[0.014,0.056]$ & $0.100\;[0.068,0.140]$ \\
2 & 2.60\% & 39.6\% & $0.027\;[0.012,0.052]$ & $0.110\;[0.077,0.151]$ \\
3 & 1.07\% & 29.0\% & $0.017\;[0.005,0.038]$ & $0.067\;[0.041,0.101]$ \\
\bottomrule
\end{tabular}
\end{table}

\paragraph{Numerical sensitivity.}
The 400-point replay reproduces all 3600 relevant deployments, including
candidate identities, thresholds, risks and sizes, together with the
original paired bootstrap intervals. Refinement uses the same model
weights, empirical populations and draws. Evaluation-only refinement
freezes the selected candidates, thresholds and 400-node mass-score
quadrature and measures length at finer output nodes; full-procedure
refinement recomputes scores, selection, calibration and length, and oracle
comparisons follow the same split. The count-based length evaluator agrees
with the 400-point cumulative-sum evaluator within $2.4\times10^{-9}$.
Full-procedure contrasts range from $-0.0729$ to $-0.0699$, and the
2400-point contrast is $-0.0699$ $[-0.1321,-0.0032]$; evaluation-only
refinement at that resolution gives $-0.0665$ $[-0.1293,0.0009]$
(Table~\ref{tab:app-exp-taxi-numerical}). The direction and size of the
decoupling advantage are stable across resolutions, and its interval
excludes zero under every full-procedure refinement.

\begin{table}[!htbp]
\centering
\footnotesize
\setlength{\tabcolsep}{3pt}
\caption{NYC Taxi numerical sensitivity on the same three models, empirical populations and 300 paired held-out draws per model. $\Delta$ is VFCP-HP minus EFCP-HP size in the HPD library; library gains are connected minus HPD size. Brackets are 95\% paired bootstraps stratified by fit (5000 resamples). Evaluation-only rows freeze 400-point candidates, thresholds and mass-score quadrature; full-procedure rows recompute scores, selection and calibration. Length is measured on the indicated grid in $[0,50]$. Oracle reductions are 1.07\%--2.60\% in every row.}
\label{tab:app-exp-taxi-numerical}

\begin{tabular}{@{}lccc@{}}
\toprule
Grid & $\Delta$ [95\%] & EFCP-HP library gain [95\%] & VFCP-HP library gain [95\%] \\
\midrule
\multicolumn{4}{@{}l}{\textit{Evaluation-only refinement}} \\
400 & $-0.0701\;[-0.1327,-0.0029]$ & $0.3858\;[0.3489,0.4242]$ & $0.4981\;[0.4411,0.5553]$ \\
800 & $-0.0674\;[-0.1299,0.0000]$ & $0.3814\;[0.3445,0.4197]$ & $0.4910\;[0.4340,0.5480]$ \\
1600 & $-0.0666\;[-0.1293,0.0008]$ & $0.3799\;[0.3430,0.4181]$ & $0.4886\;[0.4317,0.5455]$ \\
2400 & $-0.0665\;[-0.1293,0.0009]$ & $0.3799\;[0.3429,0.4181]$ & $0.4886\;[0.4316,0.5455]$ \\
\addlinespace
\multicolumn{4}{@{}l}{\textit{Full-procedure refinement}} \\
400 & $-0.0701\;[-0.1327,-0.0029]$ & $0.3858\;[0.3489,0.4242]$ & $0.4981\;[0.4411,0.5553]$ \\
800 & $-0.0729\;[-0.1354,-0.0064]$ & $0.3820\;[0.3450,0.4202]$ & $0.4982\;[0.4414,0.5562]$ \\
1600 & $-0.0700\;[-0.1327,-0.0034]$ & $0.3809\;[0.3439,0.4191]$ & $0.4937\;[0.4361,0.5518]$ \\
2400 & $-0.0699\;[-0.1321,-0.0032]$ & $0.3805\;[0.3435,0.4185]$ & $0.4932\;[0.4360,0.5513]$ \\
\bottomrule
\end{tabular}
\end{table}

\subsection{Reproducibility and supplementary material}
\label{app:exp-reproduction}

A supplementary archive accompanies this paper.
Its README lists the supplied implementation, configurations, analysis
scripts and saved results, specifies the software environment and
commands for the included reproduction routes, and maps the study
identifiers below to the relevant files. It distinguishes rerunning
experiments from regenerating summaries from saved records and
explicitly identifies any material not included. The identifiers
index analyses and need not correspond to separate datasets.

\begin{description}[nosep,leftmargin=3em,style=unboxed]
\item[E01] Exploratory library gains, candidate identities and
allocation contrasts.
\item[E02] Locked-allocation validation sizes, paired intervals and
violation rates.
\item[E03] Frozen-fit numerical sensitivity and reference/integration
checks.
\item[E04] Controlled dependence/gap configurations and cost
decomposition.
\item[E05] Conditional-SA precision and confidence-envelope metadata.
\item[E06] Sample-size sensitivity of the plug-in approximation.
\item[E07] Validity, native-guarantee and
tuning/reference-size/hybrid diagnostics.
\item[E08] Exploratory $\alpha/\delta$ allocation sweep, calibration
references, budget preflight, oracle-gap diagnostics and
historical-replay audit.
\item[E09] Corrected maximum-rank and training-fixed joint-rank
baselines on 100 validation seeds per synthetic setting, with
principal-baseline replay checks.
\item[E10] NYC Taxi resampling: three fitted models, 300 paired
held-out draws per model, fixed empirical-population risks and
numerical refinement.
\end{description}

\FloatBarrier
\end{document}